\documentclass[10pt,twocolumn,letterpaper]{article}

\usepackage[pagenumbers]{cvpr}

\usepackage[T1]{fontenc}
\usepackage{xspace}
\usepackage{array}
\usepackage{siunitx}
\usepackage{colortbl}
\definecolor{belowfloor}{HTML}{F6CFCB}
\definecolor{abovefloor}{HTML}{D9E6F4}
\newcommand{\prs}{\textsuperscript{$\dagger$}}
\newcommand{\ci}[2]{}

\newcommand{\pp}{\,pp\xspace}
\newcommand{\liberoplus}{LIBERO-Plus\xspace}
\newcommand{\cfive}{4.89M\xspace}
\newcommand{\cone}{0.99M\xspace}
\newcommand{\chalf}{0.54M\xspace}
\newcommand{\cten}{11.0M\xspace}

\xspaceaddexceptions{\pp\%]}
\newcommand{\NphotoLightSmall}{19.9\xspace}
\newcommand{\NphotoLightMid}{29.4\xspace}
\newcommand{\NphotoLightLarge}{48.6\xspace}

\newcommand{\NrateLightPhotoSmall}{24.6\xspace}

\newcommand{\NrateLightPhotoLarge}{56.5\xspace}

\newcommand{\NcapFullLight}{5.7\xspace}
\newcommand{\NcapFullBg}{4.8\xspace}

\newcommand{\NcheckCamMeanAbs}{2.1\xspace}

\newcommand{\NrerunFlip}{1.4\xspace}
\newcommand{\NtaskWidth}{1.3\xspace}

\newcommand{\NrerunPairs}{85\xspace}
\newcommand{\NlightPairs}{129\xspace}
\newcommand{\NlightDupPairs}{6\xspace}
\newcommand{\NrerunModels}{74\xspace}

\newcommand{\Nrho}{0.76\xspace}
\newcommand{\NfeatModels}{30\xspace}
\newcommand{\NinvPhotoSmall}{$-$0.071\xspace}
\newcommand{\NinvNoneSmall}{$-$0.281\xspace}
\newcommand{\NinvPhotoMid}{$-$0.067\xspace}
\newcommand{\NinvNoneMid}{$-$0.414\xspace}
\newcommand{\NinvPhotoLarge}{$-$0.110\xspace}
\newcommand{\NinvNoneLarge}{$-$0.353\xspace}
\newcommand{\NpubLightMin}{3.0\xspace}
\newcommand{\NpubLightMax}{8.3\xspace}
\newcommand{\NpubBaseMin}{93.5\xspace}
\newcommand{\NpubBaseMax}{97.0\xspace}
\newcommand{\NpubCamSmall}{11.3\xspace}
\newcommand{\NpubCamLarge}{44.6\xspace}

\newcommand{\NhybEncFracMin}{67\xspace}
\newcommand{\NhybEncFracMax}{85\xspace}
\newcommand{\NprSupported}{3\xspace}
\newcommand{\NprRefuted}{9\xspace}
\newcommand{\NprInconclusive}{9\xspace}
\newcommand{\NprTotal}{21\xspace}

\newcommand{\NlostShareMinervaLo}{82\xspace}
\newcommand{\NlostShareMinervaHi}{96\xspace}

\newcommand{\NlostShareActLo}{47\xspace}
\newcommand{\NlostShareActHi}{91\xspace}

\newcommand{\NlostSharePtActLo}{5\xspace}
\newcommand{\NlostSharePtActHi}{13\xspace}

\newcommand{\NfloorBaseLo}{62.5\xspace}
\newcommand{\NfloorBaseHi}{82.1\xspace}
\newcommand{\NfloorBaseDPLo}{32.1\xspace}
\newcommand{\NfloorBaseDPHi}{42.3\xspace}

\newcommand{\NfloorMovedLo}{13.5\xspace}
\newcommand{\NfloorMovedHi}{39.0\xspace}

\newcommand{\NfloorViewLo}{63\xspace}
\newcommand{\NfloorViewHi}{80\xspace}
\newcommand{\NfloorNoiseLo}{63\xspace}
\newcommand{\NfloorNoiseHi}{84\xspace}

\newcommand{\NfloorMovedDropLo}{19\xspace}
\newcommand{\NfloorMovedDropHi}{43\xspace}
\newcommand{\NunaugBelowLo}{30.1\xspace}
\newcommand{\NunaugBelowHi}{67.6\xspace}
\newcommand{\NunaugBelowLightLo}{34.5\xspace}
\newcommand{\NunaugBelowLightHi}{61.3\xspace}
\newcommand{\NunaugBelowDPLo}{11.3\xspace}
\newcommand{\NunaugBelowDPHi}{24.4\xspace}
\newcommand{\NphotoFloorActDPLo}{$-$4.2\xspace}
\newcommand{\NphotoFloorActDPHi}{12.2\xspace}
\newcommand{\NphotoBelowSmall}{42.9\xspace}
\newcommand{\NphotoBelowMid}{28.3\xspace}
\newcommand{\NphotoBelowLarge}{19.6\xspace}
\newcommand{\NphotoBgActDPLo}{$-$16.7\xspace}
\newcommand{\NphotoBgActDPHi}{3.0\xspace}
\newcommand{\NphotoBgMinervaLo}{41.7\xspace}
\newcommand{\NphotoBgMinervaHi}{48.8\xspace}

\newcommand{\NcamScratchMax}{$0.0$\xspace}

\newcommand{\NcOneNoneCamBelow}{36.0\xspace}
\newcommand{\NcOnePhotoCamBelow}{45.2\xspace}
\newcommand{\NcOneGeomCamBelow}{29.2\xspace}

\newcommand{\NphotoAboveFloorCells}{2\xspace}
\newcommand{\NphotoFloorCells}{8\xspace}
\newcommand{\NmovedAboveLo}{3.3\xspace}
\newcommand{\NmovedAboveHi}{23.3\xspace}
\newcommand{\NptActEighteenLight}{$+7.4$\xspace}
\newcommand{\NptActEighteenCam}{$-6.8$\xspace}
\newcommand{\NptActEighteenLightRate}{83.0\xspace}
\newcommand{\NptActEighteenPhotoLight}{$+13.1$\xspace}

\newcommand{\NptActFiftyLight}{$+14.9$\xspace}
\newcommand{\NptActFiftyCam}{$-3.0$\xspace}
\newcommand{\NptActFiftyLightRate}{90.5\xspace}
\newcommand{\NptActFiftyPhotoLight}{$+17.3$\xspace}

\newcommand{\NptDpEighteenLight}{$+19.0$\xspace}
\newcommand{\NptDpEighteenCam}{$+10.7$\xspace}
\newcommand{\NptDpEighteenLightRate}{49.7\xspace}

\newcommand{\NptDpFiftyLight}{$+19.3$\xspace}
\newcommand{\NptDpFiftyCam}{$+19.3$\xspace}
\newcommand{\NptDpFiftyLightRate}{50.0\xspace}

\newcommand{\NBoneActC}{$-16.1$\xspace}
\newcommand{\NBoneActCLo}{$-$25.6\xspace}
\newcommand{\NBoneActCHi}{$-$7.1\xspace}

\newcommand{\NBoneDpC}{$+4.8$\xspace}
\newcommand{\NBoneDpCLo}{$-$6.5\xspace}
\newcommand{\NBoneDpCHi}{16.1\xspace}
\newcommand{\NXLoneA}{$-1.8$\xspace}
\newcommand{\NXLoneALo}{$-$14.3\xspace}
\newcommand{\NXLoneAHi}{12.5\xspace}
\newcommand{\NXLoneB}{$+13.7$\xspace}
\newcommand{\NXLoneBLo}{3.0\xspace}
\newcommand{\NXLoneBHi}{24.4\xspace}

\newcommand{\NPoneActEighteenA}{$+46.4$\xspace}

\newcommand{\NPoneActEighteenB}{$+37.5$\xspace}

\newcommand{\NPoneActFiftyA}{$+64.9$\xspace}

\newcommand{\NPoneActFiftyB}{$+57.7$\xspace}

\newcommand{\NPtwoActEighteenA}{$-38.7$\xspace}

\newcommand{\NPtwoActEighteenB}{$-30.4$\xspace}

\newcommand{\NPtwoActFiftyA}{$-50.0$\xspace}

\newcommand{\NPtwoActFiftyB}{$-29.8$\xspace}

\newcommand{\NPoneDpEighteenA}{$+42.3$\xspace}

\newcommand{\NPoneDpEighteenB}{$+33.9$\xspace}

\newcommand{\NPoneDpFiftyA}{$+28.0$\xspace}

\newcommand{\NPoneDpFiftyB}{$+41.1$\xspace}

\newcommand{\NPtwoDpEighteenA}{$-19.0$\xspace}

\newcommand{\NPtwoDpEighteenB}{$-11.9$\xspace}

\newcommand{\NPtwoDpFiftyA}{$-7.1$\xspace}

\newcommand{\NPtwoDpFiftyB}{$-19.0$\xspace}

\newcommand{\NXLtwoHi}{32.7\xspace}
\newcommand{\NpoliciesTotal}{156\xspace}

\newcommand{\NdlFloorMaxAbsExt}{9.0\xspace}
\newcommand{\NexpPrSupported}{24\xspace}
\newcommand{\NexpPrRefuted}{9\xspace}
\newcommand{\NexpPrInconclusive}{5\xspace}

\newcommand{\NexpPrTotal}{38\xspace}

\newcommand{\NlongBelowLightDp}{42.0\xspace}

\newcommand{\NrescueMovedLo}{17\xspace}
\newcommand{\NrescueMovedHi}{45\xspace}
\newcommand{\NretainMovedLo}{45\xspace}
\newcommand{\NretainMovedHi}{93\xspace}

\newcommand{\NkeepOverRecoverCount}{all 30\xspace}

\newcommand{\NrescueMovedPtActLo}{42\xspace}
\newcommand{\NrescueMovedPtActHi}{45\xspace}
\newcommand{\NrescueMovedPtDpLo}{42\xspace}
\newcommand{\NrescueMovedPtDpHi}{44\xspace}
\newcommand{\NrescueMovedScratchNoneLo}{23\xspace}
\newcommand{\NrescueMovedScratchNoneHi}{38\xspace}
\newcommand{\NrescueMinervaSmall}{29\xspace}
\newcommand{\NrescueMinervaLarge}{37\xspace}
\newcommand{\NrescuePhotoActDpN}{16\xspace}
\newcommand{\NrescuePhotoActDpNeg}{15\xspace}

\newcommand{\NrescuePhotoActDpMean}{$-9.0$\xspace}

\newcommand{\NrescuePhotoMinervaMean}{$+0.8$\xspace}

\newcommand{\NrescuePhotoPtActMean}{$-2.0$\xspace}

\newcommand{\NrescuePhotoPtDpMean}{$-0.1$\xspace}
\newcommand{\NrescuePtActN}{4\xspace}
\newcommand{\NrescuePtActPos}{4\xspace}

\newcommand{\NrescuePtActMean}{$+12.3$\xspace}
\newcommand{\NrescuePtDpN}{4\xspace}
\newcommand{\NrescuePtDpPos}{4\xspace}

\newcommand{\NrescuePtDpMean}{$+18.2$\xspace}
\newcommand{\NblindPairBase}{27\xspace}
\newcommand{\NblindPairIntact}{30\xspace}
\newcommand{\NblindPairMoved}{14\xspace}
\newcommand{\NrescueCrossN}{16\xspace}
\newcommand{\NrescueCrossNeg}{14\xspace}
\newcommand{\NrescueCrossMean}{$-7.8$\xspace}
\newcommand{\NrescueCrossFlip}{one\xspace}
\newcommand{\NrescueLongRiseNoneLo}{2.3\xspace}
\newcommand{\NrescueLongRiseNoneHi}{15.5\xspace}
\newcommand{\NrescueLongRisePhotoLo}{0.7\xspace}
\newcommand{\NrescueLongRisePhotoHi}{13.7\xspace}
\newcommand{\NrescueLongHundredLo}{32\xspace}
\newcommand{\NrescueLongHundredHi}{46\xspace}
\newcommand{\NrescueLongPriceTwenty}{$+0.8$\xspace}
\newcommand{\NrescueLongPriceTwentyLo}{$-$2.8\xspace}
\newcommand{\NrescueLongPriceTwentyHi}{4.6\xspace}
\newcommand{\NrescueLongPriceHundred}{$-2.0$\xspace}
\newcommand{\NrescueLongPriceHundredLo}{$-$5.5\xspace}
\newcommand{\NrescueLongPriceHundredHi}{1.5\xspace}

\newcommand{\NlostIntactNoneMinervaActLo}{29\xspace}
\newcommand{\NlostIntactNoneMinervaActHi}{63\xspace}
\newcommand{\NlostBaseMinervaActLo}{2\xspace}
\newcommand{\NlostBaseMinervaActHi}{10\xspace}
\newcommand{\NlostIntactNoneDpLo}{56\xspace}
\newcommand{\NlostIntactNoneDpHi}{64\xspace}
\newcommand{\NblindLostIntactMinerva}{14\xspace}
\newcommand{\NblindPairMovedMinerva}{13\xspace}
\newcommand{\NblindLostIntactAct}{10\xspace}
\newcommand{\NblindPairMovedAct}{16\xspace}
\newcommand{\NblindLostIntactDp}{52\xspace}
\newcommand{\NblindPairMovedDp}{13\xspace}
\newcommand{\NinvarPairs}{47{,}900\xspace}
\newcommand{\NinvarSame}{47{,}891\xspace}
\newcommand{\NinvarStates}{80\xspace}
\newcommand{\NinvarDpDiffLo}{25\xspace}
\newcommand{\NinvarDpDiffHi}{35\xspace}
\newcommand{\NaddedFlip}{16\xspace}
\newcommand{\NaddedFlipDown}{9\xspace}
\newcommand{\NaddedFlipUp}{7\xspace}
\newcommand{\NaddedFlipNet}{$-1.8$\xspace}
\newcommand{\NtwinLightMinerva}{93\xspace}
\newcommand{\NtwinBgMinerva}{94\xspace}
\newcommand{\NtwinCamMinerva}{92\xspace}
\newcommand{\NtwinLightAct}{86\xspace}
\newcommand{\NtwinBgAct}{95\xspace}
\newcommand{\NtwinCamAct}{91\xspace}

\newcommand{\NtwinLo}{86\xspace}
\newcommand{\NtwinHi}{95\xspace}
\newcommand{\NtwinCoverage}{94\xspace}
\newcommand{\NtwinLost}{2{,}585\xspace}
\newcommand{\NtwinDpLo}{59\xspace}
\newcommand{\NtwinDpHi}{63\xspace}
\newcommand{\NtwinPhotoLo}{61\xspace}
\newcommand{\NtwinPhotoHi}{94\xspace}
\newcommand{\NtwinPtLo}{86\xspace}
\newcommand{\NtwinPtHi}{97\xspace}
\newcommand{\NrescueMinervaCommonLo}{13.9\xspace}
\newcommand{\NrescueMinervaCommonHi}{14.8\xspace}
\newcommand{\NrescueMinervaCommonSmallRef}{14.8\xspace}
\newcommand{\NrescueMinervaCommonLargeRef}{13.9\xspace}

\newcommand{\NdmRhoOne}{$-0.81$\xspace}
\newcommand{\NdmLoOne}{$-$0.86\xspace}
\newcommand{\NdmHiOne}{$-$0.73\xspace}

\newcommand{\NdmRhoTwo}{$-0.74$\xspace}
\newcommand{\NdmLoTwo}{$-$0.83\xspace}
\newcommand{\NdmHiTwo}{$-$0.63\xspace}

\newcommand{\NdmRhoThree}{$-0.56$\xspace}
\newcommand{\NdmLoThree}{$-$0.69\xspace}
\newcommand{\NdmHiThree}{$-$0.40\xspace}

\newcommand{\NdispMedian}{4.4\xspace}
\newcommand{\NdispMin}{0.2\xspace}
\newcommand{\NdispMax}{37.6\xspace}
\newcommand{\NdispNearBlind}{50\xspace}
\newcommand{\NdispFarBlind}{6\xspace}
\newcommand{\NdispNearRecovery}{58\xspace}
\newcommand{\NdispFarRecovery}{18\xspace}
\newcommand{\NdispVariants}{100\xspace}
\newcommand{\NdmFamMinerva}{$-0.72$\xspace}
\newcommand{\NdmFamAct}{$-0.70$\xspace}
\newcommand{\NdmFamDp}{$-0.72$\xspace}
\newcommand{\NdmWithinBlind}{$-0.59$\xspace}
\newcommand{\NdmWithinBlindLo}{$-$0.75\xspace}
\newcommand{\NdmWithinBlindHi}{$-$0.33\xspace}
\newcommand{\NdmWithinBlindTasks}{28\xspace}

\newcommand{\NdmWithinRec}{$-0.42$\xspace}
\newcommand{\NdmWithinRecLo}{$-$0.62\xspace}
\newcommand{\NdmWithinRecHi}{$-$0.12\xspace}

\newcommand{\NprAllTotal}{87\xspace}
\newcommand{\NprAllSupported}{46\xspace}
\newcommand{\NprAllRefuted}{19\xspace}
\newcommand{\NprAllInconclusive}{20\xspace}
\newcommand{\NprAllNotRun}{2\xspace}
\newcommand{\NdmTasks}{37\xspace}

\newcommand{\NepMilkMove}{2.1\xspace}
\newcommand{\NepBasketMove}{4.5\xspace}
\newcommand{\NepLightBlindStep}{124\xspace}
\newcommand{\NepMovedSightedStep}{139\xspace}
\newcommand{\NepHorizon}{280\xspace}

\newcommand{\NLToneEst}{$-6.3$\xspace}
\newcommand{\NLToneEstLo}{$-9.7$\xspace}
\newcommand{\NLToneEstHi}{$-2.9$\xspace}
\newcommand{\NLToneAct}{$-12.9$\xspace}
\newcommand{\NLToneActLo}{$-18.2$\xspace}
\newcommand{\NLToneActHi}{$-7.4$\xspace}
\newcommand{\NLToneDp}{$+0.4$\xspace}
\newcommand{\NLToneDpLo}{$-3.9$\xspace}
\newcommand{\NLToneDpHi}{$+4.4$\xspace}
\newcommand{\NLToneNeg}{4\xspace}
\newcommand{\NLToneN}{6\xspace}
\newcommand{\NLTchange}{$+2.7$\xspace}
\newcommand{\NLTchangeLo}{$-1.5$\xspace}
\newcommand{\NLTchangeHi}{$+6.8$\xspace}
\newcommand{\NLTchangeClass}{no change detected\xspace}
\newcommand{\NLTpriceTwenty}{$-9.0$\xspace}
\newcommand{\NLTpriceTwentyLo}{$-12.6$\xspace}
\newcommand{\NLTpriceTwentyHi}{$-5.5$\xspace}
\newcommand{\NLToneSameBudget}{$-5.7$\xspace}
\newcommand{\NLToneSameBudgetLo}{$-9.3$\xspace}
\newcommand{\NLToneSameBudgetHi}{$-2.2$\xspace}
\newcommand{\NLToneOtherAnchor}{$-5.9$\xspace}
\newcommand{\NLToneOtherAnchorLo}{$-8.9$\xspace}
\newcommand{\NLToneOtherAnchorHi}{$-2.7$\xspace}
\newcommand{\NLTtwoAct}{$+44.4$\xspace}

\newcommand{\NLTtwoDp}{$+50.0$\xspace}

\newcommand{\NLTfourAct}{$+56.5$\xspace}

\newcommand{\NLTfourDp}{$+41.1$\xspace}

\newcommand{\NLTthreeEst}{$+10.7$\xspace}

\newcommand{\NLTfiveEst}{$+0.2$\xspace}

\newcommand{\NLTmodels}{24\xspace}

\newcommand{\NLTbaseDpLo}{91\xspace}
\newcommand{\NLTbaseDpHi}{95\xspace}

\newcommand{\NLTunaugLightLo}{27\xspace}
\newcommand{\NLTunaugLightHi}{42\xspace}
\newcommand{\NLTblindLightLo}{66\xspace}
\newcommand{\NLTblindLightHi}{76\xspace}
\newcommand{\NLTblindBaseDpLo}{74\xspace}
\newcommand{\NLTblindBaseDpHi}{80\xspace}

\newcommand{\NLTbaseDpTwentyLo}{46\xspace}
\newcommand{\NLTbaseDpTwentyHi}{54\xspace}

\newcommand{\NGNoneEighteen}{$-23.5$\xspace}

\newcommand{\NGNoneFifty}{$-28.9$\xspace}

\newcommand{\NGNtwoEighteen}{$+31.0$\xspace}

\newcommand{\NGNtwoFifty}{$+43.8$\xspace}

\newcommand{\NGNthreeEst}{$+6.9$\xspace}

\newcommand{\NGNthreeEighteen}{$+9.5$\xspace}
\newcommand{\NGNthreeEighteenLo}{$+2.5$\xspace}
\newcommand{\NGNthreeEighteenHi}{$+16.4$\xspace}
\newcommand{\NGNthreeFifty}{$+4.3$\xspace}
\newcommand{\NGNthreeFiftyLo}{$-3.7$\xspace}
\newcommand{\NGNthreeFiftyHi}{$+12.2$\xspace}
\newcommand{\NGNfourEst}{$-5.0$\xspace}
\newcommand{\NGNfourEstLo}{$-9.6$\xspace}
\newcommand{\NGNfourEstHi}{$-0.7$\xspace}

\newcommand{\NGNfourEighteen}{$-2.4$\xspace}
\newcommand{\NGNfourEighteenLo}{$-9.2$\xspace}
\newcommand{\NGNfourEighteenHi}{$+3.7$\xspace}
\newcommand{\NGNfourFifty}{$-7.5$\xspace}
\newcommand{\NGNfourFiftyLo}{$-14.2$\xspace}
\newcommand{\NGNfourFiftyHi}{$-1.1$\xspace}

\newcommand{\NGNmodels}{8\xspace}
\newcommand{\NGNgainEighteen}{$+34.2$\xspace}

\newcommand{\NGNgainEighteenFrozen}{$+40.2$\xspace}
\newcommand{\NGNgainFifty}{$+33.0$\xspace}

\newcommand{\NGNgainFiftyFrozen}{$+42.3$\xspace}
\newcommand{\NGNgainInter}{$-1.2$\xspace}
\newcommand{\NGNgainInterLo}{$-8.3$\xspace}
\newcommand{\NGNgainInterHi}{$+6.5$\xspace}

\newcommand{\NGNunaugLightLo}{46\xspace}
\newcommand{\NGNunaugLightHi}{55\xspace}

\newcommand{\NvlaSightedBase}{67--72\xspace}
\newcommand{\NvlaFloorBase}{65--68\xspace}
\newcommand{\NvlaOfficialBase}{71\xspace}
\newcommand{\NvlaViewBelow}{24--30\xspace}
\newcommand{\NvlaBgBelow}{13--19\xspace}
\newcommand{\NvlaNoiseBelow}{42\xspace}

\newcommand{\NvlaRecovered}{15--17\xspace}
\newcommand{\NvlaOfficialView}{29\xspace}
\newcommand{\NvlaFloorView}{62--63\xspace}

\newcommand{\NvlaGateStdMean}{71.3\xspace}
\newcommand{\NvlaGateStdSuites}{80/80/70/55\xspace}
\newcommand{\NvlaGateStdN}{80\xspace}
\newcommand{\NvlaGateOursMean}{71.4\xspace}
\newcommand{\NvlaGateOursSuites}{81/86/81/38\xspace}
\newcommand{\NvlaPaperLibero}{87.3\xspace}
\newcommand{\NvlaPaperSuites}{90/96/92/71\xspace}
\newcommand{\NvlaBarOld}{82.3\xspace}
\newcommand{\NvlaBarNew}{66.4\xspace}
\newcommand{\NvlaTrainHours}{7.9--8.2\xspace}
\newcommand{\NvlaTrainGpuHours}{65\xspace}
\newcommand{\NvlaEvalJobHours}{35\xspace}
\newcommand{\NvlaEvalEpisodes}{5{,}088\xspace}

\usepackage{placeins}

\definecolor{cvprblue}{rgb}{0.21,0.49,0.74}
\usepackage[pagebackref,breaklinks,colorlinks,allcolors=cvprblue]{hyperref}

\makeatletter
\patchcmd{\@maketitle}{\vspace*{24pt}}{\vspace*{12pt}}{}{}
\patchcmd{\abstract}{\centerline{\large\bf Abstract}\vspace*{12pt}}{}{}{}
\makeatother

\title{When Does Looking Help?\\
Measuring Visuomotor Policies Against a Blind Floor}

\author{
Zhenghan Song$^{1,2}$\quad
Kai Yao$^{3}$\quad
Fengshuo Liu$^{4}$\quad
Zeyuan Wang$^{5}$\\
Yitao Ye$^{6}$\quad
Jinghuai Lin$^{2,7}$\quad
Zhen Chen$^{8,*}$\\[3pt]
{\small
$^{1}$Cornell University\quad
$^{2}$EncoSmart Technology (Beijing) Co., Ltd.\quad
$^{3}$Zhejiang University}\\[-1pt]
{\small
$^{4}$Imperial College London\quad
$^{5}$Shanghai Jiao Tong University\quad
$^{6}$The University of Tokyo}\\[-1pt]
{\small
$^{7}$Research Institute of Tsinghua, Pearl River Delta\quad
$^{8}$Tsinghua University}
}

\begin{document}
\raggedbottom
\twocolumn[{%
\renewcommand\twocolumn[1][]{#1}%
\vspace{-1.6em}%
\maketitle
\begin{center}
  \vspace{-2.0em}
  \includegraphics{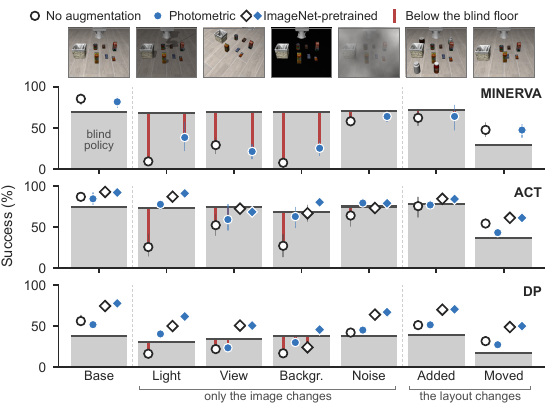}\hfill
  \includegraphics{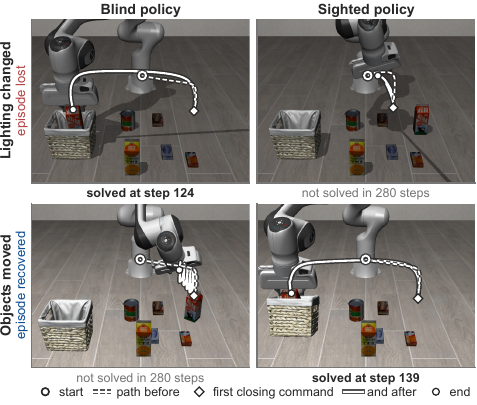}
  \captionof{figure}{\textbf{The blind floor sorts the perturbations.}
  Left: success per perturbation family of \liberoplus for the blind policies (gray bars: mean over sizes or heads and seeds 1000 and 2000) and for sighted policies (markers: mean over the configurations of a family, whiskers span them; red: the shortfall below the floor), below the first observation of one task under each family.
  The blind policies lose success only when objects are moved; unaugmented sighted policies fall below them under lighting, viewpoint and background changes and beat them when objects are moved.
  Right: last frame and gripper path (dashed up to the first closing command) of one episode of each kind for the blind and unaugmented sighted MINERVA \cfive (seed 1000), chosen by rules fixed before rendering (supplement).
  Under a lighting change the sighted policy closes its gripper beside the milk and never lifts it; after the milk moves \NepMilkMove{}\,cm and the basket \NepBasketMove{}\,cm, the blind policy's grasp misses the milk.}
  \label{fig:floor}
\end{center}
\vspace{-1.0em}

\vspace{0.5em}
\centerline{\large\bfseries Abstract}
\vspace{0.55em}
}]
\begingroup
\renewcommand{\thefootnote}{\fnsymbol{footnote}}
\footnotetext[1]{Corresponding author: \href{mailto:zhen-che21@mails.tsinghua.edu.cn}{zhen-che21@mails.tsinghua.edu.cn}\\
\hspace*{1.8em}First author: \href{mailto:zs448@cornell.edu}{zs448@cornell.edu}}
\endgroup
\begin{abstract}
Success under a perturbation is commonly read as a measure of how well a visuomotor policy uses its camera.
We test this reading by giving each policy a \emph{blind} counterpart, trained and evaluated by the same recipe but with every camera image zeroed.
On LIBERO, blind MINERVA and ACT policies solve \NfloorBaseLo--\NfloorBaseHi\% of unperturbed episodes, a floor that no change of lighting, viewpoint, background or sensor noise can lower.
Yet under lighting and background changes, sighted policies of the same families trained without augmentation solve \NunaugBelowLo to \NunaugBelowHi points \emph{fewer} episodes than their blind counterparts; with the image unperturbed, the same policies solve most of these episodes.
Moving objects is the only perturbation we evaluate that lowers the blind policy's success, and there sighted policies recover only \NrescueMovedLo--\NrescueMovedHi\% of the episodes it fails.
Across \NpoliciesTotal policies of three families, much of what augmentation and pretraining buy under changes of appearance is ground that a blind policy never lost.
Where the blind policy fails, the two part ways: in tests registered before scoring, photometric augmentation lowers the recovery in ACT, whereas an ImageNet-initialized encoder raises it.
A vision-language-action model, SmolVLA, also falls below its floor under changes of viewpoint, background and sensor noise.
We therefore recommend reporting a blind floor with every LIBERO-style robustness evaluation.
\end{abstract}

\clearpage
\flushbottom
\section{Introduction}
\label{sec:intro}

\begin{figure*}[t]
  \centering
  \includegraphics[width=\textwidth]{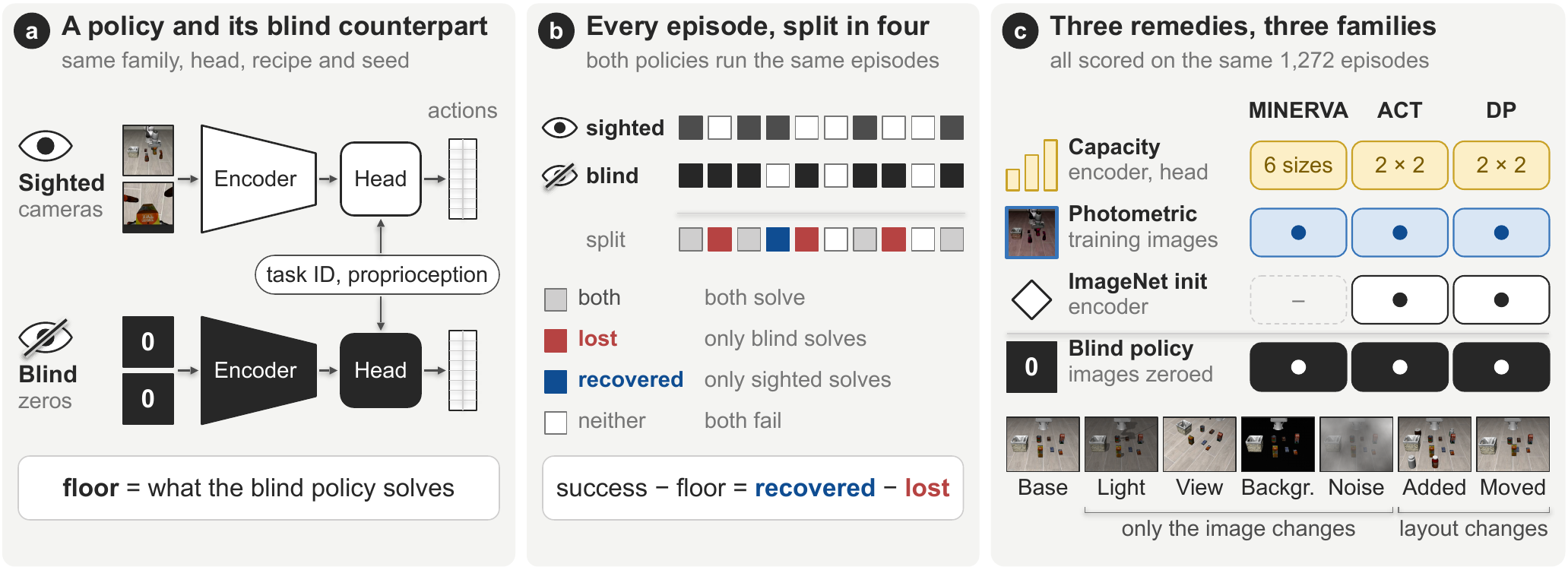}
    \caption{\textbf{Study design.}
\textbf{(a)} Every sighted policy has a blind counterpart of its family, head and training seed, whose camera images are zeros during training and evaluation; both read the task identity and the proprioceptive state and predict a 16-step chunk of 7-D actions.
\textbf{(b)} Both run the same 1{,}272 episodes, and every episode of a sighted model is classed by whether it and its blind counterpart solve it: \emph{lost} if only the blind policy does, \emph{recovered} if only the sighted one does; a policy's distance from its floor is what it recovers minus what it loses (the ten episodes are an illustration).
\textbf{(c)} Remedies per family: capacity (six MINERVA sizes; two encoders by two heads in ACT and DP), photometric augmentation of every configuration, and ImageNet initialization of the ACT and DP encoders with the larger heads; MINERVA also has geometric arms.
The episodes cover base scenes and six perturbation types (thumbnails as in \cref{fig:floor}).}
  \label{fig:method}
\end{figure*}

Manipulation policies that solve LIBERO~\cite{liu2023libero} are now routinely re-evaluated under perturbations, and their success falls far.
\liberoplus~\cite{fei2025liberoplus} changes the lighting, the camera, the background and the object layout, and nine of the ten vision-language-action models (VLAs) evaluated on it solve 0.1--56\% of its camera-viewpoint tasks.
MINERVA~\cite{sendai2026minerva}, a 0.54M-parameter policy trained from scratch to over 95\% average success on LIBERO, solves 1--7\% of the lighting tasks across \chalf--\cfive parameters, as its authors report.

Such numbers do not tell whether looking at the image helped: LIBERO starts each task from nearly the same configuration, so a policy can complete many episodes without looking~\cite{chen2026simple}.
We make this explicit with a \emph{blind} policy, trained and evaluated like the sighted one but with every camera image replaced by zeros, so that it acts on the task identity and the robot's proprioception alone.
Blind MINERVA and ACT policies solve \NfloorBaseLo--\NfloorBaseHi\% of unperturbed episodes, a floor that no change of lighting, viewpoint, background or sensor noise can lower.
Against this floor, a sighted policy that solves 5\% of the lighting episodes does far worse than one that never looks: unaugmented MINERVA policies fail \NlostShareMinervaLo--\NlostShareMinervaHi\% of the lighting episodes that their blind counterparts solve.
Single-modality baselines play this role in embodied navigation and question answering~\cite{thomason2019shifting,savva2019habitat}; we bring them to visuomotor robustness to ask when looking helps.

The blind policy also sorts the perturbations (\cref{fig:floor}): changes of lighting, viewpoint, background and sensor noise alter only the image, and added distractors, which could obstruct its motion, do not lower its success either.
Only moving objects, which alters what the policy must do, lowers its success, by \NfloorMovedDropLo to \NfloorMovedDropHi points.
We therefore split the episodes of every sighted policy by what its blind counterpart does: where the blind policy succeeds, vision is not needed, and a sighted failure is \emph{lost}; where it fails, a sighted success is \emph{recovered}.

With this split we measure three remedies, \emph{capacity}, \emph{image augmentation}~\cite{laskin2020rad,kostrikov2021drq,hansen2021soda} and \emph{pretrained representations}~\cite{parisi2022unsurprising,nair2022r3m}, in three policy families: MINERVA, ACT~\cite{zhao2023act} and Diffusion Policy (DP)~\cite{chi2023diffusionpolicy} (\cref{fig:method}).
All models share data, recipe and training length.
MINERVA spans six sizes and four augmentation arms; ACT and DP cross two encoders with two heads, and their larger heads are also trained from an ImageNet-initialized encoder.
Every model is scored on the same 1{,}272 paired episodes, with predictions registered before scoring.

Four findings emerge (\cref{fig:floor,fig:vision,tab:blind}).
\textbf{(i) Where vision is not needed, the image misleads.}
Under lighting and background changes, sighted MINERVA and ACT policies trained without augmentation solve \NunaugBelowLo to \NunaugBelowHi points fewer episodes than their blind counterparts, and DP \NunaugBelowDPLo to \NunaugBelowDPHi (\NlongBelowLightDp under lighting after five times longer training).
Of the episodes MINERVA and ACT lose, \NtwinLo--\NtwinHi\% are ones they solve from the same state in an unperturbed scene.
Capacity alone barely helps: from \chalf to \cfive, unaugmented lighting success rises by \NcapFullLight points.
\textbf{(ii) Where the blind policy fails, sighted policies recover only part.}
When objects are moved, sighted policies beat the floor by \NmovedAboveLo to \NmovedAboveHi points, yet they recover only \NrescueMovedLo--\NrescueMovedHi\% of the episodes the blind policy fails.
A registered test shows that the farther the objects move, the less is recovered.
\textbf{(iii) Augmentation can trade one side for the other.}
Photometric augmentation lifts ACT and DP to their floors under lighting changes, and MINERVA part of the way, more the larger the model.
In ACT and DP it also lowers the recovery when objects are moved.
In ACT this price survives five times longer training and, though smaller, a group-normalized encoder.
\textbf{(iv) Pretraining improves both sides.}
An ImageNet-pretrained encoder lifts ACT and DP to or above their floors under lighting changes without any augmentation.
It also raises the share of moved-object episodes recovered, by \NrescuePtActMean points in ACT and \NrescuePtDpMean in DP, and both gains remain after five times longer training.

Read against the floor, much of what augmentation and pretraining buy under changes of appearance brings a sighted policy back to what a blind one already achieves.
The same reading applies to vision-language-action models: the camera-viewpoint scores of those nine VLAs lie below the \NfloorViewLo--\NfloorViewHi\% that our blind MINERVA and ACT policies reach on our panel, and SmolVLA~\cite{shukor2025smolvla} falls below its own floor under changes of viewpoint, background and sensor noise (\cref{sec:discussion}).
Because the blind policy keeps its success under five of the six perturbations of \liberoplus that we evaluate, we recommend reporting a blind floor with every robustness evaluation on LIBERO-style benchmarks.

\noindent\textbf{Contributions.}
\begin{itemize}
  \item A blind floor for every family and head and for SmolVLA, against which each episode of a sighted policy is read, alongside the same policy in an unperturbed scene (\cref{sec:blind,sec:misled,sec:discussion}).
  \item An audit of \liberoplus: only moved objects lowers the floor, so the other five families test mainly whether the image misleads a policy (\cref{sec:floor,sec:misled}).
  \item Evidence from \NpoliciesTotal policies, with registered predictions, that augmentation mostly regains ground lost below the floor and in ACT costs recovery, while pretraining improves both (\cref{sec:augmentation,sec:pretraining,sec:prereg}).
\end{itemize}
The panel, the per-episode outcomes and our code will be released.

\section{Related work}
\label{sec:related}

\noindent\textbf{Robustness benchmarks for manipulation.}
LIBERO~\cite{liu2023libero} is close to saturated, which motivated suites that keep the tasks but change the conditions.
\liberoplus~\cite{fei2025liberoplus} perturbs camera viewpoint, robot initialization, language, lighting, background, sensor noise and object layout, and LIBERO-PRO~\cite{zhou2025liberopro} perturbs objects, positions, semantics and environments to separate memorization from generalization.
Concurrent suites add faults of the hardware setup~\cite{cui2026liberorig} and runtime interventions~\cite{zhou2026liberopro2}.
The Colosseum~\cite{pumacay2024colosseum} and Xie \etal~\cite{xie2024decomposing} vary visual factors one at a time and find that they differ widely in difficulty.
These benchmarks compare existing models; we vary the training interventions within three families under a fixed panel, read the result against a blind floor, and use the floor to tell which perturbation families can be solved without vision.

\noindent\textbf{Single-modality baselines.}
Visual question answering was rebalanced after models were found to answer from language priors without looking at the image~\cite{goyal2017making}.
In vision-and-language navigation and embodied question answering, models that ignore one modality outperform published baselines, which led to the recommendation to report such baselines alongside multimodal models~\cite{thomason2019shifting}, and blind agents are a standard control in embodied navigation~\cite{savva2019habitat}.
For manipulation, LIBERO-PRO argues that high LIBERO success can reflect memorization rather than generalization~\cite{zhou2025liberopro}.
A probe that reads the task index instead of the instruction comes within a point of the best reported results on three of LIBERO's four suites~\cite{jiang2026benchmarking}.
A small one-step policy without images still solves 82--96\% of the Spatial, Object and Goal episodes and 32\% of the long-horizon ones~\cite{chen2026simple}.
At test time, in contrast, replacing every camera image with a black frame drives VLAs on LIBERO to nearly zero success~\cite{fei2025liberoplus}, and removing one of two views leaves six foundation models at 10--29\% on average over the two views~\cite{li2026liberovpro}.
Such tests measure how much a policy \emph{relies} on its images; a policy trained without them~\cite{chen2026simple} measures how much of the benchmark \emph{needs} them.
We train the blind policy with each family's own recipe and evaluate it under every perturbation family, both as the zero point against which every remedy is measured and to split each policy's episodes by whether its blind counterpart solves them.

\noindent\textbf{Capacity and augmentation.}
Compact policies trained from scratch, from ACT~\cite{zhao2023act} and Diffusion Policy~\cite{chi2023diffusionpolicy} to MINERVA~\cite{sendai2026minerva}, match much larger models in distribution; MINERVA's audit finds that capacity improves camera robustness but leaves lighting and background success below 10\%.
Random crops, shifts and color jitter are standard in pixel-based control and imitation~\cite{laskin2020rad,kostrikov2021drq,hansen2021soda,mandlekar2021robomimic}.
In image classification, no single intervention helps against every shift~\cite{hendrycks2021many}, and the absolute benefit of augmentation grows with model width~\cite{geiping2023augmentations}; we find this multiplier in MINERVA, but not in ACT or DP.

\noindent\textbf{Pretrained representations for control.}
Frozen encoders pretrained on images or human video can match ground-truth state for control~\cite{parisi2022unsurprising,nair2022r3m}, yet a learning-from-scratch baseline with augmentation is competitive with them~\cite{hansen2023pretraining}, and representations designed for control do not generalize better under visual shifts than standard vision models~\cite{burns2024pretrained}.
On \liberoplus, OpenVLA-OFT~\cite{kim2025openvlaoft} and $\pi_0$~\cite{black2024pi0} keep most of their success under lighting changes, which the benchmark's authors tie to the wrist camera, and fine-tuning on perturbed demonstrations closes much of the camera gap~\cite{fei2025liberoplus}.
We train an ImageNet-initialized ResNet~\cite{he2016resnet,deng2009imagenet} with the rest of the policy and measure, against the blind floor, how much of augmentation it replaces and how much more it recovers.

\section{Experimental design}
\label{sec:setup}

We change one remedy at a time inside three policy families and evaluate every model on the same paired panels (\cref{fig:method}).

\subsection{Policy families}
\label{sec:policy}
All families read the agent-view and wrist cameras ($128{\times}128$ crops of $144{\times}144$ frames), the 8-D proprioceptive state and the task identity, and predict a 16-step chunk of 7-D actions.
\textbf{MINERVA}~\cite{sendai2026minerva} pools spatial-softmax keypoints from a small CNN, FiLM-conditioned on task and view, and conditions an AdaLN-Zero head on them; it regresses the chunk with an L1 loss and replans at every step with temporal ensembling (coefficient 0.01).
We train the released sizes \chalf, \cone and \cfive, an \cten model that widens \cfive by half, and two larger ones of 19.5M and 43.8M parameters (architectures in the supplement).
\textbf{ACT}~\cite{zhao2023act} encodes the camera images with a ResNet-18 or ResNet-50~\cite{he2016resnet} and predicts the chunk with a transformer of width 128 or 512, with an L1 loss and the same execution as MINERVA.
\textbf{DP}~\cite{chi2023diffusionpolicy} uses the same encoders and a small or large 1-D U-Net, trained as a denoising diffusion model with 100 steps (DDPM) and sampled with 10 DDIM steps, executing 8 of the 16 predicted actions.
ACT and DP receive the task as a one-hot input.
ACT's from-scratch encoders have no normalization layers and DP's use group normalization (supplement).
Their encoder$\times$head grids span 19--65M (ACT) and 41--303M (DP) parameters; the supplement lists every configuration.

\subsection{Remedies}
\label{sec:remedies}
\textbf{Capacity} is the MINERVA size, and the encoder and head of ACT and DP.
\textbf{Augmentation} is applied to training images only, on top of the recipe's random crop, with strengths fixed before any model was scored.
Photometric augmentation draws brightness and contrast factors in $[0.4,1.6]$, saturation in $[0.2,1.8]$ and a hue shift in $[-0.1,0.1]$; geometric augmentation is a random affine transform (rotation within $\pm5^\circ$, translation up to 5\%), and MINERVA also combines the two.
\textbf{Pretraining} initializes the ACT and DP encoders of the larger heads with ImageNet weights~\cite{deng2009imagenet} (torchvision \texttt{IMAGENET1K\_V1}) and trains them with the rest of the policy; the pretrained DP keeps batch normalization, as in its reference implementation.
As published, ACT initializes its encoder from ImageNet~\cite{zhao2023act} and DP trains it from scratch~\cite{chi2023diffusionpolicy}.
Every configuration is trained without augmentation and with photometric augmentation, with training seeds 1000 and 2000; at the three released MINERVA sizes these two arms have three more seeds (3000--5000).
All models are trained on the LIBERO demonstrations of the four suites (LeRobot release~\cite{cadene2024lerobot}) with batch size 128 for 20{,}000 (20k) Adam updates at a learning rate of $10^{-4}$, under a cosine schedule defined over 100{,}000 (100k) updates (supplement).
MINERVA's two main arms and the largest ACT and DP configurations are also trained to 100{,}000 updates (\cref{sec:augmentation,sec:pretraining}).

\subsection{Blind floor}
\label{sec:blind}
A blind policy has the architecture and recipe of its family, but every camera image is replaced by zeros during training and evaluation.
It therefore acts on the task identity and the proprioceptive state alone; no change of appearance can affect it, and a perturbation lowers its success only by changing what it must do.
We train blind policies at the three released MINERVA sizes and, with the ResNet-18 encoder, for both heads of ACT and DP, each with seeds 1000 and 2000.
With zeroed images the encoder carries no information, so the blind policy of a head also serves configurations with the larger encoder.

\noindent\textbf{Lost and recovered episodes.}
Each sighted model is compared with the blind policy of its family, head and training seed.
Of the episodes the blind policy solves, those the sighted model fails are \emph{lost}: vision is not needed to solve them.
Of the episodes the blind policy fails, those the sighted model solves are \emph{recovered}.
We calibrate the split with a second blind seed, which solves \NblindPairMoved\% of the moved-object episodes that the first one fails and \NblindPairBase\% on base scenes (per family in \cref{fig:vision}).
We report the share of each set and compare the recovery of two sighted models that share a blind policy on the same episodes.

\begin{table*}[t]
  \caption{\textbf{Success relative to the blind floor} (percentage points, pp): sighted policy minus the blind policy of its family on the same episodes, mean over training seeds 1000 and 2000, without augmentation (none) and with photometric augmentation (photo.).
  $^{*}$ and shading: both seeds' 95\% intervals exclude zero, below (red) or above (blue) the floor.
  $^{a}$: compared with the blind policy of the same head with the ResNet-18 encoder.
  $^{b}$: fine-tuned for 100k updates by its own LIBERO recipe, which has no augmentation, reading the instruction in place of the task index (\cref{sec:discussion}).
  Last block: the largest configurations after 100k updates, against blind policies trained as long, on base scenes, lighting and moved objects.
  Per-seed values, the remaining families and the floors themselves are in the supplement.}
  \label{tab:blind}
  \centering
  \small
  \setlength{\tabcolsep}{6.2pt}
\begin{tabular}{@{}llrrrrrrrrrr@{\hspace{4pt}}}
\toprule
 & & \multicolumn{2}{c}{Base} & \multicolumn{2}{c}{Lighting} & \multicolumn{2}{c}{Viewpoint} & \multicolumn{2}{c}{Background} & \multicolumn{2}{c}{Moved obj.} \\
\cmidrule(lr){3-4}\cmidrule(lr){5-6}\cmidrule(lr){7-8}\cmidrule(lr){9-10}\cmidrule(lr){11-12}
Family & Encoder$\,\cdot\,$head & none & photo. & none & photo. & none & photo. & none & photo. & none & photo. \\
\midrule
\multicolumn{12}{@{}l}{\emph{Trained from scratch}} \\
MINERVA & 0.54M & \cellcolor{abovefloor}$+13.1$\rlap{$^{*}$} & $+8.9$ & \cellcolor{belowfloor}$-58.0$\rlap{$^{*}$} & \cellcolor{belowfloor}$-42.9$\rlap{$^{*}$} & \cellcolor{belowfloor}$-44.3$\rlap{$^{*}$} & \cellcolor{belowfloor}$-50.6$\rlap{$^{*}$} & \cellcolor{belowfloor}$-61.0$\rlap{$^{*}$} & \cellcolor{belowfloor}$-48.8$\rlap{$^{*}$} & $+13.5$ & \cellcolor{abovefloor}$+12.5$\rlap{$^{*}$} \\
 & 0.99M & \cellcolor{abovefloor}$+23.5$\rlap{$^{*}$} & \cellcolor{abovefloor}$+19.6$\rlap{$^{*}$} & \cellcolor{belowfloor}$-58.9$\rlap{$^{*}$} & \cellcolor{belowfloor}$-28.3$\rlap{$^{*}$} & \cellcolor{belowfloor}$-36.0$\rlap{$^{*}$} & \cellcolor{belowfloor}$-45.2$\rlap{$^{*}$} & \cellcolor{belowfloor}$-58.3$\rlap{$^{*}$} & \cellcolor{belowfloor}$-41.7$\rlap{$^{*}$} & \cellcolor{abovefloor}$+20.3$\rlap{$^{*}$} & \cellcolor{abovefloor}$+23.3$\rlap{$^{*}$} \\
 & 4.89M & \cellcolor{abovefloor}$+12.2$\rlap{$^{*}$} & \cellcolor{abovefloor}$+9.2$\rlap{$^{*}$} & \cellcolor{belowfloor}$-61.3$\rlap{$^{*}$} & \cellcolor{belowfloor}$-19.6$\rlap{$^{*}$} & \cellcolor{belowfloor}$-40.8$\rlap{$^{*}$} & \cellcolor{belowfloor}$-48.8$\rlap{$^{*}$} & \cellcolor{belowfloor}$-67.6$\rlap{$^{*}$} & \cellcolor{belowfloor}$-43.5$\rlap{$^{*}$} & \cellcolor{abovefloor}$+21.0$\rlap{$^{*}$} & \cellcolor{abovefloor}$+18.5$\rlap{$^{*}$} \\
\addlinespace[2pt]
ACT & R18\,$\cdot$\,128 & \cellcolor{abovefloor}$+15.8$\rlap{$^{*}$} & \cellcolor{abovefloor}$+19.9$\rlap{$^{*}$} & \cellcolor{belowfloor}$-56.8$\rlap{$^{*}$} & $+3.9$ & \cellcolor{belowfloor}$-18.8$\rlap{$^{*}$} & $-15.8$ & \cellcolor{belowfloor}$-46.4$\rlap{$^{*}$} & $-16.7$ & \cellcolor{abovefloor}$+19.3$\rlap{$^{*}$} & $+8.3$ \\
 & R50\,$\cdot$\,128$^{a}$ & \cellcolor{abovefloor}$+19.6$\rlap{$^{*}$} & \cellcolor{abovefloor}$+13.7$\rlap{$^{*}$} & \cellcolor{belowfloor}$-54.5$\rlap{$^{*}$} & \cellcolor{abovefloor}$+10.4$\rlap{$^{*}$} & \cellcolor{belowfloor}$-31.0$\rlap{$^{*}$} & \cellcolor{belowfloor}$-24.7$\rlap{$^{*}$} & \cellcolor{belowfloor}$-52.1$\rlap{$^{*}$} & $0.0$ & \cellcolor{abovefloor}$+20.3$\rlap{$^{*}$} & $+7.0$ \\
 & R18\,$\cdot$\,512 & $+7.1$ & $+5.4$ & \cellcolor{belowfloor}$-34.5$\rlap{$^{*}$} & $+5.7$ & $-12.5$ & $0.0$ & \cellcolor{belowfloor}$-30.1$\rlap{$^{*}$} & $+3.0$ & \cellcolor{abovefloor}$+15.5$\rlap{$^{*}$} & $+6.5$ \\
 & R50\,$\cdot$\,512$^{a}$ & $+6.8$ & $+0.6$ & \cellcolor{belowfloor}$-46.4$\rlap{$^{*}$} & $-4.2$ & \cellcolor{belowfloor}$-25.3$\rlap{$^{*}$} & \cellcolor{belowfloor}$-19.6$\rlap{$^{*}$} & \cellcolor{belowfloor}$-36.3$\rlap{$^{*}$} & $-8.6$ & $+14.3$ & $+3.3$ \\
\addlinespace[2pt]
DP & R18\,$\cdot$\,S & \cellcolor{abovefloor}$+25.6$\rlap{$^{*}$} & \cellcolor{abovefloor}$+18.2$\rlap{$^{*}$} & $-11.3$ & $+8.0$ & \cellcolor{belowfloor}$-11.6$\rlap{$^{*}$} & $-9.2$ & \cellcolor{belowfloor}$-24.4$\rlap{$^{*}$} & $-8.0$ & \cellcolor{abovefloor}$+20.3$\rlap{$^{*}$} & \cellcolor{abovefloor}$+13.5$\rlap{$^{*}$} \\
 & R50\,$\cdot$\,S$^{a}$ & $+15.8$ & $+14.0$ & \cellcolor{belowfloor}$-13.1$\rlap{$^{*}$} & \cellcolor{abovefloor}$+12.2$\rlap{$^{*}$} & $-9.8$ & $-6.5$ & \cellcolor{belowfloor}$-16.4$\rlap{$^{*}$} & $-3.0$ & \cellcolor{abovefloor}$+14.3$\rlap{$^{*}$} & \cellcolor{abovefloor}$+10.8$\rlap{$^{*}$} \\
 & R18\,$\cdot$\,L & $+17.6$ & $+12.2$ & \cellcolor{belowfloor}$-19.0$\rlap{$^{*}$} & $+8.3$ & \cellcolor{belowfloor}$-17.0$\rlap{$^{*}$} & $-10.1$ & \cellcolor{belowfloor}$-24.4$\rlap{$^{*}$} & $-13.4$ & $+14.5$ & \cellcolor{abovefloor}$+11.3$\rlap{$^{*}$} \\
 & R50\,$\cdot$\,L$^{a}$ & \cellcolor{abovefloor}$+15.2$\rlap{$^{*}$} & $+12.5$ & \cellcolor{belowfloor}$-15.2$\rlap{$^{*}$} & $+9.2$ & $-8.9$ & \cellcolor{belowfloor}$-15.2$\rlap{$^{*}$} & \cellcolor{belowfloor}$-21.1$\rlap{$^{*}$} & $-9.2$ & $+8.5$ & $+4.5$ \\
\midrule
\multicolumn{12}{@{}l}{\emph{ImageNet-pretrained encoder}} \\
ACT & R18\,$\cdot$\,512 & \cellcolor{abovefloor}$+17.0$\rlap{$^{*}$} & \cellcolor{abovefloor}$+15.2$\rlap{$^{*}$} & $+7.4$ & $+13.1$ & $-6.8$ & \cellcolor{belowfloor}$-11.3$\rlap{$^{*}$} & \cellcolor{belowfloor}$-13.7$\rlap{$^{*}$} & $+6.0$ & \cellcolor{abovefloor}$+22.5$\rlap{$^{*}$} & \cellcolor{abovefloor}$+24.8$\rlap{$^{*}$} \\
 & R50\,$\cdot$\,512$^{a}$ & \cellcolor{abovefloor}$+14.0$\rlap{$^{*}$} & \cellcolor{abovefloor}$+14.3$\rlap{$^{*}$} & \cellcolor{abovefloor}$+14.9$\rlap{$^{*}$} & \cellcolor{abovefloor}$+17.3$\rlap{$^{*}$} & $-3.0$ & $-6.5$ & $+5.7$ & $+12.8$ & \cellcolor{abovefloor}$+25.5$\rlap{$^{*}$} & \cellcolor{abovefloor}$+23.3$\rlap{$^{*}$} \\
\addlinespace[2pt]
DP & R18\,$\cdot$\,L & \cellcolor{abovefloor}$+36.6$\rlap{$^{*}$} & \cellcolor{abovefloor}$+42.0$\rlap{$^{*}$} & \cellcolor{abovefloor}$+19.0$\rlap{$^{*}$} & \cellcolor{abovefloor}$+31.0$\rlap{$^{*}$} & \cellcolor{abovefloor}$+10.7$\rlap{$^{*}$} & \cellcolor{abovefloor}$+17.6$\rlap{$^{*}$} & $-14.3$ & $+6.5$ & \cellcolor{abovefloor}$+28.5$\rlap{$^{*}$} & \cellcolor{abovefloor}$+29.5$\rlap{$^{*}$} \\
 & R50\,$\cdot$\,L$^{a}$ & \cellcolor{abovefloor}$+36.9$\rlap{$^{*}$} & \cellcolor{abovefloor}$+38.1$\rlap{$^{*}$} & $+19.3$ & \cellcolor{abovefloor}$+30.7$\rlap{$^{*}$} & \cellcolor{abovefloor}$+19.3$\rlap{$^{*}$} & $+12.5$ & $-14.6$ & $+7.7$ & \cellcolor{abovefloor}$+30.8$\rlap{$^{*}$} & \cellcolor{abovefloor}$+32.0$\rlap{$^{*}$} \\
\midrule
SmolVLA & 0.45B$^{b}$ & $+3.0$ & -- & $-6.3$ & -- & \cellcolor{belowfloor}$-27.1$\rlap{$^{*}$} & -- & \cellcolor{belowfloor}$-15.8$\rlap{$^{*}$} & -- & $-3.5$ & -- \\
\midrule
\multicolumn{12}{@{}l}{\emph{After 100k updates, against blind policies trained as long}} \\
ACT & R50\,$\cdot$\,512$^{a}$ & \cellcolor{abovefloor}$+21.7$\rlap{$^{*}$} & \cellcolor{abovefloor}$+12.8$\rlap{$^{*}$} & \cellcolor{belowfloor}$-32.7$\rlap{$^{*}$} & \cellcolor{abovefloor}$+14.0$\rlap{$^{*}$} & -- & -- & -- & -- & \cellcolor{abovefloor}$+21.3$\rlap{$^{*}$} & $+11.5$ \\
 & R50\,$\cdot$\,512$^{a}$, pretrained & \cellcolor{abovefloor}$+22.3$\rlap{$^{*}$} & \cellcolor{abovefloor}$+25.3$\rlap{$^{*}$} & \cellcolor{abovefloor}$+23.8$\rlap{$^{*}$} & \cellcolor{abovefloor}$+21.4$\rlap{$^{*}$} & -- & -- & -- & -- & \cellcolor{abovefloor}$+32.3$\rlap{$^{*}$} & \cellcolor{abovefloor}$+31.5$\rlap{$^{*}$} \\
\addlinespace[2pt]
DP & R50\,$\cdot$\,L$^{a}$ & \cellcolor{abovefloor}$+16.4$\rlap{$^{*}$} & \cellcolor{abovefloor}$+15.5$\rlap{$^{*}$} & \cellcolor{belowfloor}$-42.0$\rlap{$^{*}$} & $+9.2$ & -- & -- & -- & -- & \cellcolor{abovefloor}$+19.5$\rlap{$^{*}$} & \cellcolor{abovefloor}$+18.5$\rlap{$^{*}$} \\
 & R50\,$\cdot$\,L$^{a}$, pretrained & \cellcolor{abovefloor}$+18.8$\rlap{$^{*}$} & \cellcolor{abovefloor}$+20.5$\rlap{$^{*}$} & $-0.9$ & \cellcolor{abovefloor}$+16.7$\rlap{$^{*}$} & -- & -- & -- & -- & \cellcolor{abovefloor}$+26.8$\rlap{$^{*}$} & \cellcolor{abovefloor}$+28.3$\rlap{$^{*}$} \\
\bottomrule
\end{tabular}

\end{table*}

\subsection{Evaluation panels}
\label{sec:panel}
We evaluate in \liberoplus~\cite{fei2025liberoplus} with MuJoCo~\cite{todorov2012mujoco} 3.7.0 and EGL rendering.
The 504-episode panel contains 21 variants per suite of camera viewpoint, lighting and language; since all policies receive the task identity rather than text, language variants present unperturbed scenes, and we call them \emph{base scenes}.
The 768-episode extended panel adds background textures, sensor noise, added objects and moved objects (21 or 25 variants per suite).
Each variant is evaluated twice, from its saved initial states 0 and 1 (evaluation seeds 1000 and 1001; added- and moved-object variants have one saved state, which starts both runs), and every model sees exactly the same episodes.
An episode succeeds as soon as the goal condition of its task holds.

\subsection{Paired statistics and preregistration}
\label{sec:stats}
For two models and a perturbation family, we report the paired change in success in percentage points, together with the episodes that one model solves and the other fails; interactions are differences of such changes on the same episodes.
We obtain 95\% intervals with a stratified variant bootstrap (2{,}000 resamples of the variants within each suite$\times$family, keeping a variant's episodes and all compared models together).
They capture evaluation sampling for fixed trained models, and resampling whole tasks widens them by a median factor of \NtaskWidth (supplement).
Because training seeds vary as well, we report every comparison per seed and call an effect \emph{replicated} only when both seeds agree in sign and both intervals exclude zero.
Predictions were frozen with their decision rules before the models or quantities concerned were scored, trained or computed (supplement), and we report each as supported, refuted or inconclusive.
They concern the extended panel, the ACT and DP families, the pretrained encoders, the blind floors, the dependence of recovery on how far objects are moved, longer training and a normalized ACT encoder.
In the results, \prs{} marks a statement that a registered prediction supports; \cref{sec:prereg} summarizes the refuted ones, and the supplement lists every prediction with its verdict.

\section{Results}
\label{sec:results}

Paired changes are given in percentage points, one per training seed in increasing order of seed.

\subsection{The floor sorts the perturbations}
\label{sec:floor}

A policy that never sees an image solves many LIBERO episodes (\cref{fig:floor}).
Blind MINERVA and ACT policies solve \NfloorBaseLo--\NfloorBaseHi\% of base scenes, and blind DP policies \NfloorBaseDPLo--\NfloorBaseDPHi\%: each task starts from nearly the same configuration, and the proprioceptive state tells the policy where it is along the demonstrated motion.
Lighting, viewpoint, background and sensor noise alter only the image, so a blind policy's success under them differs from that on base scenes only through the tasks each family samples.
The outcomes bear this out: among episodes that share a task and an initial state, the ten blind MINERVA and ACT policies end the same way in \NinvarSame of \NinvarPairs pairs of variants.
Added objects are physical: relative to the same task's base scene they change \NaddedFlip\% of these outcomes, in both directions, and leave the success rate where it was (\NaddedFlipNet points).
When objects are moved, the memorized motion misses them, and the blind policies lose \NfloorMovedDropLo to \NfloorMovedDropHi points, ending at \NfloorMovedLo--\NfloorMovedHi\%.
Only this change lowers the floor.
Under the four that alter only the image, the floor is known from base scenes alone; added objects change which episodes the blind policy solves but not how many.
These five test mainly whether the image misleads a policy.

\subsection{Where vision is not needed, the image misleads}
\label{sec:misled}

Without augmentation, sighted policies fall far below the floor under lighting and background changes\prs{} (\cref{tab:blind}).
Under lighting changes, MINERVA and ACT fall \NunaugBelowLightLo to \NunaugBelowLightHi points below their floors, replicated in every configuration, and background textures cost them as much.
DP, whose floor is lower at 20k updates, falls \NunaugBelowDPLo to \NunaugBelowDPHi points below under the two changes; after 100k updates its largest configuration falls \NlongBelowLightDp points below under lighting (\cref{tab:blind}).
No policy trained from scratch exceeds its floor under viewpoint changes (best: \NcamScratchMax points).
Under sensor noise and added objects, sighted policies stay near their floors, and DP's sighted policies match or beat their floors on sensor noise.

\noindent\textbf{The image causes most of the losses.}
Over the five changes, unaugmented MINERVA and ACT policies lose \NlostIntactNoneMinervaActLo--\NlostIntactNoneMinervaActHi\% of the episodes their blind counterparts solve (\cref{fig:vision}), against \NlostBaseMinervaActLo--\NlostBaseMinervaActHi\% on base scenes.
A second blind policy loses only \NblindLostIntactMinerva\% (MINERVA) and \NblindLostIntactAct\% (ACT).
Under lighting changes alone, the sighted policies lose \NlostShareMinervaLo--\NlostShareMinervaHi\% (MINERVA) and \NlostShareActLo--\NlostShareActHi\% (ACT).
From the same initial state in base scenes, which differ only in the image, the same policies solve \NtwinLightMinerva\% (MINERVA) and \NtwinLightAct\% (ACT) of the lighting episodes they lose, and \NtwinBgMinerva\% and \NtwinBgAct\% of the background ones (supplement).
In DP, whose blind policies sample their actions, a second blind policy already loses \NblindLostIntactDp\%, nearly as many as its unaugmented sighted policies (\NlostIntactNoneDpLo--\NlostIntactNoneDpHi\%).

\noindent\textbf{Capacity alone does not close the gap.}
From \chalf to \cfive, unaugmented MINERVA gains \NcapFullLight points on lighting (\cref{fig:capacity}) and \NcapFullBg on background over five seeds.
Unaugmented MINERVA models with 11.0M to 43.8M parameters solve at most \NXLtwoHi\% of lighting episodes, far below the \cfive floor.
Nor does training by the original recipe: the released MINERVA checkpoints solve \NpubBaseMin--\NpubBaseMax\% of our base scenes and \NpubLightMin--\NpubLightMax\% of the lighting episodes (supplement).

\subsection{Where the blind policy fails, sighted policies recover only part}
\label{sec:needed}

\begin{figure}[t]
  \centering
  \includegraphics[width=\linewidth]{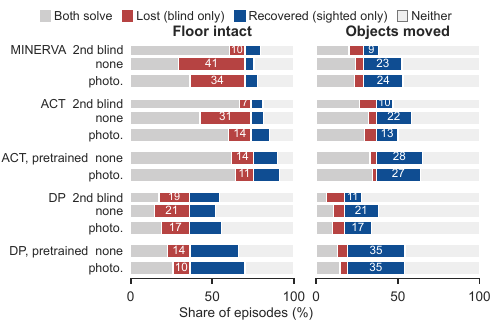}
  \caption{\textbf{Lost and recovered episodes.}
  Every episode of a sighted policy, split by whether it and its blind counterpart (same family, head and training seed) solve it; shares averaged over the configurations of a family and seeds 1000 and 2000.
  Rows marked 2nd blind: the blind policy of the other training seed in place of the sighted one, per family.
  Numbers are percentages of all episodes; the shares in the text are conditional: lost among the episodes the blind policy solves, recovered among those it fails.
  Left: the five changes that leave the floor intact, pooled; right: moved objects.
  Augmentation shrinks ACT's losses and the recoveries of ACT and DP, while DP's losses stay near those of its second blind policy; pretraining keeps the losses small and the recoveries large.}
  \label{fig:vision}
\end{figure}

When objects are moved, sighted policies trained from scratch beat their floor by \NmovedAboveLo to \NmovedAboveHi points with or without augmentation\prs.
The split shows where this margin comes from (\cref{fig:vision}).
In \NkeepOverRecoverCount configurations, sighted policies keep a larger share of the moved-object episodes that their blind counterparts solve (\NretainMovedLo--\NretainMovedHi\%) than they recover of those the blind policies fail (\NrescueMovedLo--\NrescueMovedHi\%, or \NrescueMovedScratchNoneLo--\NrescueMovedScratchNoneHi\% when trained from scratch without augmentation).
A second blind policy, which cannot use the image, recovers \NblindPairMoved\% of them.

\begin{figure}[t]
  \centering
  \includegraphics[width=\linewidth]{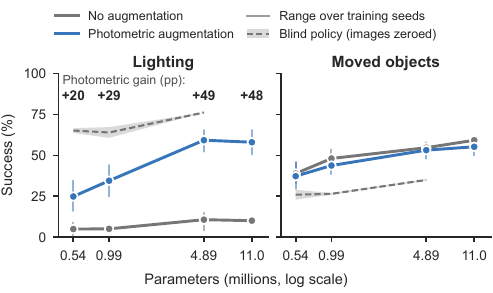}
  \caption{\textbf{In MINERVA, capacity multiplies what photometric augmentation buys, but not past the floor.}
  Success against parameters without (gray) and with (blue) photometric augmentation; markers are means over the training seeds (five; two at \cten), vertical ranges span the seeds, and the dashed line and band give the blind policy (mean and range over seeds 1000 and 2000).
  Under lighting changes the photometric gain grows from \NphotoLightSmall to \NphotoLightLarge points, yet the augmented models stay below the floor; when objects are moved, both arms beat it and gain with capacity.
  Base scenes, background and viewpoint are in the supplement.}
  \label{fig:capacity}
\end{figure}

\noindent\textbf{Capacity raises the recovery in MINERVA.}
Without augmentation and measured against the same blind policy, the \cfive model recovers \NrescueMinervaCommonLo to \NrescueMinervaCommonHi points more than the \chalf model, and MINERVA's moved-object success rises with capacity in both arms (\cref{fig:capacity}).

\begin{figure}[t]
  \centering
  \includegraphics[width=\linewidth]{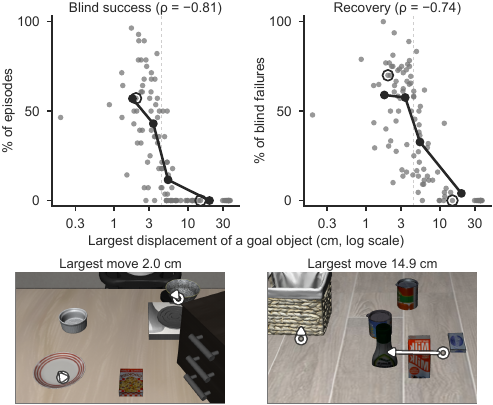}
  \caption{\textbf{The farther the objects move, the less is recovered.}
  Each point is a moved-object variant: blind success (left) and the share of blind failures that unaugmented sighted policies solve (right), pooled over families and seeds 1000 and 2000, against the largest displacement of a goal object; the line joins quartile means and the dotted line marks the median.
  Bottom: the variants closest to 2 and 15\,cm (ringed above), with the goal objects' positions in the original scene (circles) and their moves (arrows).}
  \label{fig:displacement}
\end{figure}

\noindent\textbf{How far the objects move predicts both} (\cref{fig:displacement}; registered before any displacement was computed).
Across the \NdispVariants moved-object variants, the objects named in the task's goal move by \NdispMin to \NdispMax{}\,cm.
The farther they move, the less often the blind policies succeed (Spearman $\rho={}$\NdmRhoOne) and the less of their failures the unaugmented sighted policies recover ($\rho={}$\NdmRhoTwo)\prs.
The coefficient is similar in each family and holds within tasks ($\rho={}$\NdmWithinRec; supplement).
Below the median displacement of \NdispMedian{}\,cm, the blind policies solve \NdispNearBlind\% of the episodes and the sighted policies recover \NdispNearRecovery\% of the rest; above it, \NdispFarBlind\% and \NdispFarRecovery\%.

\subsection{Augmentation: back to the floor, at a price}
\label{sec:augmentation}

Photometric augmentation lifts every sighted policy toward its floor under lighting changes, but how far depends on the family (\cref{fig:floor,tab:blind}).
ACT and DP reach it: their augmented configurations end at \NphotoFloorActDPLo to \NphotoFloorActDPHi points relative to their floors, replicated above it in \NphotoAboveFloorCells of \NphotoFloorCells configurations.
MINERVA does not: at \chalf, \cone and \cfive the augmented models remain \NphotoBelowSmall, \NphotoBelowMid and \NphotoBelowLarge points below the floor.

\noindent\textbf{Within MINERVA, capacity multiplies the gain} (\cref{fig:capacity}).
Photometric augmentation raises lighting success by \NphotoLightSmall points at \chalf, \NphotoLightMid at \cone and \NphotoLightLarge at \cfive (means over five seeds).
The capacity$\times$photometric interaction from \chalf to \cfive is positive and replicated in all five seeds.
It persists after 100k updates ($+38.7$\ci{29.2}{48.8} and $+33.3$\ci{23.2}{43.5})\prs, but is negative in ACT and not replicated in DP (supplement).

\noindent\textbf{Beyond lighting, augmentation restores the floor only in part.}
On background textures, photometric augmentation helps every family: the augmented ACT and DP configurations end at \NphotoBgActDPLo to \NphotoBgActDPHi points relative to their floors, whereas MINERVA's remain \NphotoBgMinervaLo to \NphotoBgMinervaHi points below (\cref{tab:blind}).
Under viewpoint changes, all four arms of the \cone MINERVA stay below the floor\prs.
Geometric augmentation narrows the gap from \NcOneNoneCamBelow to \NcOneGeomCamBelow points and photometric augmentation widens it to \NcOnePhotoCamBelow.

\noindent\textbf{The price appears where the blind policy fails.}
In ACT and DP, photometric augmentation lowers the recovery under moved objects in \NrescuePhotoActDpNeg of \NrescuePhotoActDpN configuration$\times$seed comparisons (\NrescuePhotoActDpMean points on average; \cref{fig:vision}).
In MINERVA the recovery does not move (\NrescuePhotoMinervaMean points on average).

\subsection{Pretraining improves both sides}
\label{sec:pretraining}

An ImageNet-pretrained encoder provides without augmentation what augmentation buys from scratch (\cref{fig:floor,tab:blind}).
Without augmentation, pretraining raises ACT's lighting success by \NPoneActEighteenA and \NPoneActEighteenB points with the ResNet-18 encoder and by \NPoneActFiftyA and \NPoneActFiftyB with the ResNet-50\prs.
The pretrained ACT policies reach \NptActEighteenLightRate\% and \NptActFiftyLightRate\% (\NptActEighteenLight and \NptActFiftyLight relative to the floor).
Photometric augmentation then adds far less on the pretrained encoder than from scratch: the difference between the two gains is \NPtwoActEighteenA and \NPtwoActEighteenB points with the ResNet-18 and \NPtwoActFiftyA and \NPtwoActFiftyB with the ResNet-50\prs.
The augmented pretrained models end at \NptActEighteenPhotoLight and \NptActFiftyPhotoLight relative to the floor.
The unaugmented pretrained ACT policies lose only \NlostSharePtActLo--\NlostSharePtActHi\% of the lighting episodes that the blind policy solves.

\noindent\textbf{Group normalization.}
In ACT this comparison also changes the normalization, from none to frozen ImageNet statistics (\cref{sec:policy}), so as a registered control we trained the from-scratch ACT encoders with group normalization (supplement).
Each effect shrinks but keeps its sign\prs.
Unaugmented, these policies end at \NGNoneEighteen and \NGNoneFifty points relative to the floor under lighting; pretraining raises their lighting success by \NGNtwoEighteen and \NGNtwoFifty points and their recovery by \NGNthreeEst, and augmentation changes the recovery by \NGNfourEst.

\noindent\textbf{DP follows the same pattern.}
Without augmentation, pretraining raises its lighting success by \NPoneDpEighteenA and \NPoneDpEighteenB points with the ResNet-18 and by \NPoneDpFiftyA and \NPoneDpFiftyB with the ResNet-50, to \NptDpEighteenLightRate\% and \NptDpFiftyLightRate\% (\NptDpEighteenLight and \NptDpFiftyLight relative to its floor)\prs.
Augmentation still adds to the pretrained DP, but about half as much as from scratch: the difference between the gains is \NPtwoDpEighteenA and \NPtwoDpEighteenB points with the ResNet-18 and \NPtwoDpFiftyA and \NPtwoDpFiftyB with the ResNet-50\prs.
Under viewpoint changes the pretrained ACT policies sit at the floor (\NptActEighteenCam and \NptActFiftyCam), and only the pretrained DP policies lie above it (\NptDpEighteenCam and \NptDpFiftyCam)\prs.

\noindent\textbf{Pretraining also helps where the blind policy fails.}
The pretrained ACT and DP policies recover \NrescueMovedPtActLo--\NrescueMovedPtActHi\% and \NrescueMovedPtDpLo--\NrescueMovedPtDpHi\% of the moved-object episodes their blind counterparts fail, \NrescuePtActMean and \NrescuePtDpMean points more than the same configurations from scratch (positive in \NrescuePtActPos of \NrescuePtActN and \NrescuePtDpPos of \NrescuePtDpN comparisons).
On the pretrained encoder, photometric augmentation no longer lowers the recovery (\NrescuePhotoPtActMean and \NrescuePhotoPtDpMean points on average).

\noindent\textbf{Five times longer training.}
We continued the largest ACT and DP configurations, their pretrained counterparts and their blind policies from the 20k weights to 100k updates (\cref{tab:blind}, last block), with ACT's from-scratch encoder again without normalization.
Five predictions registered beforehand are all supported (supplement).
DP's base-scene success rises from \NLTbaseDpTwentyLo--\NLTbaseDpTwentyHi\% to \NLTbaseDpLo--\NLTbaseDpHi\%, yet unaugmented lighting success stays at \NLTunaugLightLo--\NLTunaugLightHi\% in both families, below the \NLTblindLightLo--\NLTblindLightHi\% of the continued blind policies.
The lighting gains of augmentation (\NLTtwoAct and \NLTtwoDp points in ACT and DP, over seeds 1000--3000) and of pretraining (\NLTfourAct and \NLTfourDp) remain.
Pretraining still raises the recovery (\NLTthreeEst), and augmentation costs none on the pretrained encoder (\NLTfiveEst).
From scratch its price remains (\NLToneEst) but only in ACT (\NLToneAct; DP: \NLToneDp).

\subsection{Preregistered predictions}
\label{sec:prereg}

Of the \NprAllTotal predictions, \NprAllSupported are supported, \NprAllRefuted refuted and \NprAllInconclusive inconclusive, and the \NprAllNotRun on robot-initialization variants were not evaluated (supplement).
Most refutations concern the level of the floor and the lighting robustness that capacity alone buys; others include where the MINERVA multiplier sits, the multiplier in ACT and DP's floor under sensor noise.

\section{Discussion and limitations}
\label{sec:discussion}

\noindent\textbf{When does looking help?}
Where the blind policy fails: on the episodes it misses in unperturbed scenes and, far more often, when objects move, the only perturbation we evaluate that lowers its success; even there, a sighted policy recovers only part of them.
Where the blind policy succeeds, a sighted policy can only lose the episode, and under lighting and background changes a policy trained from scratch without augmentation loses far more episodes than it recovers.

\noindent\textbf{Report the floor.}
On LIBERO-style benchmarks, success under a perturbation mixes two things: how well a policy reads the image, and how far it gets without reading it.
A blind policy measures the second at the cost of one training run per family, and it also tells which perturbations can be solved without vision.

\noindent\textbf{What each remedy buys.}
In MINERVA, capacity alone buys geometric robustness: it raises recovery when objects are moved and success under viewpoint changes, but barely the lighting robustness.
Augmentation buys back the floor under changes of appearance, in MINERVA as much of it as capacity allows.
In ACT it costs part of the recovery when objects are moved, at either training length and with either normalization; in DP only at the shorter length.
Pretraining buys both, at either length.

\noindent\textbf{A possible mechanism.}
We conjecture that these policies replay a motion indexed by the proprioceptive state, as argued for state-conditioned policies~\cite{zhao2025statefree} and in line with causal confusion in imitation learning~\cite{dehaan2019causal}, and use the image to correct it locally.
A change of appearance then corrupts the correction and loses episodes the replayed motion would have solved.
In MINERVA, a lighting change moves the encoder features further than a change of the initial state does, photometric augmentation removes most of that shift, and lighting success correlates with the invariance of the features ($\rho={}$\Nrho over \NfeatModels models)\prs{} (supplement).
A moved object asks for a correction larger than any the policy has learned: recovery stays high for displacements of a few centimeters and falls to nearly zero beyond ten (\cref{fig:displacement}).

\noindent\textbf{Vision-language-action models.}
Of the ten VLAs evaluated on the full \liberoplus benchmark~\cite{fei2025liberoplus}, nine solve 0.1--56\% of the camera-viewpoint tasks and five solve 11--50\% under sensor noise, whereas our blind MINERVA and ACT policies solve \NfloorViewLo--\NfloorViewHi\% and \NfloorNoiseLo--\NfloorNoiseHi\% of such episodes.
For a direct test, we fine-tune SmolVLA~\cite{shukor2025smolvla} by its LIBERO recipe, with and without images, for two seeds; both read the original instructions (\cref{tab:blind}).
The blind model solves \mbox{\NvlaFloorBase}\% of the unperturbed episodes, nearly as many as the sighted one (\mbox{\NvlaSightedBase}\%) and the released checkpoint (\NvlaOfficialBase\%).
Under changes of viewpoint, background and sensor noise, the sighted model solves \mbox{\NvlaViewBelow}\prs, \mbox{\NvlaBgBelow} and \NvlaNoiseBelow points fewer episodes than the blind one, each replicated, and the released checkpoint solves \NvlaOfficialView\% of the viewpoint episodes, against blind floors of \mbox{\NvlaFloorView}\%.
When objects are moved, the sighted model recovers only \mbox{\NvlaRecovered}\% of the episodes its blind counterpart fails\prs.

\noindent\textbf{Limitations.}
We study simulation only, with the perturbation families of \liberoplus and 33 to 36 tasks per family.
The floor is high because LIBERO's initial configurations vary little; a benchmark that randomizes them more widely would lower it and make more of its perturbations test the use of vision.
Robot-initialization variants, the other family that changes what the policy must do, were not evaluated (supplement).
Most configurations were trained for 20k updates, and DP gains most from longer training (\cref{sec:pretraining}); most outside MINERVA have two training seeds.
The geometric augmentation is a 2D transform, augmentation strengths were fixed in advance, and pretraining is limited to ImageNet initialization of ResNets, which in DP also replaces group with batch normalization.

{
    \small
    \bibliographystyle{ieeenat_fullname}
    \bibliography{main}

@article{sendai2026minerva,
  title   = {{MINERVA}: How Small Can a Manipulation Policy Be and Still Solve {LIBERO}?},
  author  = {Sendai, Kohei and Matsushima, Tatsuya and Iwasawa, Yusuke},
  journal = {arXiv preprint arXiv:2609.03715},
  year    = {2026}
}

@inproceedings{fei2025liberoplus,
  title     = {{LIBERO-Plus}: A Progressive Robustness Benchmark for Visual-Language-Action Models},
  author    = {Fei, Senyu and Wang, Siyin and Shi, Junhao and Dai, Zihao and Cai, Jikun and Qian, Pengfang and Ji, Li and He, Xinzhe and Zhang, Shiduo and Fei, Zhaoye and Fu, Jinlan and Gong, Jingjing and Qiu, Xipeng},
  booktitle = {Proceedings of the IEEE/CVF Conference on Computer Vision and Pattern Recognition (CVPR)},
  pages     = {38574--38583},
  year      = {2026}
}

@article{zhou2025liberopro,
  title   = {{LIBERO-PRO}: Towards Robust and Fair Evaluation of Vision-Language-Action Models Beyond Memorization},
  author  = {Zhou, Xueyang and Xu, Yangming and Tie, Guiyao and Chen, Yongchao and Zhang, Guowen and Chu, Duanfeng and Zhou, Pan and Sun, Lichao},
  journal = {arXiv preprint arXiv:2510.03827},
  year    = {2025}
}

@inproceedings{liu2023libero,
  title     = {{LIBERO}: Benchmarking Knowledge Transfer for Lifelong Robot Learning},
  author    = {Liu, Bo and Zhu, Yifeng and Gao, Chongkai and Feng, Yihao and Liu, Qiang and Zhu, Yuke and Stone, Peter},
  booktitle = {NeurIPS Datasets and Benchmarks Track},
  year      = {2023}
}

@inproceedings{kim2025openvlaoft,
  title     = {Fine-Tuning Vision-Language-Action Models: Optimizing Speed and Success},
  author    = {Kim, Moo Jin and Finn, Chelsea and Liang, Percy},
  booktitle = {RSS},
  year      = {2025}
}

@inproceedings{black2024pi0,
  title     = {$\pi_0$: A Vision-Language-Action Flow Model for General Robot Control},
  author    = {Black, Kevin and Brown, Noah and Driess, Danny and Esmail, Adnan and Equi, Michael Robert and Finn, Chelsea and Fusai, Niccolo and Groom, Lachy and Hausman, Karol and Ichter, Brian and Jakubczak, Szymon and Jones, Tim and Ke, Liyiming and Levine, Sergey and Li-Bell, Adrian and Mothukuri, Mohith and Nair, Suraj and Pertsch, Karl and Shi, Lucy Xiaoyang and Smith, Laura and Tanner, James and Vuong, Quan and Walling, Anna and Wang, Haohuan and Zhilinsky, Ury},
  booktitle = {RSS},
  year      = {2025}
}

@article{chen2026simple,
  title   = {Let It Be Simple: One-Step Action Generation for Vision-Language-Action Models},
  author  = {Chen, Yitong and Zhang, Shiduo and Gong, Jingjing and Qiu, Xipeng},
  journal = {arXiv preprint arXiv:2606.05737},
  year    = {2026}
}

@article{jiang2026benchmarking,
  title   = {What Are We Actually Benchmarking in Robot Manipulation?},
  author  = {Jiang, Tianchong and Tan, Xiangshan and Wheeler, Samuel and Sun, Luzhe and Ayalew, Tewodros W. and Walter, Matthew},
  journal = {arXiv preprint arXiv:2606.04233},
  year    = {2026}
}

@article{zhao2025statefree,
  title   = {Do You Need Proprioceptive States in Visuomotor Policies?},
  author  = {Zhao, Juntu and Lu, Wenbo and Zhang, Di and Liu, Yufeng and Liang, Yushen and Zhang, Tianluo and Cao, Yifeng and Xie, Junyuan and Hu, Yingdong and Wang, Shengjie and Guo, Junliang and Wang, Dequan and Gao, Yang},
  journal = {arXiv preprint arXiv:2509.18644},
  year    = {2025}
}

@inproceedings{laskin2020rad,
  title     = {Reinforcement Learning with Augmented Data},
  author    = {Laskin, Michael and Lee, Kimin and Stooke, Adam and Pinto, Lerrel and Abbeel, Pieter and Srinivas, Aravind},
  booktitle = {NeurIPS},
  year      = {2020}
}

@inproceedings{kostrikov2021drq,
  title     = {Image Augmentation Is All You Need: Regularizing Deep Reinforcement Learning from Pixels},
  author    = {Yarats, Denis and Kostrikov, Ilya and Fergus, Rob},
  booktitle = {ICLR},
  year      = {2021}
}

@inproceedings{hansen2021soda,
  title     = {Generalization in Reinforcement Learning by Soft Data Augmentation},
  author    = {Hansen, Nicklas and Wang, Xiaolong},
  booktitle = {ICRA},
  year      = {2021}
}

@inproceedings{chi2023diffusionpolicy,
  title     = {Diffusion Policy: Visuomotor Policy Learning via Action Diffusion},
  author    = {Chi, Cheng and Feng, Siyuan and Du, Yilun and Xu, Zhenjia and Cousineau, Eric and Burchfiel, Benjamin and Song, Shuran},
  booktitle = {RSS},
  year      = {2023}
}

@inproceedings{zhao2023act,
  title     = {Learning Fine-Grained Bimanual Manipulation with Low-Cost Hardware},
  author    = {Zhao, Tony Z. and Kumar, Vikash and Levine, Sergey and Finn, Chelsea},
  booktitle = {RSS},
  year      = {2023}
}

@inproceedings{mandlekar2021robomimic,
  title     = {What Matters in Learning from Offline Human Demonstrations for Robot Manipulation},
  author    = {Mandlekar, Ajay and Xu, Danfei and Wong, Josiah and Nasiriany, Soroush and Wang, Chen and Kulkarni, Rohun and Fei-Fei, Li and Savarese, Silvio and Zhu, Yuke and Mart{\'i}n-Mart{\'i}n, Roberto},
  booktitle = {CoRL},
  year      = {2022}
}

@inproceedings{xie2024decomposing,
  title     = {Decomposing the Generalization Gap in Imitation Learning for Visual Robotic Manipulation},
  author    = {Xie, Annie and Lee, Lisa and Xiao, Ted and Finn, Chelsea},
  booktitle = {ICRA},
  year      = {2024}
}

@inproceedings{pumacay2024colosseum,
  title     = {{THE COLOSSEUM}: A Benchmark for Evaluating Generalization for Robotic Manipulation},
  author    = {Pumacay, Wilbert and Singh, Ishika and Duan, Jiafei and Krishna, Ranjay and Thomason, Jesse and Fox, Dieter},
  booktitle = {RSS},
  year      = {2024}
}

@inproceedings{geiping2023augmentations,
  title     = {How Much Data Are Augmentations Worth? {A}n Investigation into Scaling Laws, Invariance, and Implicit Regularization},
  author    = {Geiping, Jonas and Goldblum, Micah and Somepalli, Gowthami and Shwartz-Ziv, Ravid and Goldstein, Tom and Wilson, Andrew Gordon},
  booktitle = {ICLR},
  year      = {2023}
}

@inproceedings{hendrycks2021many,
  title     = {The Many Faces of Robustness: A Critical Analysis of Out-of-Distribution Generalization},
  author    = {Hendrycks, Dan and Basart, Steven and Mu, Norman and Kadavath, Saurav and Wang, Frank and Dorundo, Evan and Desai, Rahul and Zhu, Tyler and Parajuli, Samyak and Guo, Mike and Song, Dawn and Steinhardt, Jacob and Gilmer, Justin},
  booktitle = {ICCV},
  year      = {2021}
}

@inproceedings{todorov2012mujoco,
  title     = {{MuJoCo}: A Physics Engine for Model-Based Control},
  author    = {Todorov, Emanuel and Erez, Tom and Tassa, Yuval},
  booktitle = {IROS},
  year      = {2012}
}

@misc{cadene2024lerobot,
  title        = {{LeRobot}: State-of-the-art Machine Learning for Real-World Robotics in Pytorch},
  author       = {Cadene, Remi and Alibert, Simon and Soare, Alexander and Gallouedec, Quentin and Zouitine, Adil and Palma, Steven and Kooijmans, Pepijn and Aractingi, Michel and Shukor, Mustafa and Aubakirova, Dana and Russi, Martino and Capuano, Francesco and Pascal, Caroline and Choghari, Jade and Meftah, Khalil and Ellerbach, Maxime and Moss, Jess and Wolf, Thomas},
  howpublished = {\url{https://github.com/huggingface/lerobot}},
  year         = {2024}
}

@article{shukor2025smolvla,
  title   = {{SmolVLA}: A Vision-Language-Action Model for Affordable and Efficient Robotics},
  author  = {Shukor, Mustafa and Aubakirova, Dana and Capuano, Francesco and Kooijmans, Pepijn and Palma, Steven and Zouitine, Adil and Aractingi, Michel and Pascal, Caroline and Russi, Martino and Marafioti, Andres and Alibert, Simon and Cord, Matthieu and Wolf, Thomas and Cadene, Remi},
  journal = {arXiv preprint arXiv:2506.01844},
  year    = {2025}
}

@inproceedings{thomason2019shifting,
  title     = {Shifting the Baseline: Single Modality Performance on Visual Navigation \& {QA}},
  author    = {Thomason, Jesse and Gordon, Daniel and Bisk, Yonatan},
  booktitle = {Proceedings of the Conference of the North {A}merican Chapter of the Association for Computational Linguistics (NAACL)},
  pages     = {1977--1983},
  year      = {2019}
}

@inproceedings{savva2019habitat,
  title     = {Habitat: A Platform for Embodied {AI} Research},
  author    = {Savva, Manolis and Kadian, Abhishek and Maksymets, Oleksandr and Zhao, Yili and Wijmans, Erik and Jain, Bhavana and Straub, Julian and Liu, Jia and Koltun, Vladlen and Malik, Jitendra and Parikh, Devi and Batra, Dhruv},
  booktitle = {Proceedings of the IEEE/CVF International Conference on Computer Vision (ICCV)},
  pages     = {9339--9347},
  year      = {2019}
}

@inproceedings{nair2022r3m,
  title     = {{R3M}: A Universal Visual Representation for Robot Manipulation},
  author    = {Nair, Suraj and Rajeswaran, Aravind and Kumar, Vikash and Finn, Chelsea and Gupta, Abhinav},
  booktitle = {CoRL},
  year      = {2023}
}

@inproceedings{parisi2022unsurprising,
  title     = {The Unsurprising Effectiveness of Pre-Trained Vision Models for Control},
  author    = {Parisi, Simone and Rajeswaran, Aravind and Purushwalkam, Senthil and Gupta, Abhinav},
  booktitle = {Proceedings of the International Conference on Machine Learning (ICML)},
  pages     = {17359--17371},
  year      = {2022}
}

@inproceedings{hansen2023pretraining,
  title     = {On Pre-Training for Visuo-Motor Control: Revisiting a Learning-from-Scratch Baseline},
  author    = {Hansen, Nicklas and Yuan, Zhecheng and Ze, Yanjie and Mu, Tongzhou and Rajeswaran, Aravind and Su, Hao and Xu, Huazhe and Wang, Xiaolong},
  booktitle = {Proceedings of the International Conference on Machine Learning (ICML)},
  pages     = {12511--12526},
  year      = {2023}
}

@inproceedings{burns2024pretrained,
  title     = {What Makes Pre-Trained Visual Representations Successful for Robust Manipulation?},
  author    = {Burns, Kaylee and Witzel, Zach and Hamid, Jubayer Ibn and Yu, Tianhe and Finn, Chelsea and Hausman, Karol},
  booktitle = {CoRL},
  year      = {2025}
}

@inproceedings{he2016resnet,
  title     = {Deep Residual Learning for Image Recognition},
  author    = {He, Kaiming and Zhang, Xiangyu and Ren, Shaoqing and Sun, Jian},
  booktitle = {Proceedings of the IEEE Conference on Computer Vision and Pattern Recognition (CVPR)},
  pages     = {770--778},
  year      = {2016}
}

@inproceedings{deng2009imagenet,
  title     = {{ImageNet}: A Large-Scale Hierarchical Image Database},
  author    = {Deng, Jia and Dong, Wei and Socher, Richard and Li, Li-Jia and Li, Kai and Fei-Fei, Li},
  booktitle = {Proceedings of the IEEE Conference on Computer Vision and Pattern Recognition (CVPR)},
  pages     = {248--255},
  year      = {2009}
}

@article{cui2026liberorig,
  title   = {{LIBERO-RIG}: A Hardware-Setup Robustness Benchmark for Vision-Language-Action Models},
  author  = {Cui, Andrea Yaoyun and Wang, Hanyu and Wang, Xinyi and Li, Bangzheng and Zhang, Lin and Tang, Zhenggang and Buch, Shyamal and Xu, Dejia and Tancik, Matthew},
  journal = {arXiv preprint arXiv:2610.18843},
  year    = {2026}
}

@article{li2026liberovpro,
  title   = {{LIBERO-VPro}: Benchmarking Closed-Loop Visual Robustness of Robotic Foundation Models},
  author  = {Li, Huiqiong and Mei, Zhiting and Majumdar, Anirudha and Chen, Jingjing and Jiang, Yu-Gang and Zhu, Bin},
  journal = {arXiv preprint arXiv:2609.24350},
  year    = {2026}
}

@article{zhou2026liberopro2,
  title   = {{LIBERO-Pro2.0}: A Benchmark for Evaluating the Robustness of Embodied Foundation Models},
  author  = {Zhou, Xueyang and Xu, Yangming and Li, Qianjiang and Tie, Guiyao and Wu, Junhao and Huang, Ziheng and Zhang, Guowen and Yuan, Zhijie and Wu, Di and Chu, Duanfeng and Zhou, Pan and Sun, Lichao and Chen, Yongchao},
  journal = {arXiv preprint arXiv:2610.24587},
  year    = {2026}
}

@inproceedings{goyal2017making,
  title     = {Making the {V} in {VQA} Matter: Elevating the Role of Image Understanding in Visual Question Answering},
  author    = {Goyal, Yash and Khot, Tejas and Summers-Stay, Douglas and Batra, Dhruv and Parikh, Devi},
  booktitle = {Proceedings of the IEEE Conference on Computer Vision and Pattern Recognition (CVPR)},
  pages     = {6904--6913},
  year      = {2017}
}

@inproceedings{dehaan2019causal,
  title     = {Causal Confusion in Imitation Learning},
  author    = {de Haan, Pim and Jayaraman, Dinesh and Levine, Sergey},
  booktitle = {NeurIPS},
  year      = {2019}
}
}

\raggedbottom
\clearpage
\appendix
\twocolumn[{%
  \centering
  {\Large\bfseries Appendix\par}
  \vspace{1.0em}
}]
\renewcommand{\theHsection}{A\Alph{section}}
\setcounter{table}{0}
\renewcommand{\thetable}{S\arabic{table}}
\renewcommand{\theHtable}{S\arabic{table}}
\setcounter{figure}{0}
\renewcommand{\thefigure}{S\arabic{figure}}
\renewcommand{\theHfigure}{S\arabic{figure}}
\newcommand{\NsuiteRows}{15\xspace}
\newcommand{\NsuiteKeep}{12\xspace}
\newcommand{\NsuiteRevCells}{3\xspace}
\newcommand{\NsuiteRevMax}{4.8\xspace}
\newcommand{\NrendererTasks}{38\xspace}
\newcommand{\NrendererEpisodes}{76\xspace}
\newcommand{\NcomputeJobHours}{2{,}546\xspace}
\newcommand{\NcomputeCardHours}{1{,}000\xspace}
\newcommand{\NcomputeExtraHours}{91\xspace}
\newcommand{\NcomputeGpus}{8\xspace}
\newcommand{\NcomputeJobs}{1{,}912\xspace}

\section{Panel and protocol details}
\label{sec:supp-panel}
\noindent\textbf{Sampling plan.}
Both panels come from one plan drawn from the \liberoplus task list before any model was scored.
For each of the four suites and eight perturbation families (the seven categories of \liberoplus, with object layout split by variant name into added and moved objects), the plan takes 25 variants from the difficulty levels in turn, each level's variants in an order shuffled with seed 0, for 800 variants in all.
Sixty-four of them, four per suite in language, lighting, background and viewpoint, served in one exploratory pilot of the unaugmented \chalf model of seed 1000 and are excluded from both panels.
The 504-episode panel holds the remaining 21 variants per suite of viewpoint, lighting and language (252 variants).
The extended panel holds the remaining 21 background variants per suite and all 25 sensor-noise, added-object and moved-object variants per suite (384 variants); it was frozen on 27 October 2026, before its first episode was scored.
The 100 robot-initialization variants of the plan were not evaluated (\cref{sec:supp-robot-init}).
The plan, the pilot list and both panels, with the name and catalogue identifier of every variant, are part of the release.

\noindent\textbf{Episodes.}
Each variant runs twice, with evaluation seeds 1000 and 1001 and the variant's saved initial states 0 and 1, so that every model is scored on the same 1{,}272 episodes.
Added-object and moved-object variants each come with a single source initial state (state 0).
For added objects the preregistration anticipated this; for moved objects it registered initial states 0 and 1, which do not exist.
Both episodes of these variants therefore start from state 0, with evaluation seeds 1000 and 1001, and the analysis keeps the variant as its unit.
Episodes run in \liberoplus (commit 4976dc3) with MuJoCo 3.7.0 and EGL rendering; for the three families the cameras render $360{\times}360$ images, which each policy resizes to $144{\times}144$ and center-crops to $128{\times}128$ (SmolVLA: \cref{sec:supp-vla}).
After the saved state is restored, the simulator settles for 10 no-op steps; an episode then lasts at most 280 (Spatial, Object), 300 (Goal) or 520 (Long) policy steps and succeeds as soon as the task's goal condition holds.
Every policy of the three families receives the index of its base task (0--39), as numbered in the LeRobot release of the demonstrations; each variant is bound to that index through the instruction of its base task, and the binding was checked against the installed \liberoplus task list before the first score.

\noindent\textbf{Release.}
We will release the plan and both panels, the per-episode outcome of every policy on every panel, including SmolVLA and its released checkpoint, the training and evaluation code, which builds on MINERVA and LeRobot (both Apache-2.0), and the scripts that compute every number and figure of the paper from the per-episode outcomes.
The frozen preregistration documents and analysis scripts will be released alongside the per-episode outcomes so that every number, table and figure in the paper can be regenerated directly from them.
\liberoplus carries no license file, so the release does not redistribute any of its code, modified or not; it names the commit we used (4976dc3).

\section{Architectures}
\label{sec:supp-arch}

\begin{table}[h]
  \caption{\textbf{The four capacities}: three configured as the released MINERVA models of the same size~\cite{sendai2026minerva}, and \cten, which widens every layer of \cfive by half.
  All use a shared AdaLN-Zero modulation across the four head blocks, two observation frames, a 16-step action chunk and the L1 objective.}
  \label{tab:supp-arch}
  \centering
  \scriptsize
  \setlength{\tabcolsep}{2pt}
  \begin{tabular}{@{}lrrrr@{}}
    \toprule
    & \chalf & \cone & \cfive & \cten \\
    \midrule
    Parameters & 538,775 & 985,703 & 4,887,095 & 10,978,583 \\
    CNN widths & 32/64/112/160 & 40/80/160/224 & 32/64/128/256 & 48/96/192/384 \\
    Convolutions & depthwise & depthwise & full & full \\
    Blocks per stage & 2 & 2 & 1 & 1 \\
    Keypoints & 48 & 64 & 64 & 96 \\
    Feature per view & 96 & 128 & 128 & 192 \\
    Task / proprio. emb. & 32 / 32 & 48 / 48 & 64 / 64 & 96 / 96 \\
    Head width & 96 & 128 & 256 & 384 \\
    Head blocks & 4 & 4 & 4 & 4 \\
    Token mixing & MLP & MLP & attn., 8 heads & attn., 8 heads \\
    MLP ratio & 2 & 2 & 2 & 2 \\
    \bottomrule
  \end{tabular}
\end{table}

\noindent\textbf{Encoder--head hybrids.}
The boundary between encoder and head is the encoder output used for the invariance index: the CNN, its FiLM conditioning, the keypoints and the projection to the visual feature belong to the encoder, and the proprioceptive encoder, fusion, task embeddings and action head to the head.
E05H5 combines the \chalf encoder with the \cfive head (278,336 and 2,822,775 parameters, 3,101,111 in total); E5H05 combines the \cfive encoder with the \chalf head (2,002,880 and 294,231; 2,297,111).
The module sizes differ slightly from those of the end points (\chalf: 256,832 and 281,943; \cfive: 2,031,552 and 2,855,543) because interface widths follow the other module.
Each module keeps its architecture type, so E05H5 has depthwise convolutions and self-attention over action tokens, and E5H05 full convolutions and an MLP token mixer.
All hybrids use the recipe of \cref{sec:supp-training} and were initialized from scratch.

\noindent\textbf{ACT, DP and further MINERVA configurations.}
\Cref{tab:supp-arch-expansion} lists the parameter counts of the ACT, DP and further MINERVA configurations.
ACT and DP use the LeRobot implementations~\cite{cadene2024lerobot} with the torchvision ResNet-18 or ResNet-50 as vision backbone; ACT varies the transformer width (128 or 512), DP the channel widths of its 1-D U-Net, $(128,256,512)$ for the small and $(512,1024,2048)$ for the large.
ACT predicts a 16-step chunk, executes one action per step with temporal ensembling (coefficient 0.01), as MINERVA does, and sets the backbone learning rate equal to the rest of the policy; DP uses a horizon of 16 with two observation frames, executes 8 actions per call, and is trained with 100 DDPM steps and sampled with 10 DDIM steps.
From scratch, DP uses group normalization in its ResNets; with ImageNet initialization (torchvision \texttt{IMAGENET1K\_V1}) it keeps batch normalization, as in its reference implementation. ACT's ResNets use the frozen batch normalization of its LeRobot implementation: without pretrained weights the frozen statistics stay at their initial values (zero mean, unit variance, unit scale and zero shift), so these layers act as the identity, and since the convolutions carry no bias, the from-scratch ACT encoders are trained with neither normalization nor biases; with ImageNet initialization the frozen layers hold the ImageNet statistics. We confirmed both on the stored 20k checkpoints.
Neither family reads the task natively, so both receive the 40-way one-hot task index as an unnormalized environment-state input: ACT through its own projection as one extra encoder token, DP by concatenation to its global conditioning.
The 19.5M and 43.8M MINERVA models multiply every width of \cfive that \cten scales by 2 and 3; the flow models replace the L1 objective of \chalf and \cfive with the released flow-matching objective, without distillation, and are executed like every other MINERVA model, with one flow sample per call.

\begin{table}[h]
  \caption{\textbf{ACT, DP and further MINERVA configurations}: total and encoder parameters (the encoder is the vision backbone; task projection, fusion and action head count as head).}
  \label{tab:supp-arch-expansion}
  \centering
  \footnotesize
  \setlength{\tabcolsep}{3pt}
\begin{tabular}{@{}llrr@{}}
\toprule
Family & Configuration & Parameters & Encoder \\
\midrule
ACT & R18\,$\cdot$\,128 & 19{,}320{,}071 & 11{,}166{,}912 \\
 & R50\,$\cdot$\,128 & 31{,}804{,}679 & 23{,}454{,}912 \\
 & R18\,$\cdot$\,512 & 51{,}557{,}255 & 11{,}166{,}912 \\
 & R50\,$\cdot$\,512 & 64{,}631{,}687 & 23{,}454{,}912 \\
\addlinespace[2pt]
DP & R18\,$\cdot$\,S & 40{,}667{,}591 & 22{,}394{,}176 \\
 & R50\,$\cdot$\,S & 65{,}428{,}935 & 47{,}155{,}520 \\
 & R18\,$\cdot$\,L & 277{,}938{,}119 & 22{,}394{,}176 \\
 & R50\,$\cdot$\,L & 302{,}699{,}463 & 47{,}155{,}520 \\
\addlinespace[2pt]
MINERVA & 19.5M (2\,$\times$\,4.89M widths) & 19{,}502{,}071 & 8{,}114{,}048 \\
 & 43.8M (3\,$\times$\,4.89M widths) & 43{,}845{,}047 & 18{,}247{,}488 \\
\addlinespace[2pt]
MINERVA flow & 0.54M & 538{,}663 & 256{,}832 \\
 & 4.89M & 4{,}886{,}983 & 2{,}031{,}552 \\
\bottomrule
\end{tabular}

\end{table}

\section{Training details}
\label{sec:supp-training}
\Cref{tab:supp-recipe} lists the training recipe and the settings of each family.
Augmentation parameters are drawn once per camera and sample and shared across the two observation frames.
Every model of the three families is trained with the optimizer, learning-rate schedule and data pipeline of MINERVA's training script~\cite{sendai2026minerva}; ACT and DP keep their LeRobot architectures~\cite{cadene2024lerobot} and replace only their default optimizer and schedule with these.

\begin{table*}[t]
  \caption{\textbf{Training recipe and family settings.}
  The shared settings apply to every model of the three families (SmolVLA's are in \cref{sec:supp-vla}); capacities and module sizes are in \cref{tab:supp-arch,tab:supp-arch-expansion}.}
  \label{tab:supp-recipe}
  \centering
  \scriptsize
  \setlength{\tabcolsep}{4pt}
  \begin{tabular}{@{}>{\raggedright\arraybackslash}p{0.13\textwidth}*{3}{>{\raggedright\arraybackslash}p{0.26\textwidth}}@{}}
    \toprule
    & MINERVA & ACT & DP \\
    \midrule
    \multicolumn{4}{@{}l}{\textit{Shared}} \\
    Data & \multicolumn{3}{p{0.8\textwidth}}{LIBERO demonstrations of the four suites, LeRobot release \texttt{lerobot/libero} at revision \texttt{a1aaacb}; videos decoded with PyAV} \\
    Updates & \multicolumn{3}{p{0.8\textwidth}}{20{,}000 at batch size 128 (100{,}000 for the continuations of \cref{tab:supp-fulltrain,sec:supp-longtrain}); float32} \\
    Optimizer & \multicolumn{3}{p{0.8\textwidth}}{Adam, learning rate $10^{-4}$, $\beta=(0.95,0.999)$, $\epsilon=10^{-8}$, weight decay $10^{-6}$; gradient norm clipped at 10} \\
    Schedule & \multicolumn{3}{p{0.8\textwidth}}{linear warm-up over 500 updates, then cosine decay to zero at update 100{,}000} \\
    Images & \multicolumn{3}{p{0.8\textwidth}}{agent-view and wrist cameras, resized to $144{\times}144$; random $128{\times}128$ crop in training, center crop at evaluation; normalized with the ImageNet mean and standard deviation} \\
    \midrule
    \multicolumn{4}{@{}l}{\textit{Per family}} \\
    Observation frames & 2 & 1 & 2 \\
    Encoder & small CNN with FiLM and spatial-softmax keypoints & ResNet-18/50 feature map, frozen batch normalization (identity from scratch; \cref{sec:supp-arch}), same learning rate as the rest & ResNet-18/50 with 32 spatial-softmax keypoints, one per camera; group normalization (batch normalization when pretrained) \\
    Head & AdaLN-Zero blocks with MLP or attention token mixing & transformer of width 128 or 512: 4 encoder and 1 decoder layers, 8 heads, feed-forward width 3200, dropout 0.1 & 1-D U-Net with channels $(128,256,512)$ or $(512,1024,2048)$, kernel 5, 8 groups, FiLM conditioning \\
    Task input & learned task embedding & 40-way one-hot, one extra encoder token & 40-way one-hot, in the global conditioning \\
    State / action scaling & min--max / min--max & mean--std / mean--std & min--max / min--max \\
    Objective & L1 on the 16-step chunk (flow matching for the flow models) & L1 on the 16-step chunk plus the KL term of a CVAE (latent 32, weight 10) & DDPM with 100 steps, squared-cosine noise schedule, $\epsilon$-prediction \\
    Execution & one action per step, temporal ensembling 0.01 & one action per step, temporal ensembling 0.01 & DDIM with 10 steps, 8 of the 16 actions per call \\
    \bottomrule
  \end{tabular}
\end{table*}

The MINERVA continuations to 100k updates (\cref{tab:supp-fulltrain}) restore the full training state of the 20k checkpoint and keep the schedule; the ACT and DP continuations load the 20k weights and re-initialize the optimizer (\cref{sec:supp-longtrain}).

\section{The blind policies}
\label{sec:supp-blind}
A blind policy is trained and evaluated exactly like its sighted counterpart, except that both camera images are replaced by zeros before they enter the policy, in training and at evaluation, so the image input is exactly zero.
The proprioceptive state, the task input and the action head are unchanged.
\Cref{tab:supp-floor} gives the success of every 20k blind policy of the three families on each perturbation family, the floors drawn in Fig.~\ref{fig:floor} of the main paper.
\Cref{tab:supp-blind-full} gives the difference between every 20k sighted configuration and its floor on all seven families, per seed; the main paper's Table~\ref{tab:blind} shows the seed means on five of them (the 100k continuations are in \cref{sec:supp-longtrain} and SmolVLA in \cref{sec:supp-vla}).

\begin{table}[t]
  \caption{\textbf{The blind floor}: success (\%) of the blind policies, mean over seeds 1000 and 2000; 168 episodes per family, 200 for sensor noise and added and moved objects.
  ACT's and DP's blind policies use the ResNet-18 encoder.}
  \label{tab:supp-floor}
  \centering
  \footnotesize
  \setlength{\tabcolsep}{2.4pt}
\begin{tabular}{@{}llrrrrrrr@{}}
\toprule
Family & Head & Base & Light & View & Backgr. & Noise & Added & Moved \\
\midrule
MINERVA & 0.54M & 66 & 65 & 63 & 65 & 68 & 66 & 26 \\
 & 0.99M & 63 & 64 & 67 & 67 & 68 & 75 & 27 \\
 & 4.89M & 78 & 76 & 78 & 77 & 77 & 74 & 35 \\
ACT & 128 & 71 & 71 & 71 & 66 & 75 & 78 & 37 \\
 & 512 & 77 & 76 & 77 & 71 & 75 & 78 & 37 \\
DP & S & 37 & 31 & 32 & 38 & 39 & 37 & 15 \\
 & L & 38 & 31 & 35 & 38 & 37 & 40 & 19 \\
\bottomrule
\end{tabular}

\end{table}

DP has a blind policy for each U-Net; \cref{tab:supp-dp-small-floor} compares the configurations with the large U-Net with the blind policy of the small one instead.
Its first row is the difference between the two blind policies, which DL1 (\cref{sec:supp-prereg}) tests on base scenes.
On the same episodes, every other entry differs from its counterpart in \cref{tab:supp-blind-full} by exactly that row's value in the same seed, and on base, lighting and viewpoint episodes no seed mean changes sign.
On the extended panel the two floors differ by at most \NdlFloorMaxAbsExt points; only the seed-1000 difference on moved objects has an interval excluding zero.

\begin{table*}[t]
  \caption{\textbf{Sighted minus blind} (pp), seed 1000 / seed 2000, on every family.
  (pt): ImageNet-pretrained encoder; $^{a}$ as in Table~\ref{tab:blind} of the main paper.}
  \label{tab:supp-blind-full}
  \centering
  \scriptsize
  \setlength{\tabcolsep}{2.5pt}
\begin{tabular}{@{}lllrrrrrrr@{}}
\toprule
Family & Encoder$\,\cdot\,$head & Aug. & Base & Lighting & Viewpoint & Background & Noise & Added obj. & Moved obj. \\
\midrule
MINERVA & 0.54M & none & $+12.5$ / $+13.7$ & $-54.8$ / $-61.3$ & $-49.4$ / $-39.3$ & $-63.1$ / $-58.9$ & $-13.5$ / $-14.5$ & $-13.5$ / $-11.5$ & $+17.0$ / $+10.0$ \\
 &  & photo. & $+14.3$ / $+3.6$ & $-42.3$ / $-43.5$ & $-53.6$ / $-47.6$ & $-50.6$ / $-47.0$ & $-10.5$ / $-10.0$ & $-19.0$ / $-17.0$ & $+12.5$ / $+12.5$ \\
 & 0.99M & none & $+23.8$ / $+23.2$ & $-58.3$ / $-59.5$ & $-33.9$ / $-38.1$ & $-64.9$ / $-51.8$ & $-14.0$ / $-16.0$ & $-8.5$ / $-13.0$ & $+23.0$ / $+17.5$ \\
 &  & photo. & $+23.2$ / $+16.1$ & $-28.0$ / $-28.6$ & $-50.6$ / $-39.9$ & $-47.6$ / $-35.7$ & $+1.0$ / $-3.0$ & $-1.5$ / $-14.5$ & $+23.0$ / $+23.5$ \\
 &  & geo. & $+27.4$ / $+26.2$ & $-57.1$ / $-57.7$ & $-24.4$ / $-33.9$ & $-67.9$ / $-57.7$ & $-5.5$ / $+2.5$ & $+2.5$ / $-2.5$ & $+23.5$ / $+21.5$ \\
 &  & both & $+22.0$ / $+17.9$ & $-22.6$ / $-35.1$ & $-35.7$ / $-31.5$ & $-47.6$ / $-42.3$ & $-1.0$ / $+5.0$ & $-1.0$ / $-7.5$ & $+28.5$ / $+19.5$ \\
 & 4.89M & none & $+6.5$ / $+17.9$ & $-61.3$ / $-61.3$ & $-45.8$ / $-35.7$ & $-75.6$ / $-59.5$ & $-23.0$ / $+4.0$ & $+4.5$ / $-14.0$ & $+22.5$ / $+19.5$ \\
 &  & photo. & $+5.4$ / $+13.1$ & $-15.5$ / $-23.8$ & $-52.4$ / $-45.2$ & $-44.0$ / $-42.9$ & $-17.5$ / $-1.5$ & $+13.0$ / $-6.5$ & $+20.5$ / $+16.5$ \\
\addlinespace[2pt]
ACT & R18\,$\cdot$\,128 & none & $+17.9$ / $+13.7$ & $-48.8$ / $-64.9$ & $-13.1$ / $-24.4$ & $-43.5$ / $-49.4$ & $-11.5$ / $-10.5$ & $+4.0$ / $-10.0$ & $+17.0$ / $+21.5$ \\
 &  & photo. & $+21.4$ / $+18.5$ & $+7.1$ / $+0.6$ & $-6.0$ / $-25.6$ & $-5.4$ / $-28.0$ & $+6.5$ / $+6.5$ & $+5.5$ / $-15.0$ & $+14.5$ / $+2.0$ \\
 & R50\,$\cdot$\,128$^{a}$ & none & $+22.0$ / $+17.3$ & $-50.6$ / $-58.3$ & $-33.3$ / $-28.6$ & $-52.4$ / $-51.8$ & $-23.5$ / $-24.5$ & $-22.5$ / $-8.5$ & $+18.0$ / $+22.5$ \\
 &  & photo. & $+12.5$ / $+14.9$ & $+11.9$ / $+8.9$ & $-33.9$ / $-15.5$ & $-2.4$ / $+2.4$ & $+1.5$ / $+0.5$ & $-5.5$ / $-6.5$ & $+11.5$ / $+2.5$ \\
 & R18\,$\cdot$\,512 & none & $+8.9$ / $+5.4$ & $-41.1$ / $-28.0$ & $-17.9$ / $-7.1$ & $-37.5$ / $-22.6$ & $+6.5$ / $-3.5$ & $+10.0$ / $+6.0$ & $+15.5$ / $+15.5$ \\
 &  & photo. & $+10.7$ / $0.0$ & $+1.2$ / $+10.1$ & $-1.8$ / $+1.8$ & $+1.8$ / $+4.2$ & $+14.0$ / $+3.5$ & $+12.5$ / $-5.0$ & $+12.0$ / $+1.0$ \\
 & R50\,$\cdot$\,512$^{a}$ & none & $+11.3$ / $+2.4$ & $-51.2$ / $-41.7$ & $-25.6$ / $-25.0$ & $-42.3$ / $-30.4$ & $-6.0$ / $-14.5$ & $+6.0$ / $-5.0$ & $+21.5$ / $+7.0$ \\
 &  & photo. & $+5.4$ / $-4.2$ & $0.0$ / $-8.3$ & $-19.0$ / $-20.2$ & $-11.9$ / $-5.4$ & $+8.5$ / $-6.5$ & $+12.5$ / $-7.5$ & $+8.0$ / $-1.5$ \\
\addlinespace[2pt]
DP & R18\,$\cdot$\,S & none & $+23.8$ / $+27.4$ & $-7.7$ / $-14.9$ & $-11.9$ / $-11.3$ & $-25.0$ / $-23.8$ & $+6.5$ / $+11.5$ & $+11.5$ / $+18.0$ & $+21.5$ / $+19.0$ \\
 &  & photo. & $+14.9$ / $+21.4$ & $+10.1$ / $+6.0$ & $-4.2$ / $-14.3$ & $-7.7$ / $-8.3$ & $+9.0$ / $+10.5$ & $+13.5$ / $+12.5$ & $+17.5$ / $+9.5$ \\
 & R50\,$\cdot$\,S$^{a}$ & none & $+8.3$ / $+23.2$ & $-10.7$ / $-15.5$ & $-6.5$ / $-13.1$ & $-17.3$ / $-15.5$ & $+0.5$ / $+6.5$ & $+10.0$ / $+18.5$ & $+11.5$ / $+17.0$ \\
 &  & photo. & $+3.6$ / $+24.4$ & $+11.3$ / $+13.1$ & $-6.0$ / $-7.1$ & $-8.9$ / $+3.0$ & $-4.5$ / $+12.5$ & $+6.0$ / $+22.5$ & $+11.5$ / $+10.0$ \\
 & R18\,$\cdot$\,L & none & $+5.4$ / $+29.8$ & $-27.4$ / $-10.7$ & $-20.8$ / $-13.1$ & $-32.1$ / $-16.7$ & $-5.0$ / $+11.5$ & $-3.0$ / $+24.0$ & $+6.5$ / $+22.5$ \\
 &  & photo. & $+3.6$ / $+20.8$ & $+3.6$ / $+13.1$ & $-9.5$ / $-10.7$ & $-19.6$ / $-7.1$ & $+0.5$ / $+16.5$ & $+0.5$ / $+27.5$ & $+7.0$ / $+15.5$ \\
 & R50\,$\cdot$\,L$^{a}$ & none & $+11.3$ / $+19.0$ & $-19.0$ / $-11.3$ & $-2.4$ / $-15.5$ & $-29.2$ / $-13.1$ & $+0.5$ / $+2.5$ & $+0.5$ / $+20.5$ & $+8.0$ / $+9.0$ \\
 &  & photo. & $+4.2$ / $+20.8$ & $+9.5$ / $+8.9$ & $-17.3$ / $-13.1$ & $-18.5$ / $0.0$ & $-0.5$ / $+14.5$ & $-0.5$ / $+20.5$ & $-2.0$ / $+11.0$ \\
\addlinespace[2pt]
ACT & R18\,$\cdot$\,512 (pt) & none & $+18.5$ / $+15.5$ & $+5.4$ / $+9.5$ & $-6.5$ / $-7.1$ & $-14.3$ / $-13.1$ & $+1.5$ / $-6.0$ & $+8.5$ / $-0.5$ & $+26.0$ / $+19.0$ \\
 &  & photo. & $+17.3$ / $+13.1$ & $+8.9$ / $+17.3$ & $-10.7$ / $-11.9$ & $+3.0$ / $+8.9$ & $+4.5$ / $+2.5$ & $+6.0$ / $+1.0$ & $+27.5$ / $+22.0$ \\
 & R50\,$\cdot$\,512 (pt)$^{a}$ & none & $+16.1$ / $+11.9$ & $+13.7$ / $+16.1$ & $-6.5$ / $+0.6$ & $0.0$ / $+11.3$ & $+9.0$ / $-10.5$ & $+10.0$ / $+6.5$ & $+25.5$ / $+25.5$ \\
 &  & photo. & $+17.3$ / $+11.3$ & $+14.9$ / $+19.6$ & $-4.2$ / $-8.9$ & $+6.5$ / $+19.0$ & $+10.0$ / $-0.5$ & $+11.5$ / $+5.0$ & $+25.0$ / $+21.5$ \\
\addlinespace[2pt]
DP & R18\,$\cdot$\,L (pt) & none & $+35.1$ / $+38.1$ & $+14.9$ / $+23.2$ & $+10.7$ / $+10.7$ & $-23.8$ / $-4.8$ & $+17.5$ / $+28.0$ & $+21.0$ / $+40.0$ & $+22.0$ / $+35.0$ \\
 &  & photo. & $+38.1$ / $+45.8$ & $+26.8$ / $+35.1$ & $+19.0$ / $+16.1$ & $-1.8$ / $+14.9$ & $+30.0$ / $+39.0$ & $+18.0$ / $+37.5$ & $+20.5$ / $+38.5$ \\
 & R50\,$\cdot$\,L (pt)$^{a}$ & none & $+28.0$ / $+45.8$ & $+8.9$ / $+29.8$ & $+20.2$ / $+18.5$ & $-22.6$ / $-6.5$ & $+27.5$ / $+35.0$ & $+19.5$ / $+39.5$ & $+20.0$ / $+41.5$ \\
 &  & photo. & $+38.1$ / $+38.1$ & $+30.4$ / $+31.0$ & $+19.0$ / $+6.0$ & $+5.4$ / $+10.1$ & $+24.5$ / $+26.5$ & $+30.0$ / $+36.5$ & $+29.5$ / $+34.5$ \\
\bottomrule
\end{tabular}

\end{table*}

\begin{table*}[t]
  \caption{\textbf{DP's large U-Net against the blind policy of the small U-Net} (pp), seed 1000 / seed 2000.
  First row: the blind policy of the large U-Net minus that of the small one.
  (pt): ImageNet-pretrained encoder.}
  \label{tab:supp-dp-small-floor}
  \centering
  \scriptsize
  \setlength{\tabcolsep}{2.5pt}
\begin{tabular}{@{}llrrrrrrr@{}}
\toprule
Encoder$\,\cdot\,$head & Aug. & Base & Lighting & Viewpoint & Background & Noise & Added obj. & Moved obj. \\
\midrule
R18\,$\cdot$\,L & blind & $0.0$ / $+0.6$ & $+3.6$ / $-4.2$ & $+2.4$ / $+4.8$ & $+3.6$ / $-3.0$ & $-4.0$ / $+0.5$ & $+4.0$ / $+1.0$ & $+9.0$ / $-1.5$ \\
\midrule
R18\,$\cdot$\,L & none & $+5.4$ / $+30.4$ & $-23.8$ / $-14.9$ & $-18.5$ / $-8.3$ & $-28.6$ / $-19.6$ & $-9.0$ / $+12.0$ & $+1.0$ / $+25.0$ & $+15.5$ / $+21.0$ \\
 & photo. & $+3.6$ / $+21.4$ & $+7.1$ / $+8.9$ & $-7.1$ / $-6.0$ & $-16.1$ / $-10.1$ & $-3.5$ / $+17.0$ & $+4.5$ / $+28.5$ & $+16.0$ / $+14.0$ \\
R50\,$\cdot$\,L & none & $+11.3$ / $+19.6$ & $-15.5$ / $-15.5$ & $0.0$ / $-10.7$ & $-25.6$ / $-16.1$ & $-3.5$ / $+3.0$ & $+4.5$ / $+21.5$ & $+17.0$ / $+7.5$ \\
 & photo. & $+4.2$ / $+21.4$ & $+13.1$ / $+4.8$ & $-14.9$ / $-8.3$ & $-14.9$ / $-3.0$ & $-4.5$ / $+15.0$ & $+3.5$ / $+21.5$ & $+7.0$ / $+9.5$ \\
R18\,$\cdot$\,L (pt) & none & $+35.1$ / $+38.7$ & $+18.5$ / $+19.0$ & $+13.1$ / $+15.5$ & $-20.2$ / $-7.7$ & $+13.5$ / $+28.5$ & $+25.0$ / $+41.0$ & $+31.0$ / $+33.5$ \\
 & photo. & $+38.1$ / $+46.4$ & $+30.4$ / $+31.0$ & $+21.4$ / $+20.8$ & $+1.8$ / $+11.9$ & $+26.0$ / $+39.5$ & $+22.0$ / $+38.5$ & $+29.5$ / $+37.0$ \\
R50\,$\cdot$\,L (pt) & none & $+28.0$ / $+46.4$ & $+12.5$ / $+25.6$ & $+22.6$ / $+23.2$ & $-19.0$ / $-9.5$ & $+23.5$ / $+35.5$ & $+23.5$ / $+40.5$ & $+29.0$ / $+40.0$ \\
 & photo. & $+38.1$ / $+38.7$ & $+33.9$ / $+26.8$ & $+21.4$ / $+10.7$ & $+8.9$ / $+7.1$ & $+20.5$ / $+27.0$ & $+34.0$ / $+37.5$ & $+38.5$ / $+33.0$ \\
\bottomrule
\end{tabular}

\end{table*}

\section{Lost and recovered episodes}
\label{sec:supp-vision}
\Cref{tab:supp-vision} gives, for every 20k configuration and seed of the three families, the share of the episodes its blind counterpart solves that the sighted policy also solves (kept) and the share of the episodes its blind counterpart fails that the sighted policy solves (recovered), on base scenes, on the five floor-intact families pooled (lighting, viewpoint, background, sensor noise and added objects) and on moved objects.
Kept is 100 minus the lost share of the main paper.
Each sighted configuration is paired with the blind policy of Table~\ref{tab:blind} of the main paper in the same seed.
The split itself is descriptive and not registered; the predictions that use it, on object displacement, longer training, group normalization and SmolVLA, were registered later.
Fig.~\ref{fig:vision} of the main paper averages these splits over the configurations of a family.

\noindent\textbf{Two blind seeds (not registered).}
Of the episodes that one blind policy fails, the blind policy of the other training seed in the same configuration solves \NblindPairBase\% on base scenes, \NblindPairIntact\% under the five floor-intact families and \NblindPairMoved\% under moved objects (seven blind configurations; seeds 1000 and 2000 in both orders).
A blind failure therefore marks an episode that this particular blind policy fails, and a second blind policy already accounts for part of every recovery share.
Against the blind policy of the other training seed instead of its own, photometric augmentation lowers the recovery under moved objects in \NrescueCrossNeg of the \NrescueCrossN scratch ACT and DP comparisons, by \NrescueCrossMean points on average (\NrescuePhotoActDpMean against the blind policy of the same seed), and \NrescueCrossFlip changes sign.

Per family, of the episodes that one blind policy solves under the five floor-intact families, the blind policy of the other seed fails \NblindLostIntactMinerva\% in MINERVA, \NblindLostIntactAct\% in ACT and \NblindLostIntactDp\% in DP, and of the moved-object episodes that one fails, the other solves \NblindPairMovedMinerva\%, \NblindPairMovedAct\% and \NblindPairMovedDp\%.
The rows marked 2nd blind in Fig.~\ref{fig:vision} of the main paper show the same comparison as shares of all episodes.

\noindent\textbf{What reaches a blind policy (not registered).}
MINERVA and ACT regress their actions, so a blind policy of these families repeats itself whenever nothing but the image differs.
Over base scenes and the four families that alter only the image, we paired all episodes of a blind policy that share the task and the saved initial state and differ in the variant: the ten blind MINERVA and ACT policies end the same way in \NinvarSame of \NinvarPairs pairs.
For a blind policy, these families therefore hold \NinvarStates distinct pairs of task and initial state, and its floor on them rests on those.
DP samples its actions, and the same blind DP policy ends differently in \NinvarDpDiffLo--\NinvarDpDiffHi\% of such pairs.
Added-object variants come with a saved state of their own: against the base scene of the same task from its first initial state, the outcome of the ten blind MINERVA and ACT policies differs in \NaddedFlip\% of the added-object episodes, in \NaddedFlipDown\% from solved to failed and in \NaddedFlipUp\% from failed to solved.

\noindent\textbf{Losses against the same policy in base scenes (not registered).}
Of the lighting, background and viewpoint episodes they lose, unaugmented MINERVA policies trained from scratch solve \NtwinLightMinerva\%, \NtwinBgMinerva\% and \NtwinCamMinerva\% when the same task starts from the same saved state in a base scene, which differs only in the image, and ACT policies \NtwinLightAct\%, \NtwinBgAct\% and \NtwinCamAct\%.
The shares average over the lost episodes and pool configurations and seeds 1000 and 2000; at least \NtwinCoverage\% of the \NtwinLost lighting and background episodes they lose have such base-scene episodes.
With photometric augmentation the shares under lighting and background changes are \NtwinPhotoLo--\NtwinPhotoHi\%, and on the pretrained ACT encoder \NtwinPtLo--\NtwinPtHi\%.
In DP, which samples its actions, the shares are \NtwinDpLo--\NtwinDpHi\%.

\noindent\textbf{Recovery against a common blind policy (not registered).}
Each MINERVA size has its own blind policy, so the recovery shares of two sizes in \cref{tab:supp-vision} rest on different sets of failed episodes.
Measured against the same blind policy, as in the main paper, the recovery of the unaugmented models under moved objects rises from \chalf to \cfive by \NrescueMinervaCommonSmallRef points with the blind policy of \chalf and by \NrescueMinervaCommonLargeRef with that of \cfive (means over seeds 1000 and 2000); against each size's own blind policy it rises from \NrescueMinervaSmall\% to \NrescueMinervaLarge\%.

\noindent\textbf{Recovery after longer training (not registered).}
The MINERVA runs continued to 100k updates (\cref{tab:supp-fulltrain}) were also scored on the extended panel.
Against the 20k blind policy of the same seed, their recovery under moved objects rises by \NrescueLongRiseNoneLo to \NrescueLongRiseNoneHi points without augmentation and by \NrescueLongRisePhotoLo to \NrescueLongRisePhotoHi with photometric augmentation, to \NrescueLongHundredLo--\NrescueLongHundredHi\%.
Photometric augmentation changes it by \NrescueLongPriceTwenty~[\NrescueLongPriceTwentyLo, \NrescueLongPriceTwentyHi] points after 20k updates and by \NrescueLongPriceHundred~[\NrescueLongPriceHundredLo, \NrescueLongPriceHundredHi] after 100k (means over the three sizes and two seeds, paired variant bootstrap).
The recovery shares in the main paper are those after 20k updates.

\begin{table*}[t]
  \caption{\textbf{Kept and recovered episodes} (\%), seed 1000 / seed 2000: kept is the share of the blind policy's successful episodes that the sighted policy also solves; recovered is the share of the blind policy's failed episodes that the sighted policy solves.}
  \label{tab:supp-vision}
  \centering
  \scriptsize
  \setlength{\tabcolsep}{3pt}
  \begin{tabular}{@{}llrrrrrr@{}}
\toprule
 & & \multicolumn{2}{c}{Base scenes} & \multicolumn{2}{c}{Floor-intact changes} & \multicolumn{2}{c}{Moved objects} \\
\cmidrule(lr){3-4}\cmidrule(lr){5-6}\cmidrule(lr){7-8}
Family & Encoder\,$\cdot$\,head & Kept & Recov. & Kept & Recov. & Kept & Recov. \\
\midrule
MINERVA & 0.54M, none & 94 / 87 & 50 / 63 & 39 / 35 & 12 / 17 & 86 / 50 & 30 / 28 \\
 & 0.54M, photo. & 97 / 90 & 48 / 29 & 43 / 38 & 15 / 22 & 67 / 59 & 31 / 29 \\
 & 0.99M, none & 98 / 91 & 70 / 76 & 45 / 39 & 12 / 22 & 78 / 87 & 40 / 28 \\
 & 0.99M, photo. & 94 / 98 & 75 / 46 & 54 / 54 & 27 / 25 & 83 / 79 & 38 / 39 \\
 & 4.89M, none & 96 / 94 & 53 / 86 & 44 / 48 & 24 / 29 & 92 / 93 & 40 / 34 \\
 & 4.89M, photo. & 95 / 94 & 53 / 68 & 62 / 59 & 36 / 32 & 89 / 93 & 38 / 29 \\
ACT & R18\,$\cdot$\,128, none & 93 / 88 & 81 / 76 & 58 / 48 & 29 / 30 & 91 / 90 & 34 / 38 \\
 & R18\,$\cdot$\,128, photo. & 98 / 95 & 83 / 76 & 82 / 71 & 50 / 36 & 94 / 78 & 28 / 14 \\
 & R50\,$\cdot$\,128, none & 99 / 97 & 81 / 65 & 42 / 46 & 19 / 26 & 86 / 94 & 39 / 37 \\
 & R50\,$\cdot$\,128, photo. & 94 / 94 & 60 / 65 & 76 / 81 & 40 / 47 & 85 / 74 & 29 / 17 \\
 & R18\,$\cdot$\,512, none & 95 / 92 & 50 / 57 & 68 / 73 & 40 / 39 & 88 / 92 & 31 / 30 \\
 & R18\,$\cdot$\,512, photo. & 97 / 88 & 52 / 46 & 90 / 86 & 54 / 53 & 92 / 64 & 24 / 23 \\
 & R50\,$\cdot$\,512, none & 95 / 89 & 60 / 54 & 60 / 63 & 32 / 22 & 95 / 68 & 37 / 30 \\
 & R50\,$\cdot$\,512, photo. & 96 / 86 & 33 / 34 & 85 / 79 & 43 / 25 & 86 / 72 & 20 / 14 \\
DP & R18\,$\cdot$\,S, none & 83 / 72 & 54 / 54 & 46 / 40 & 27 / 25 & 81 / 73 & 29 / 27 \\
 & R18\,$\cdot$\,S, photo. & 73 / 74 & 45 / 44 & 55 / 51 & 36 / 26 & 68 / 60 & 27 / 18 \\
 & R50\,$\cdot$\,S, none & 62 / 80 & 42 / 44 & 46 / 42 & 28 / 24 & 48 / 87 & 23 / 22 \\
 & R50\,$\cdot$\,S, photo. & 66 / 70 & 31 / 50 & 56 / 60 & 27 / 33 & 71 / 67 & 19 / 18 \\
 & R18\,$\cdot$\,L, none & 55 / 65 & 42 / 61 & 33 / 39 & 18 / 29 & 63 / 56 & 21 / 33 \\
 & R18\,$\cdot$\,L, photo. & 55 / 69 & 39 / 46 & 46 / 51 & 29 / 36 & 71 / 48 & 19 / 26 \\
 & R50\,$\cdot$\,L, none & 69 / 53 & 42 / 51 & 40 / 40 & 26 / 25 & 49 / 41 & 27 / 20 \\
 & R50\,$\cdot$\,L, photo. & 58 / 64 & 38 / 49 & 52 / 50 & 24 / 34 & 43 / 48 & 16 / 21 \\
ACT (pt) & R18\,$\cdot$\,512, none & 99 / 97 & 76 / 86 & 81 / 78 & 57 / 52 & 93 / 80 & 45 / 42 \\
 & R18\,$\cdot$\,512, photo. & 97 / 95 & 79 / 80 & 84 / 83 & 60 / 66 & 95 / 92 & 46 / 40 \\
 & R50\,$\cdot$\,512, none & 94 / 95 & 83 / 77 & 84 / 85 & 71 / 63 & 92 / 92 & 45 / 46 \\
 & R50\,$\cdot$\,512, photo. & 97 / 92 & 79 / 83 & 88 / 86 & 68 / 68 & 93 / 91 & 43 / 40 \\
DP (pt) & R18\,$\cdot$\,L, none & 85 / 85 & 72 / 64 & 60 / 63 & 42 / 48 & 69 / 67 & 39 / 46 \\
 & R18\,$\cdot$\,L, photo. & 89 / 87 & 74 / 74 & 74 / 74 & 49 / 55 & 78 / 67 & 34 / 50 \\
 & R50\,$\cdot$\,L, none & 76 / 91 & 66 / 73 & 63 / 65 & 45 / 52 & 67 / 78 & 37 / 51 \\
 & R50\,$\cdot$\,L, photo. & 90 / 82 & 73 / 65 & 75 / 60 & 55 / 52 & 84 / 70 & 44 / 45 \\
\bottomrule
\end{tabular}

\end{table*}

\section{The MINERVA factorial: exchange table and success rates}
\label{sec:supp-exchange}
\begin{figure}[t]
  \centering
  \includegraphics[width=\linewidth]{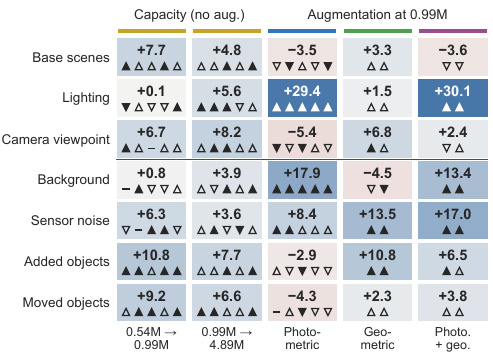}
  \caption{\textbf{Exchange table of the MINERVA factorial.}
  Each cell is the paired change in success (pp) on the same episodes of one family, averaged over the training seeds.
  Markers below the mean show each seed in order (1000--5000 in the capacity and photometric columns, 1000 and 2000 in the others): pointing up or down with the sign of its change, filled where its 95\% interval for fixed models excludes zero.
  Capacity columns compare unaugmented models; augmentation columns compare against the unaugmented \cone model.
  Below the rule are the four families of the extended panel.}
  \label{fig:supp-exchange}
\end{figure}

\Cref{fig:supp-exchange} summarizes, for MINERVA alone, what capacity and each augmentation buy on every family, and \cref{tab:supp-main} gives the success rates of every configuration, averaged over training seeds.
Augmentation also reaches beyond the perturbation it simulates: at \cone, geometric augmentation improves success under sensor noise by $+8.5$\ci{2.0}{15.0} and $+18.5$\ci{11.5}{26.0} points and with added objects by $+11.0$\ci{4.0}{18.0} and $+10.5$\ci{2.0}{18.5}, every interval excluding zero.

\begin{table}[!b]
  \caption{\textbf{Longer training} (MINERVA, preregistered).
  Photometric lighting gain and viewpoint change (paired, pp) and unaugmented lighting success (\%) after 20k, 50k and 100k updates of the same runs; $^{*}$: 95\% interval excludes zero.
  The interaction row is the gain at \cfive minus that at \chalf (C1).}
  \label{tab:supp-fulltrain}
  \centering
  \footnotesize
  \setlength{\tabcolsep}{2.2pt}
\begin{tabular}{@{}lrrrrrr@{}}
\toprule
 & \multicolumn{2}{c}{20k} & \multicolumn{2}{c}{50k} & \multicolumn{2}{c}{100k} \\
\cmidrule(lr){2-3}\cmidrule(lr){4-5}\cmidrule(l){6-7}
 & s1000 & s2000 & s1000 & s2000 & s1000 & s2000 \\
\midrule
\multicolumn{7}{@{}l}{\emph{Photometric lighting gain (pp)}} \\
0.54M & $+12.5^{*}$ & $+17.9^{*}$ & $+23.8^{*}$ & $+25.0^{*}$ & $+17.9^{*}$ & $+29.2^{*}$ \\
0.99M & $+30.4^{*}$ & $+31.0^{*}$ & $+36.3^{*}$ & $+35.7^{*}$ & $+32.1^{*}$ & $+41.1^{*}$ \\
4.89M & $+45.8^{*}$ & $+37.5^{*}$ & $+46.4^{*}$ & $+58.9^{*}$ & $+56.5^{*}$ & $+62.5^{*}$ \\
4.89M $-$ 0.54M & $+33.3^{*}$ & $+19.6^{*}$ & $+22.6^{*}$ & $+33.9^{*}$ & $+38.7^{*}$ & $+33.3^{*}$ \\
\addlinespace[2pt]
\multicolumn{7}{@{}l}{\emph{Photometric viewpoint change (pp)}} \\
0.54M & $-4.2$ & $-8.3$ & $+6.0$ & $-11.3^{*}$ & $+8.9^{*}$ & $-9.5^{*}$ \\
0.99M & $-16.7^{*}$ & $-1.8$ & $-10.7^{*}$ & $-3.6$ & $-13.1^{*}$ & $-3.0$ \\
4.89M & $-6.5$ & $-9.5^{*}$ & $-11.3^{*}$ & $-3.0$ & $-3.6$ & $-3.6$ \\
\addlinespace[2pt]
\multicolumn{7}{@{}l}{\emph{Unaugmented lighting success (\%)}} \\
0.54M & 8.9 & 5.4 & 7.1 & 6.0 & 8.3 & 3.6 \\
0.99M & 2.4 & 7.7 & 3.0 & 7.1 & 4.2 & 7.1 \\
4.89M & 14.9 & 14.9 & 11.3 & 8.3 & 10.1 & 7.7 \\
\bottomrule
\end{tabular}

\end{table}

\begin{table*}[t]
  \caption{\textbf{Success rates (\%) of the MINERVA factorial} after 20k updates, averaged over the $n$ training seeds; 168 episodes per family, except 200 for sensor noise and added and moved objects.}
  \label{tab:supp-main}
  \centering
  \footnotesize
  \setlength{\tabcolsep}{2.4pt}
\begin{tabular}{@{}llrrrrrrrr@{}}
\toprule
 & & & \multicolumn{3}{c}{504-episode panel} & \multicolumn{4}{c}{Extended panel} \\
\cmidrule(lr){4-6}\cmidrule(l){7-10}
Params & Aug. & $n$ & Base & Light & Camera & Backgr. & Noise & Added & Moved \\
\midrule
0.54M & none & 5 & 78.2 & 5.0 & 19.3 & 5.6 & 50.7 & 55.5 & 38.9 \\
 & photometric & 5 & 74.5 & 24.9 & 14.0 & 18.6 & 54.8 & 46.0 & 37.3 \\
 & geometric & 2 & 78.0 & 3.9 & 23.2 & 2.7 & 55.5 & 61.5 & 42.5 \\
 & photo.\,+\,geo. & 2 & 74.1 & 31.3 & 21.4 & 20.2 & 59.8 & 59.0 & 37.3 \\
\addlinespace[2pt]
0.99M & none & 5 & 86.0 & 5.1 & 26.0 & 6.4 & 57.0 & 66.3 & 48.1 \\
 & photometric & 5 & 82.5 & 34.5 & 20.6 & 24.3 & 65.4 & 63.4 & 43.8 \\
 & geometric & 2 & 90.2 & 6.5 & 37.5 & 4.5 & 66.3 & 74.8 & 49.0 \\
 & photo.\,+\,geo. & 2 & 83.3 & 35.1 & 33.0 & 22.3 & 69.8 & 70.5 & 50.5 \\
\addlinespace[2pt]
4.89M & none & 5 & 90.7 & 10.7 & 34.2 & 10.4 & 60.6 & 74.0 & 54.7 \\
 & photometric & 5 & 92.1 & 59.3 & 29.4 & 34.8 & 70.1 & 76.4 & 53.2 \\
 & geometric & 2 & 91.7 & 16.4 & 47.0 & 12.5 & 63.5 & 75.8 & 57.8 \\
 & photo.\,+\,geo. & 2 & 90.5 & 62.2 & 37.2 & 41.7 & 71.8 & 75.8 & 53.5 \\
\addlinespace[2pt]
11.0M & none & 2 & 92.0 & 10.1 & 41.4 & 12.5 & 71.8 & 81.8 & 59.3 \\
 & photometric & 2 & 84.5 & 58.0 & 34.8 & 39.3 & 67.5 & 72.3 & 55.3 \\
\bottomrule
\end{tabular}

\end{table*}

\begin{figure*}[t]
  \centering
  \includegraphics[width=\textwidth]{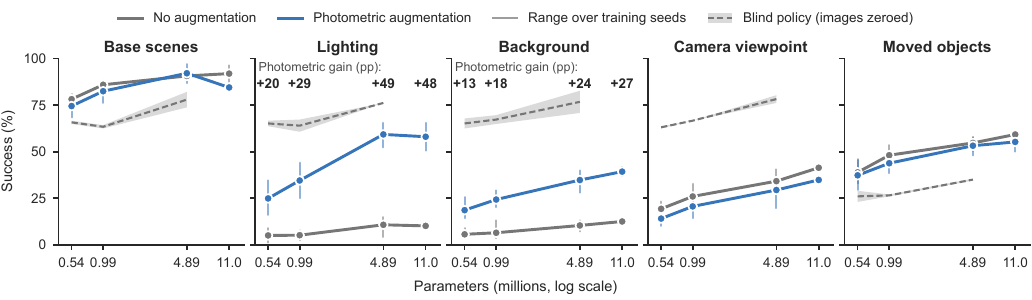}
  \caption{\textbf{MINERVA success against capacity on five families}, without (gray) and with (blue) photometric augmentation; markers are means over the training seeds (five; two at \cten), vertical ranges span the seeds; the dashed line and band give the blind policy at the three released sizes (mean and range over seeds 1000 and 2000).
  The augmented models stay below the floor under lighting, background and viewpoint changes; when objects are moved, both arms beat it.}
  \label{fig:supp-capacity}
\end{figure*}

\Cref{fig:supp-capacity} shows the capacity curves of the main paper's Fig.~\ref{fig:capacity} on five families.

\Cref{tab:supp-fulltrain} gives the preregistered check of longer training: the same runs at 20k, 50k and 100k updates.

{\let\FloatBarrier\relax
\section{Interactions in other scales}
}\label{sec:supp-scale}
Re-expressed as retention (lighting success divided by base-scene success), the MINERVA lighting interaction stays positive with an interval excluding zero in four of five seeds; in logits it excludes zero only in seeds 1000 and 4000 (\cref{tab:supp-scale}; same paired bootstrap, not registered).
The unaugmented \chalf model starts near the bottom of the scale, where a rise from 5\% to 25\% is itself a large change in logits.

\begin{table}[h]
  \caption{\textbf{Lighting interactions in three scales}: points, retention points and logits; $^{*}$: 95\% interval excludes zero.}
  \label{tab:supp-scale}
  \centering
  \scriptsize
  \setlength{\tabcolsep}{1.6pt}
\begin{tabular}{@{}llrrr@{}}
\toprule
Interaction & Seed & Points & Retention & Logit \\
\midrule
MINERVA \chalf$\to$\cfive, photometric & 1000 & $+33.3^{*}$ & $+37.4^{*}$ & $+1.16^{*}$ \\
 & 2000 & $+19.6^{*}$ & $+16.9^{*}$ & $+0.19$ \\
 & 3000 & $+19.6^{*}$ & $+9.0$ & $-0.04$ \\
 & 4000 & $+28.6^{*}$ & $+25.4^{*}$ & $+1.45^{*}$ \\
 & 5000 & $+42.3^{*}$ & $+38.4^{*}$ & $+0.44$ \\
\addlinespace[2pt]
ACT small$\to$large, photometric & 1000 & $-4.8$ & $+6.9$ & $-0.28$ \\
 & 2000 & $-32.1^{*}$ & $-24.9^{*}$ & $-1.84^{*}$ \\
 & 3000 & $-16.1^{*}$ & $-27.2^{*}$ & $-0.76^{*}$ \\
\addlinespace[2pt]
DP small$\to$large, photometric & 1000 & $+10.7$ & $+29.3^{*}$ & $+0.58^{*}$ \\
 & 2000 & $-0.6$ & $-4.7$ & $0.00$ \\
 & 3000 & $+4.8$ & $-7.2$ & $+0.06$ \\
\addlinespace[2pt]
MINERVA flow \chalf$\to$\cfive, photometric & 1000 & $+35.1^{*}$ & $+36.8^{*}$ & $+1.96^{*}$ \\
 & 2000 & $+18.5^{*}$ & $+20.4^{*}$ & $+0.35$ \\
\addlinespace[2pt]
MINERVA \cfive$\to$43.8M, photometric & 1000 & $-1.8$ & $-6.5$ & $-0.26$ \\
 & 2000 & $+13.7^{*}$ & $+9.1$ & $+0.64^{*}$ \\
\addlinespace[2pt]
MINERVA \chalf$\to$\cfive, half strength & 1000 & $+27.4^{*}$ & $+23.0^{*}$ & $+0.84$ \\
 & 2000 & $+29.8^{*}$ & $+34.8^{*}$ & $+1.13^{*}$ \\
\bottomrule
\end{tabular}

\end{table}

{\let\FloatBarrier\relax
\section{Task-level intervals and duplicate variants}
}\label{sec:supp-tasks}
The stratified variant bootstrap of the main paper resamples the variants of each suite and family (21 on the 504-episode panel).
Variants of one task are not independent: they share its scene and initial states, and some are identical for our policies.
All language variants of a task present the same scene to a task-ID policy, and some lighting variants render identically: for instance, the panel's two lighting variants of the orange-juice task differ in the direction, specular term and shadow flag of two lamps, yet their first observations are equal pixel for pixel.
Among the \NlightPairs same-task pairs of lighting variants, \NlightDupPairs have identical outcomes for all \NrerunModels model checkpoints and both episodes although those outcomes vary, so they act as duplicates.
\Cref{tab:supp-cluster} compares the registered intervals with intervals that resample the 33 to 36 tasks of each of these families instead (stratified by suite, each resample averaging the per-suite rate changes).
Task-level intervals are wider by a median factor of \NtaskWidth.
The photometric lighting gains remain positive in every seed; the 20k lighting interactions from \chalf exclude zero under both intervals in some seeds but not in others, and several base-scene and viewpoint effects no longer exclude zero.
After 100k updates, the interactions from \chalf and from \cone to \cfive exclude zero in both seeds under either interval.
The preregistered verdicts use the registered variant bootstrap.

\noindent\textbf{Checkpoints and repeated evaluation.}
From 17.5k to 20k updates, four MINERVA models move by \NcheckCamMeanAbs\pp on viewpoint on average (K1 inconclusive) and keep their photometric lighting gain within a quarter of its 17.5k value (K2 supported), but their base-scene success changes by as much as $-14.3$\ci{-22.0}{-7.1} points.
Repeated evaluation also varies: language variants of one task re-run the same episodes for our policies, and across \NrerunPairs such pairs and \NrerunModels checkpoints \NrerunFlip\% of the outcomes differ between the two runs.

\begin{table*}[t]
  \caption{\textbf{Variant-level and task-level 95\% intervals} for the paired changes (pp) behind the main claims, seeds 1000--3000, at 20k updates unless marked 100k.
  Bold: the task-level interval includes zero although the variant-level interval does not.}
  \label{tab:supp-cluster}
  \centering
  \scriptsize
  \setlength{\tabcolsep}{1.8pt}
\begin{tabular}{@{}llrccrccrcc@{}}
\toprule
 & & \multicolumn{3}{c}{Seed 1000} & \multicolumn{3}{c}{Seed 2000} & \multicolumn{3}{c}{Seed 3000} \\
\cmidrule(lr){3-5}\cmidrule(lr){6-8}\cmidrule(l){9-11}
Comparison & Family & $\Delta$ & Variants & Tasks & $\Delta$ & Variants & Tasks & $\Delta$ & Variants & Tasks \\
\midrule
Photometric, 0.54M & Lighting & $+12.5$ & $[6.0,19.6]$ & $[3.1,25.0]$ & $+17.9$ & $[10.7,25.6]$ & $[5.8,33.9]$ & $+25.6$ & $[18.5,33.3]$ & $[16.8,38.0]$ \\
Photometric, 0.99M & Lighting & $+30.4$ & $[22.0,38.7]$ & $[18.7,49.7]$ & $+31.0$ & $[22.6,39.3]$ & $[18.8,45.1]$ & $+22.0$ & $[14.3,29.8]$ & $[11.2,37.0]$ \\
Photometric, 4.89M & Lighting & $+45.8$ & $[36.9,54.8]$ & $[31.9,57.0]$ & $+37.5$ & $[29.7,45.8]$ & $[23.5,50.4]$ & $+45.2$ & $[37.5,53.0]$ & $[33.5,61.6]$ \\
Interaction 0.54M$\to$0.99M & Lighting & $+17.9$ & $[7.1,28.6]$ & $[4.0,37.7]$ & $+13.1$ & $[2.4,23.2]$ & {\boldmath$[-2.6,28.1]$} & $-3.6$ & $[-12.5,5.4]$ & $[-14.9,10.1]$ \\
Interaction 0.54M$\to$4.89M & Lighting & $+33.3$ & $[22.6,44.0]$ & $[14.3,46.6]$ & $+19.6$ & $[8.9,29.8]$ & {\boldmath$[-1.9,35.3]$} & $+19.6$ & $[9.5,29.2]$ & $[6.3,35.4]$ \\
Interaction 0.99M$\to$4.89M & Lighting & $+15.5$ & $[4.8,26.8]$ & {\boldmath$[-8.9,29.9]$} & $+6.5$ & $[-4.2,16.7]$ & $[-13.9,22.4]$ & $+23.2$ & $[14.3,32.1]$ & $[10.4,36.3]$ \\
Photo.\,+\,geo., 0.99M & Lighting & $+35.7$ & $[26.8,44.6]$ & $[23.6,51.9]$ & $+24.4$ & $[15.5,33.9]$ & $[14.8,40.8]$ & -- & -- & -- \\
Capacity 0.99M$\to$4.89M & Lighting & $+12.5$ & $[7.1,18.5]$ & $[4.6,23.2]$ & $+7.1$ & $[0.6,13.7]$ & {\boldmath$[-0.5,17.7]$} & $+8.3$ & $[3.0,14.3]$ & $[2.8,19.7]$ \\
Photometric, 0.99M & Viewpoint & $-16.7$ & $[-26.8,-7.1]$ & $[-29.2,-4.0]$ & $-1.8$ & $[-8.9,6.0]$ & $[-6.7,5.5]$ & $-8.3$ & $[-16.1,-0.6]$ & {\boldmath$[-18.9,0.7]$} \\
Photometric, 4.89M & Viewpoint & $-6.5$ & $[-15.5,2.4]$ & $[-15.4,1.2]$ & $-9.5$ & $[-18.5,-1.2]$ & {\boldmath$[-21.5,2.1]$} & $-2.4$ & $[-12.5,8.3]$ & $[-16.1,8.6]$ \\
Geometric, 0.99M & Viewpoint & $+9.5$ & $[1.8,17.9]$ & $[0.9,17.6]$ & $+4.2$ & $[-3.6,11.9]$ & $[-5.0,13.2]$ & -- & -- & -- \\
Capacity 0.54M$\to$0.99M & Viewpoint & $+18.5$ & $[8.3,28.6]$ & $[5.3,32.6]$ & $+5.4$ & $[-3.6,14.9]$ & $[-7.8,15.4]$ & $0.0$ & $[-9.5,9.5]$ & $[-10.5,12.9]$ \\
Capacity 0.54M$\to$0.99M & Base & $+8.9$ & $[3.0,15.5]$ & {\boldmath$[-1.0,20.4]$} & $+7.1$ & $[0.0,14.3]$ & $[-3.6,18.9]$ & $+6.0$ & $[-1.2,13.1]$ & $[-5.6,19.2]$ \\
Photometric, 0.54M & Base & $+1.8$ & $[-4.8,8.3]$ & $[-7.5,12.5]$ & $-10.1$ & $[-16.7,-3.0]$ & {\boldmath$[-21.6,2.7]$} & $-9.5$ & $[-17.9,-1.2]$ & {\boldmath$[-22.0,4.5]$} \\
\addlinespace[3pt]
Interaction 0.54M$\to$0.99M, 100k & Lighting & $+14.3$ & $[6.5,21.4]$ & $[3.7,23.4]$ & $+11.9$ & $[3.6,20.2]$ & $[0.4,23.0]$ & -- & -- & -- \\
Interaction 0.54M$\to$4.89M, 100k & Lighting & $+38.7$ & $[29.2,48.8]$ & $[20.9,52.9]$ & $+33.3$ & $[23.2,43.5]$ & $[17.6,44.5]$ & -- & -- & -- \\
Interaction 0.99M$\to$4.89M, 100k & Lighting & $+24.4$ & $[13.7,35.1]$ & $[5.1,40.1]$ & $+21.4$ & $[11.9,31.0]$ & $[6.7,34.1]$ & -- & -- & -- \\
Photometric, 0.99M, 100k & Viewpoint & $-13.1$ & $[-22.6,-4.2]$ & $[-22.5,-1.7]$ & $-3.0$ & $[-12.5,6.5]$ & $[-16.1,11.4]$ & -- & -- & -- \\
\addlinespace[3pt]
Photometric, 4.89M & Backgr. & $+31.5$ & $[23.8,39.9]$ & $[20.6,40.9]$ & $+16.7$ & $[7.7,26.2]$ & $[4.8,27.5]$ & $+31.0$ & $[22.6,39.9]$ & $[19.0,41.7]$ \\
Interaction 0.54M$\to$4.89M & Backgr. & $+19.0$ & $[10.1,28.6]$ & $[9.1,28.0]$ & $+4.8$ & $[-3.6,13.1]$ & $[-4.8,13.6]$ & $+23.8$ & $[14.3,33.3]$ & $[12.1,33.1]$ \\
\bottomrule
\end{tabular}

\end{table*}

{\let\FloatBarrier\relax
\section{Per-suite results}
}\label{sec:supp-suites}
\Cref{tab:supp-suites} splits fifteen of the paired changes behind the main claims by suite, as means over seeds 1000 and 2000.
Each suite contributes 42 episodes per family, or 50 for moved objects, so single cells are coarse.
In \NsuiteKeep of the \NsuiteRows comparisons every suite has the sign of the aggregate, and the \NsuiteRevCells suite values of opposite sign (bold) lie within \NsuiteRevMax points of zero.
Magnitudes differ widely between suites: the gaps below the floor under lighting are smallest in the long-horizon suite, where the blind policies also succeed least, and the gain from pretraining in ACT ranges from about ten to over seventy points across the suites.

\begin{table}[t]
  \caption{\textbf{Per-suite paired changes} (pp) behind the main claims, mean over seeds 1000 and 2000.
  Long: LIBERO-10.
  Bold: opposite in sign to the change over all suites.}
  \label{tab:supp-suites}
  \centering
  \scriptsize
  \setlength{\tabcolsep}{2.4pt}
  \begin{tabular}{@{}lrrrrr@{}}
\toprule
Comparison & Spatial & Object & Goal & Long & All \\
\midrule
\multicolumn{6}{@{}l}{\textit{Unaugmented minus blind, lighting}} \\
MINERVA 0.54M & $-77.4$ & $-84.5$ & $-46.4$ & $-23.8$ & $-58.0$ \\
MINERVA 4.89M & $-59.5$ & $-92.9$ & $-59.5$ & $-33.3$ & $-61.3$ \\
ACT R18\,$\cdot$\,128 & $-64.3$ & $-79.8$ & $-69.0$ & $-14.3$ & $-56.8$ \\
DP R18\,$\cdot$\,S & $-19.0$ & $-9.5$ & $-17.9$ & $\mathbf{+1.2}$ & $-11.3$ \\
\midrule
\multicolumn{6}{@{}l}{\textit{Photometric gain, lighting}} \\
MINERVA 0.54M & $+20.2$ & $0.0$ & $+21.4$ & $+19.0$ & $+15.2$ \\
MINERVA 4.89M & $+56.0$ & $+17.9$ & $+64.3$ & $+28.6$ & $+41.7$ \\
MINERVA, 4.89M minus 0.54M & $+35.7$ & $+17.9$ & $+42.9$ & $+9.5$ & $+26.5$ \\
ACT R50\,$\cdot$\,512 & $+41.7$ & $+58.3$ & $+40.5$ & $+28.6$ & $+42.3$ \\
DP R50\,$\cdot$\,L & $+21.4$ & $+23.8$ & $+25.0$ & $+27.4$ & $+24.4$ \\
\midrule
\multicolumn{6}{@{}l}{\textit{Pretraining without augmentation, lighting}} \\
ACT R18\,$\cdot$\,512 & $+10.7$ & $+76.2$ & $+39.3$ & $+41.7$ & $+42.0$ \\
DP R18\,$\cdot$\,L & $+60.7$ & $+46.4$ & $+29.8$ & $+15.5$ & $+38.1$ \\
\midrule
\multicolumn{6}{@{}l}{\textit{Viewpoint}} \\
MINERVA 4.89M, none minus blind & $-51.2$ & $-51.2$ & $-41.7$ & $-19.0$ & $-40.8$ \\
MINERVA 0.99M, photo. minus none & $-8.3$ & $-19.0$ & $\mathbf{+4.8}$ & $-14.3$ & $-9.2$ \\
\midrule
\multicolumn{6}{@{}l}{\textit{Moved objects, unaugmented minus blind}} \\
MINERVA 4.89M & $+32.0$ & $+20.0$ & $+3.0$ & $+29.0$ & $+21.0$ \\
ACT R18\,$\cdot$\,128 & $+29.0$ & $+10.0$ & $\mathbf{-1.0}$ & $+39.0$ & $+19.3$ \\
\bottomrule
\end{tabular}

\end{table}

\section{Feature invariance index}
\label{sec:supp-invariance}
\begin{figure}[t]
  \centering
  \includegraphics[width=\linewidth]{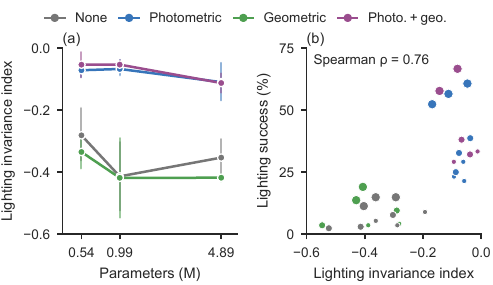}
  \caption{\textbf{Feature invariance in MINERVA (preregistered).}
  (a) Lighting invariance index of the encoder features per capacity and arm (seed means; ranges span the seeds); zero means a lighting change moves the features as much as a real change of initial state.
  (b) Lighting success against that index for the \NfeatModels models of seeds 1000--3000 at 20k updates; marker size grows with capacity.}
  \label{fig:supp-features}
\end{figure}

For each model we take the encoder output that enters the action head, computed on the first frame of an episode with both views.
For a perturbation variant and its base task under the same initial state, the invariance index is $\cos(z_{\text{base}},z_{\text{pert}})-\cos(z_{\text{base},0},z_{\text{base},1})$, where the second term, between initial states 0 and 1 of the base task, calibrates the feature change caused by a real change of state.
We average over all pairs of a model and family, use the variant bootstrap of the main paper for intervals, and compute the index for lighting and camera viewpoint only.
The pairing list holds 336 pairs, 42 per suite for each of the two families: every lighting and viewpoint variant of the 504-episode panel under both of its initial states, each matched with its base task under the same saved state.
The list, the feature definition and the code were frozen on 27 October 2026, before the first feature was computed; the index covers the 30 models of seeds 1000--3000 at 20k updates.
\Cref{fig:supp-features} shows the index per capacity and arm and its relation to lighting success: photometric augmentation makes the features invariant at every capacity (\NinvPhotoSmall, \NinvPhotoMid and \NinvPhotoLarge with it, \NinvNoneSmall, \NinvNoneMid and \NinvNoneLarge without), and the index tracks lighting success (Spearman $\rho=\Nrho$ over \NfeatModels models), but it does not rise with capacity (F1 refuted): the photometric models at \cfive are no more invariant than those at \chalf, yet over these three seeds they solve \NrateLightPhotoLarge\% of lighting episodes instead of \NrateLightPhotoSmall\%.

\noindent\textbf{Encoder--head hybrids.}
\Cref{tab:supp-hybrid} gives the photometric gain of the four combinations of the \chalf and \cfive encoder and head (\cref{sec:supp-arch}).
On lighting, the large encoder on the small head adds \NhybEncFracMin to \NhybEncFracMax\% of what the full \cfive model adds to the gain of the \chalf model, in every seed with an interval excluding zero, whereas the large head on the small encoder does so in one seed of three (A1 inconclusive, A2 refuted); on background textures both modules raise the gain in every seed, with intervals excluding zero in two of three (A3 supported for the head).

\begin{table}[t]
  \caption{\textbf{Where the MINERVA multiplier sits.}
  Photometric gain (pp, mean over seeds 1000--3000) for the four combinations of the \chalf and \cfive encoder and head, and its change relative to the \chalf model (four-arm interaction, seed mean; in parentheses the number of seeds whose 95\% interval excludes zero).}
  \label{tab:supp-hybrid}
  \centering
  \footnotesize
  \setlength{\tabcolsep}{3pt}
\begin{tabular}{@{}llrrrrr@{}}
\toprule
 & & & \multicolumn{2}{c}{Lighting} & \multicolumn{2}{c}{Background} \\
\cmidrule(lr){4-5}\cmidrule(l){6-7}
Encoder & Head & Params & Gain & vs.\ \chalf & Gain & vs.\ \chalf \\
\midrule
small & small & 0.54M & 18.7 & -- & 10.5 & -- \\
small & large & 3.10M & 28.6 & $+9.9$ (1/3) & 21.6 & $+11.1$ (2/3) \\
large & small & 2.30M & 36.7 & $+18.1$ (3/3) & 19.0 & $+8.5$ (2/3) \\
large & large & 4.89M & 42.9 & $+24.2$ (3/3) & 26.4 & $+15.9$ (2/3) \\
\bottomrule
\end{tabular}

\end{table}

\section{Released checkpoints as an external reference}
\label{sec:supp-public}
\Cref{tab:supp-public} scores the four released MINERVA checkpoints~\cite{sendai2026minerva} on our 504-episode panel with their own normalizers, task mapping and released policy settings.
They differ from our models in objective, distillation teacher and training length, and were trained without photometric augmentation, so they are an external reference rather than a controlled comparison.
From \chalf to \cfive, viewpoint success rises from \NpubCamSmall\% to \NpubCamLarge\% while lighting success stays between \NpubLightMin\% and \NpubLightMax\%, the same split as in our unaugmented models.

\begin{table}[h]
  \caption{\textbf{Released MINERVA checkpoints on our panel} (success, \%; 168 episodes per family).}
  \label{tab:supp-public}
  \centering
  \footnotesize
  \setlength{\tabcolsep}{4pt}
\begin{tabular}{@{}lrlrrr@{}}
\toprule
Checkpoint & Params & Training & Base & Lighting & Camera \\
\midrule
t05 & 544,936 & flow, distilled & 94.0 & 7.1 & 11.3 \\
t1M & 993,912 & flow, distilled & 93.5 & 3.0 & 22.0 \\
t5 & 4,886,983 & flow & 97.0 & 6.5 & 44.6 \\
t5D & 4,903,496 & flow, distilled & 95.2 & 8.3 & 41.1 \\
\bottomrule
\end{tabular}

\end{table}

\section{Robot-initialization variants}
\label{sec:supp-robot-init}
In the evaluation path we use, a robot-initialization variant of \liberoplus sets its perturbed arm pose when the environment is reset, and restoring the saved state of the base task then overwrites that pose, so the perturbation is not present when the episode starts.
We therefore did not evaluate these variants.

\section{Rendered illustrations}
\label{sec:supp-renders}
The images of Fig.~\ref{fig:floor} and Fig.~\ref{fig:displacement} of the main paper were chosen by rules written down before any of them was rendered, and the rendering produced no new scores.
The episodes are those of the blind and the unaugmented sighted MINERVA \cfive policies of seed 1000, from single-object pick-and-place tasks whose seven families are all on the panel.
The recovered episode is, among the moved-object episodes that the blind policy fails and the sighted policy solves, the one whose goal displacement is closest to the median of \NdispMedian{}\,cm (pick up the milk and place it in the basket; the basket moves \NepBasketMove{}\,cm and the milk \NepMilkMove{}\,cm); the lost episode is the first lighting episode of the same task that the blind policy solves and the sighted policy fails.
Both were replayed with the evaluation code, renderer, seeds and initial states of the scoring run, and both replays reproduced the recorded outcomes of both policies.
The blind policy solves the lighting episode at step \NepLightBlindStep and the sighted policy the moved-object episode at step \NepMovedSightedStep; the two failures run to the \NepHorizon-step limit.
Frames were rendered from the policy's camera without changing its observations; the gripper path projects the end-effector position, dashed up to the first command to close the gripper (diamond), solid afterwards and ending in a dot.
The thumbnails are the first observation of the lowest-numbered variant of each family for the same task, and the displacement insets show the moved-object variants closest to 2 and to 15\,cm, with circles at the goal objects' positions in the original task's first initial state.

\section{Compute}
All training and evaluation ran on \NcomputeGpus NVIDIA A100 80GB GPUs, each job on a single GPU that several jobs could share.
\Cref{tab:supp-compute} gives the recorded GPU hours per training run and per evaluation panel, summed over the jobs of each run or panel; on a shared GPU these durations include time spent waiting, so they vary within a group.
The training runs and evaluations in the paper amount to \NcomputeJobHours GPU hours over \NcomputeJobs jobs, which occupied the GPUs for \NcomputeCardHours card hours in total; failed, interrupted, repeated and diagnostic jobs add \NcomputeExtraHours GPU hours.
The released MINERVA checkpoints of \cref{sec:supp-public} were trained by their authors and are not included.
Nor is the SmolVLA experiment (\cref{sec:supp-vla}): its four training runs took \NvlaTrainHours hours each on two GPUs of the same type (\NvlaTrainGpuHours GPU hours), and scoring the \NvlaEvalEpisodes episodes of its four models took about \NvlaEvalJobHours job hours, with up to four jobs per GPU.

\begin{table}[t]
  \caption{\textbf{GPU hours} per training run and per evaluation panel (median and range over the runs or panels of a group; A100 80GB).
  The 536-episode panel holds the moved-object, lighting and base episodes scored after 100k updates; the cost of one MINERVA continuation is recorded together with interrupted jobs, and it is left out of its group's median and range.}
  \label{tab:supp-compute}
  \centering
  \footnotesize
  \setlength{\tabcolsep}{4pt}
  \begin{tabular}{@{}lrrr@{}}
\toprule
Training run & Runs & Median & Range \\
\midrule
MINERVA 0.54M & 14 & 2.5 & 0.7--5.7 \\
MINERVA 0.99M & 14 & 3.1 & 0.7--6.2 \\
MINERVA 4.89M & 14 & 1.5 & 0.7--4.3 \\
MINERVA 11.0M & 4 & 2.2 & 1.0--3.4 \\
MINERVA 19.5M & 4 & 2.6 & 1.1--4.1 \\
MINERVA 43.8M & 4 & 2.6 & 1.2--4.3 \\
MINERVA flow & 8 & 2.2 & 1.1--4.8 \\
MINERVA half-strength photo. & 4 & 3.7 & 3.4--3.7 \\
MINERVA hybrids & 12 & 1.9 & 0.7--3.4 \\
MINERVA 20k$\to$100k continuation & 12 & 6.9 & 2.6--8.8 \\
ACT & 20 & 1.2 & 0.7--2.4 \\
ACT, group normalization & 8 & 1.2 & 0.8--1.7 \\
ACT, pretrained encoder & 8 & 1.6 & 1.1--2.3 \\
DP & 20 & 2.4 & 0.8--4.8 \\
DP, pretrained encoder & 8 & 2.8 & 1.1--4.0 \\
Blind MINERVA & 6 & 1.0 & 0.9--1.1 \\
Blind ACT & 4 & 0.8 & 0.7--0.9 \\
Blind DP & 4 & 1.0 & 1.0--1.0 \\
ACT 20k$\to$100k & 6 & 5.6 & 3.5--9.6 \\
ACT, pretrained, 20k$\to$100k & 4 & 6.3 & 3.2--9.4 \\
Blind ACT 20k$\to$100k & 2 & 2.1 & 2.0--2.2 \\
DP 20k$\to$100k & 6 & 9.6 & 5.7--15.2 \\
DP, pretrained, 20k$\to$100k & 4 & 10.0 & 5.4--14.5 \\
Blind DP 20k$\to$100k & 2 & 3.3 & 3.2--3.3 \\
\midrule
Evaluation panel & Panels & Median & Range \\
\midrule
MINERVA, 504 episodes & 116 & 2.3 & 1.7--4.1 \\
MINERVA, 768 episodes & 96 & 7.8 & 5.8--12.6 \\
ACT, 504 episodes & 40 & 2.5 & 1.8--3.4 \\
ACT, 768 episodes & 40 & 8.1 & 6.0--12.2 \\
ACT, 536 episodes & 12 & 2.5 & 1.9--2.9 \\
DP, 504 episodes & 32 & 3.2 & 2.4--3.9 \\
DP, 768 episodes & 32 & 9.3 & 7.9--14.3 \\
DP, 536 episodes & 12 & 2.3 & 1.8--3.1 \\
\bottomrule
\end{tabular}

\end{table}

\section{ACT and DP after 100k updates}
\label{sec:supp-longtrain}
The 20k ACT and DP models were trained for 20k updates of a schedule defined over 100k.
Five predictions (LT1--LT5), frozen before any of the runs below was trained or scored, test whether the price of photometric augmentation and the gains of pretraining remain after five times as many updates.

\noindent\textbf{Runs.}
We continued \NLTmodels models to 100k updates: the largest configurations of ACT (R50$\,\cdot\,$512) and DP (R50$\,\cdot\,$L) without and with photometric augmentation (training seeds 1000--3000), their ImageNet-pretrained counterparts (seeds 1000 and 2000) and the blind policies of the same heads (seeds 1000 and 2000).
Every continuation, as registered, loads the 20k weights, re-initializes the optimizer, follows the original schedule from update 20{,}000 on after a 500-update warm-up to the scheduled rate, and draws its data in a new order; the MINERVA continuations of \cref{tab:supp-fulltrain} restored the full training state instead.
The from-scratch ACT encoders are again trained without normalization (\cref{sec:supp-arch}).
Each 100k model was scored on the moved-object, lighting and base episodes of the panels (536 episodes).

\noindent\textbf{Quantities and rules.}
Recovery is counted on the moved-object episodes that the 20k blind policy of the same head and training seed fails (seed 1000 for the third seed), so that both budgets are read on the same episodes.
The price of augmentation is the recovery with photometric augmentation minus that without, pooled with equal weights over the from-scratch comparisons; intervals come from the stratified variant bootstrap, with one resample shared by all models and both budgets.
A pooled sign prediction (LT1, LT3) is supported when its 95\% interval lies on the predicted side of zero, and refuted when its 90\% interval lies within $\pm5$ points or its 95\% interval lies on the other side; a per-family prediction (LT2, LT4) is supported when both families' 95\% intervals lie on the predicted side; LT5 is supported when the lower end of the 90\% interval exceeds $-5$ points.
The verdicts were computed once, after all \NLTmodels models had been scored.

\noindent\textbf{Results.}
\Cref{tab:supp-longtrain} lists the predictions: all five are supported.
The pooled price of augmentation is \NLToneEst~[\NLToneEstLo, \NLToneEstHi] points after 100k updates and \NLTpriceTwenty~[\NLTpriceTwentyLo, \NLTpriceTwentyHi] for the same comparisons after 20k; the registered change between the two budgets is \NLTchange~[\NLTchangeLo, \NLTchangeHi] (\NLTchangeClass).
After 100k updates the price is negative in \NLToneNeg of the \NLToneN comparisons and comes from ACT, \NLToneAct~[\NLToneActLo, \NLToneActHi]; in DP it is \NLToneDp~[\NLToneDpLo, \NLToneDpHi], so we do not extend the conclusion to DP at that budget.
Two registered sensitivity analyses leave the pooled price in place: \NLToneSameBudget~[\NLToneSameBudgetLo, \NLToneSameBudgetHi] with the 100k blind policies as the reference, and \NLToneOtherAnchor~[\NLToneOtherAnchorLo, \NLToneOtherAnchorHi] when the third seed is referred to the blind policy of seed 2000.
\Cref{tab:supp-longtrain-rates} gives the success of every continued model.
The continued blind DP policy solves \NLTblindBaseDpLo--\NLTblindBaseDpHi\% of the base episodes.

\begin{table*}[t]
  \caption{\textbf{Predictions for ACT and DP after 100k updates} and their verdicts.
  Pooled estimates average the comparisons with equal weights; LT1, LT3 and LT5 concern the recovery under moved objects, LT2 and LT4 lighting success.}
  \label{tab:supp-longtrain}
  \centering
  \footnotesize
  \setlength{\tabcolsep}{4pt}
\begin{tabular}{@{}l>{\raggedright\arraybackslash}p{0.36\textwidth}l>{\raggedright\arraybackslash}p{0.40\textwidth}@{}}
\toprule
 & Prediction & Verdict & Estimate [95\% interval] (pp) \\
\midrule
LT1 & After 100k updates photometric augmentation still lowers the recovery under moved objects (ACT and DP from scratch, pooled). & supported & $-6.3$ [$-9.7$, $-2.9$]; ACT $-12.9$ [$-18.2$, $-7.4$]; DP $+0.4$ [$-3.9$, $+4.4$] \\
LT2 & The photometric gain in lighting success remains in each family. & supported & ACT $+44.4$ [$+38.7$, $+50.8$]; DP $+50.0$ [$+43.6$, $+56.5$] \\
LT3 & Pretraining still raises the recovery under moved objects (unaugmented, pooled). & supported & $+10.7$ [$+5.4$, $+16.1$]; ACT $+11.1$ [$+3.2$, $+19.1$]; DP $+10.3$ [$+4.6$, $+15.8$] \\
LT4 & Pretraining still raises unaugmented lighting success in each family. & supported & ACT $+56.5$ [$+49.1$, $+64.0$]; DP $+41.1$ [$+33.9$, $+47.9$] \\
LT5 & On the pretrained encoder, photometric augmentation lowers the recovery by less than 5 points (pooled). & supported & $+0.2$ [$-2.8$, $+3.4$]; 90\% interval from $-2.3$ \\
\bottomrule
\end{tabular}

\end{table*}

\begin{table}[t]
  \caption{\textbf{Success (\%) after 100k updates} of every continued model, per training seed in increasing order (three seeds from scratch, two otherwise): ACT R50$\,\cdot\,$512 and DP R50$\,\cdot\,$L, and the blind policies of the same heads.}
  \label{tab:supp-longtrain-rates}
  \centering
  \scriptsize
  \setlength{\tabcolsep}{2pt}
\begin{tabular}{@{}llrrr@{}}
\toprule
Family & Configuration & Base & Lighting & Moved obj. \\
\midrule
ACT & from scratch, none & 94.6 / 88.7 / 88.1 & 28.6 / 40.5 / 41.7 & 56.5 / 52.0 / 55.0 \\
 & from scratch, photo. & 88.7 / 76.8 / 86.9 & 76.2 / 86.3 / 81.5 & 49.0 / 40.0 / 49.0 \\
 & pretrained, none & 91.7 / 92.9 & 91.1 / 91.1 & 64.0 / 66.5 \\
 & pretrained, photo. & 95.2 / 95.2 & 92.3 / 85.1 & 64.0 / 65.0 \\
 & blind & 79.8 / 60.1 & 66.1 / 68.5 & 30.0 / 36.0 \\
\addlinespace[2pt]
DP & from scratch, none & 95.2 / 91.1 / 91.1 & 39.3 / 27.4 / 33.9 & 54.0 / 62.0 / 59.0 \\
 & from scratch, photo. & 91.1 / 93.5 / 92.3 & 86.9 / 82.1 / 81.5 & 56.5 / 57.5 / 63.0 \\
 & pretrained, none & 94.6 / 96.4 & 75.6 / 73.2 & 63.0 / 67.5 \\
 & pretrained, photo. & 97.6 / 97.0 & 90.5 / 93.5 & 67.0 / 66.5 \\
 & blind & 79.8 / 73.8 & 74.4 / 76.2 & 34.5 / 42.5 \\
\bottomrule
\end{tabular}

\end{table}

\section{ACT with group normalization}
\label{sec:supp-actnorm}
The from-scratch ACT encoders of the main tables are trained without normalization (\cref{sec:supp-arch}), whereas the pretrained ones hold frozen ImageNet statistics, so the comparison of the two also changes the normalization.
Four predictions (GN1--GN4), frozen before any of the models below was trained, test whether the effects reported for ACT hold when the from-scratch encoder is normalized.

\noindent\textbf{Runs.}
We trained \NGNmodels ACT models with the two configurations that have a pretrained counterpart (R18$\,\cdot\,$512 and R50$\,\cdot\,$512), without and with photometric augmentation, with training seeds 1000 and 2000.
The only change from the models of the main tables is that every frozen batch-normalization layer of the ResNet is replaced by group normalization with one group per 16 channels and trainable affine parameters, the rule DP applies from scratch; data, schedule, 20k updates, optimizer, augmentation, task input and execution are unchanged.
Each model was scored on both panels (1{,}272 episodes).

\noindent\textbf{Quantities and rules.}
The reference blind policy is ACT R18$\,\cdot\,$512 of the same training seed, as in Table~\ref{tab:blind} of the main paper.
GN1 and GN2 concern lighting success per configuration (the mean of the two seeds) and are supported when both configurations' 95\% intervals lie on the predicted side of zero; GN3 and GN4 concern the recovery under moved objects, pooled with equal weights over the four configuration$\times$seed comparisons, and are supported when the 95\% interval lies on the predicted side and refuted when the 90\% interval lies within $\pm5$ points or the 95\% interval lies on the other side.
Intervals come from the stratified variant bootstrap, with one resample shared by all models.
The verdicts were computed once, after all \NGNmodels models had been scored.

\noindent\textbf{Results.}
\Cref{tab:supp-actnorm} lists the predictions: all four are supported, each with a smaller effect than without normalization.
The price of photometric augmentation, \NGNfourEst~[\NGNfourEstLo, \NGNfourEstHi] points, comes mostly from R50$\,\cdot\,$512 (\NGNfourFifty~[\NGNfourFiftyLo, \NGNfourFiftyHi]; R18$\,\cdot\,$512: \NGNfourEighteen~[\NGNfourEighteenLo, \NGNfourEighteenHi]), and the gain of pretraining in recovery mostly from R18$\,\cdot\,$512 (\NGNthreeEighteen~[\NGNthreeEighteenLo, \NGNthreeEighteenHi]; R50$\,\cdot\,$512: \NGNthreeFifty~[\NGNthreeFiftyLo, \NGNthreeFiftyHi]).
Without augmentation, the group-normalized models solve \NGNunaugLightLo--\NGNunaugLightHi\% of the lighting episodes.
Photometric augmentation raises their lighting success by \NGNgainEighteen and \NGNgainFifty points (\NGNgainEighteenFrozen and \NGNgainFiftyFrozen without normalization), and the larger encoder does not multiply this gain (\NGNgainInter~[\NGNgainInterLo, \NGNgainInterHi]).
\Cref{tab:supp-actnorm-rows} compares every model with its blind policy on the seven perturbation families.
The 100k continuations of \cref{sec:supp-longtrain} use the encoders without normalization; the control was not continued.

\begin{table*}[t]
  \caption{\textbf{Predictions for ACT with group normalization} and their verdicts.
  GN1 and GN2 concern lighting success per configuration, GN3 and GN4 the recovery under moved objects pooled over configurations and seeds; the last column gives the same quantity for the ACT models without normalization of the main tables.}
  \label{tab:supp-actnorm}
  \centering
  \footnotesize
  \setlength{\tabcolsep}{4pt}
\begin{tabular}{@{}l>{\raggedright\arraybackslash}p{0.30\textwidth}l>{\raggedright\arraybackslash}p{0.27\textwidth}>{\raggedright\arraybackslash}p{0.20\textwidth}@{}}
\toprule
 & Prediction & Verdict & GroupNorm: estimate [95\% interval] (pp) & No norm.\ (pp) \\
\midrule
GN1 & Without augmentation, GN ACT stays below the floor under lighting (each cell). & supported & R18 $-23.5$ [$-30.1$, $-16.4$]; R50 $-28.9$ [$-35.4$, $-22.3$] & R18 $-34.5$; R50 $-46.4$ \\
GN2 & Pretraining still raises unaugmented lighting success over GN ACT (each cell). & supported & R18 $+31.0$ [$+24.7$, $+36.6$]; R50 $+43.8$ [$+37.8$, $+49.1$] & R18 $+42.0$; R50 $+61.3$ \\
GN3 & Pretraining still raises the recovery under moved objects over GN ACT (pooled). & supported & $+6.9$ [$+0.7$, $+13.1$]; R18 $+9.5$; R50 $+4.3$ & $+12.3$ \\
GN4 & Photometric augmentation still lowers the recovery of GN ACT (pooled). & supported & $-5.0$ [$-9.6$, $-0.7$]; R18 $-2.4$; R50 $-7.5$ & $-11.7$ \\
\bottomrule
\end{tabular}

\end{table*}

\begin{table*}[t]
  \caption{\textbf{ACT with group normalization against its blind policy.} Per model (encoder, augmentation, training seed) and perturbation family: success (\%), its difference from the blind policy of the same seed (points), and the lost / recovered shares (\%; \cref{sec:supp-vision}).}
  \label{tab:supp-actnorm-rows}
  \centering
  \scriptsize
  \setlength{\tabcolsep}{3pt}
\begin{tabular}{@{}lrrrrrrr@{}}
\toprule
Model & Base & Light & Camera & Backgr. & Noise & Added & Moved \\
\midrule
R18 none 1000 & 83 ($+8$) 6/48 & 55 ($-24$) 41/39 & 64 ($-15$) 29/36 & 52 ($-22$) 39/25 & 73 ($+2$) 15/43 & 82 ($+6$) 7/47 & 56 ($+20$) 1/31 \\
R18 none 2000 & 94 ($+15$) 0/71 & 49 ($-23$) 47/39 & 73 ($-3$) 24/61 & 46 ($-21$) 52/42 & 80 ($+2$) 17/68 & 85 ($+5$) 9/59 & 58 ($+20$) 8/37 \\
R18 photo. 1000 & 89 ($+14$) 1/60 & 91 ($+13$) 4/72 & 73 ($-5$) 17/36 & 68 ($-6$) 19/32 & 85 ($+14$) 4/57 & 81 ($+5$) 15/65 & 52 ($+16$) 14/32 \\
R18 photo. 2000 & 92 ($+13$) 2/69 & 82 ($+9$) 5/46 & 67 ($-8$) 28/51 & 51 ($-17$) 40/31 & 85 ($+7$) 8/57 & 78 ($-3$) 14/46 & 47 ($+10$) 27/31 \\
R50 none 1000 & 83 ($+8$) 5/48 & 47 ($-32$) 51/39 & 54 ($-24$) 37/22 & 40 ($-33$) 52/18 & 71 ($0$) 16/40 & 86 ($+11$) 3/53 & 61 ($+24$) 1/39 \\
R50 none 2000 & 83 ($+4$) 8/49 & 46 ($-26$) 46/26 & 65 ($-11$) 28/44 & 40 ($-27$) 55/29 & 71 ($-8$) 21/41 & 83 ($+2$) 9/46 & 62 ($+25$) 7/43 \\
R50 photo. 1000 & 90 ($+15$) 2/67 & 79 ($0$) 17/64 & 60 ($-19$) 37/47 & 55 ($-18$) 40/41 & 87 ($+16$) 8/72 & 90 ($+14$) 6/76 & 54 ($+17$) 10/32 \\
R50 photo. 2000 & 85 ($+6$) 7/54 & 81 ($+8$) 10/57 & 63 ($-13$) 31/46 & 57 ($-11$) 36/42 & 81 ($+3$) 12/52 & 81 ($0$) 10/41 & 55 ($+17$) 12/34 \\
\bottomrule
\end{tabular}

\end{table*}

\section{SmolVLA against its blind floor}
\label{sec:supp-vla}
\noindent\textbf{Models.}
Both arms start from the released pretrained SmolVLA weights (\texttt{lerobot/smolvla\_base}, 0.45B parameters)~\cite{shukor2025smolvla} and are fine-tuned on the LeRobot release of the LIBERO demonstrations~\cite{cadene2024lerobot} by SmolVLA's LIBERO recipe, as LeRobot 0.7.0 implements it.
The vision-language model stays frozen; only the action expert and the state projection are trained (about 100M parameters), without augmentation.
Training runs for 100k AdamW updates at an effective batch of 64 (32 on each of two GPUs), with a learning rate of $10^{-4}$, 1{,}000 warm-up updates and a cosine decay to $2.5\times10^{-6}$ over 30k updates, held constant afterwards.
The policy reads the agent-view and wrist images, padded and resized to $512\times512$, the 8-D proprioceptive state and the task's original LIBERO instruction; it predicts a 50-step chunk of 7-D actions with 10 flow-matching steps and executes the whole chunk before it replans.
The blind arm replaces every camera image with zeros at the entry of LeRobot's processing pipeline, in training and in evaluation; for the same state, instruction and flow-matching noise seed, two different real frames then yield bitwise identical model inputs and action chunks.
Seeds 1000 and 2000 each train one sighted and one blind model.

\noindent\textbf{Evaluation.}
Every model is scored on the 1{,}272 episodes of the main study, with the same initial states and evaluation seeds, \liberoplus at commit 4976dc3, MuJoCo 3.7.0 and the step limit of each LIBERO suite; the cameras render $256{\times}256$ images, the resolution of the training demonstrations and of LeRobot's LIBERO evaluation.
Every episode reads the original instruction of its task, so that the language family, like the base scenes of the other policies, changes nothing the model receives.

\noindent\textbf{Validity.}
On the same two initial states of every task, our evaluation and LeRobot's own LIBERO evaluation give the released LIBERO checkpoint (\texttt{lerobot/smolvla\_libero}) the same success: \NvlaGateOursMean\% on our 168 base episodes (\NvlaGateOursSuites\% on Spatial, Object, Goal and Long) and \NvlaGateStdMean\% on \NvlaGateStdN standard LIBERO episodes (\NvlaGateStdSuites\%).
Both lie below the published \NvlaPaperLibero\% (\NvlaPaperSuites\%)~\cite{shukor2025smolvla}.
Before any model of this experiment was scored, the registered validity gate for the sighted arm, the published average minus 5 points (\NvlaBarOld\%), was therefore replaced by the released checkpoint on these episodes minus 5 points (\NvlaBarNew\%).
Both sighted models pass it, with \NvlaSightedBase\%.

\noindent\textbf{Results.}
\Cref{tab:supp-vla} gives every rate behind the SmolVLA row of Table~\ref{tab:blind} of the main paper, and the two families that the table leaves out: under sensor noise the sighted model solves \NvlaNoiseBelow points fewer episodes than the blind one in both seeds, and with added objects neither interval excludes zero.
The released checkpoint falls as far below the floor under viewpoint changes and sensor noise as the sighted models do.
\Cref{tab:supp-vla-split} gives the lost and recovered shares as in the main paper.
Episode outcomes of SmolVLA vary between runs, since its flow-matching noise is not seeded: rerunning a model on the base episodes changes about as many outcomes as separate its sighted and blind arms.
The lost and recovered shares include this variation; the differences of \cref{tab:supp-vla} average over it.

\noindent\textbf{Predictions.}
Five predictions were frozen before any model of this experiment was trained (\cref{tab:supp-vla-prereg}); the document, its revision of the validity gate and their hashes are part of the release.
VB1, VB2, VB4 and VB5 are supported and VB3 is inconclusive.

\begin{table*}[t]
  \caption{\textbf{SmolVLA against its blind floor.} Success (\%) of SmolVLA fine-tuned by its LIBERO recipe with images (sighted) and with every image zeroed (blind), per training seed, and their difference (pp) with its 95\% interval (stratified variant bootstrap); $^{*}$ and shading: the interval excludes zero, below (red) or above (blue) the floor.
  Released checkpoint: \texttt{lerobot/smolvla\_libero}, scored on the base, viewpoint and sensor-noise episodes.}
  \label{tab:supp-vla}
  \centering
  \small
  \setlength{\tabcolsep}{4pt}
\begin{tabular}{@{}lrrrrlrrrlr@{}}
\toprule
 & & \multicolumn{4}{c}{Seed 1000} & \multicolumn{4}{c}{Seed 2000} & Released \\
\cmidrule(lr){3-6}\cmidrule(lr){7-10}
Family & $n$ & Sighted & Blind & \multicolumn{2}{c}{Sighted$-$blind} & Sighted & Blind & \multicolumn{2}{c}{Sighted$-$blind} & checkpoint \\
\midrule
Base & 168 & $72.0$ & $65.5$ & $+6.5$ & \scriptsize$[-1.8, +14.9]$ & $67.3$ & $67.9$ & $-0.6$ & \scriptsize$[-7.7, +7.1]$ & $71.4$ \\
\addlinespace[2pt]
Lighting & 168 & $55.4$ & $62.5$ & $-7.1$ & \scriptsize$[-15.5, +1.8]$ & $61.3$ & $66.7$ & $-5.4$ & \scriptsize$[-13.7, +3.6]$ & -- \\
Viewpoint & 168 & $38.1$ & $61.9$ & \cellcolor{belowfloor}$-23.8$\rlap{$^{*}$} & \scriptsize$[-33.3, -14.9]$ & $32.7$ & $63.1$ & \cellcolor{belowfloor}$-30.4$\rlap{$^{*}$} & \scriptsize$[-39.3, -20.8]$ & $29.2$ \\
Background & 168 & $48.8$ & $67.9$ & \cellcolor{belowfloor}$-19.0$\rlap{$^{*}$} & \scriptsize$[-28.6, -9.5]$ & $53.0$ & $65.5$ & \cellcolor{belowfloor}$-12.5$\rlap{$^{*}$} & \scriptsize$[-20.8, -4.2]$ & -- \\
Sensor noise & 200 & $27.5$ & $69.5$ & \cellcolor{belowfloor}$-42.0$\rlap{$^{*}$} & \scriptsize$[-50.0, -33.5]$ & $30.0$ & $71.5$ & \cellcolor{belowfloor}$-41.5$\rlap{$^{*}$} & \scriptsize$[-49.0, -33.0]$ & $30.5$ \\
Added objects & 200 & $64.5$ & $66.5$ & $-2.0$ & \scriptsize$[-13.0, +8.5]$ & $56.5$ & $63.0$ & $-6.5$ & \scriptsize$[-18.0, +4.0]$ & -- \\
Moved objects & 200 & $34.0$ & $34.0$ & $0.0$ & \scriptsize$[-9.0, +9.0]$ & $25.5$ & $32.5$ & $-7.0$ & \scriptsize$[-17.0, +3.0]$ & -- \\
\bottomrule
\end{tabular}

  \vspace{1.2em}
  \caption{\textbf{Predictions for SmolVLA and verdicts.}
  Values: blind success (\%) for VB1, its drop (pp) for VB2, the recovered share (\%) for VB4, and sighted minus blind (pp) with its 95\% interval for VB3 and VB5.
  VB1, VB2 and VB4 are supported when both seeds meet the threshold; VB3 is supported when both estimates are at least zero and refuted when both are negative and at least one interval excludes zero; VB5 is supported when both estimates are negative and at least one interval excludes zero.}
  \label{tab:supp-vla-prereg}
  \footnotesize
\begin{tabular}{@{}llrrl@{}}
\toprule
Code & Prediction & Seed 1000 & Seed 2000 & Verdict \\
\midrule
VB1 & The blind model solves at least 50\% of the base episodes & $65.5$ & $67.9$ & supported \\
VB2 & Moved objects lower the blind model by at least 10 points & $31.5$ & $35.4$ & supported \\
VB3 & Under lighting changes the sighted model is not below its floor & $-7.1$ \scriptsize$[-15.5, +1.8]$ & $-5.4$ \scriptsize$[-13.7, +3.6]$ & inconclusive \\
VB4 & Moved objects: the sighted model recovers under 50\% & $16.7$ & $14.8$ & supported \\
VB5 & Under viewpoint changes the sighted model is below its floor & $-23.8$ \scriptsize$[-33.3, -14.9]$ & $-30.4$ \scriptsize$[-39.3, -20.8]$ & supported \\
\bottomrule
\end{tabular}

\end{table*}

\begin{table}[t]
  \caption{\textbf{Lost and recovered episodes of SmolVLA} (\%).
  Lost: share of the episodes the blind model solves that the sighted model fails; recovered: share of the episodes the blind model fails that the sighted model solves.
  Middle: of the episodes lost under each change, the share of base episodes with the same task and initial state that the sighted model solves ($n$: lost episodes with such base episodes).
  Bottom: share of the 168 base episodes whose outcome differs between two runs of one model, or between the sighted and the blind model (seed 1000).}
  \label{tab:supp-vla-split}
  \centering
  \footnotesize
  \setlength{\tabcolsep}{4pt}
\begin{tabular}{@{}lrrrr@{}}
\toprule
 & \multicolumn{2}{c}{Seed 1000} & \multicolumn{2}{c}{Seed 2000} \\
\cmidrule(lr){2-3}\cmidrule(lr){4-5}
 & Lost & Recovered & Lost & Recovered \\
\midrule
Base & $18.2$ & $53.4$ & $24.6$ & $50.0$ \\
Floor-intact (five families) & $47.6$ & $35.9$ & $47.4$ & $34.5$ \\
Moved objects & $32.4$ & $16.7$ & $52.3$ & $14.8$ \\
\midrule
\multicolumn{5}{@{}l}{\emph{Lost, solved in base scenes ($n$)}} \\
Lighting & \multicolumn{2}{c}{$78.5$ (32)} & \multicolumn{2}{c}{$70.4$ (36)} \\
Background & \multicolumn{2}{c}{$70.3$ (51)} & \multicolumn{2}{c}{$72.1$ (40)} \\
Viewpoint & \multicolumn{2}{c}{$70.1$ (53)} & \multicolumn{2}{c}{$78.9$ (60)} \\
\midrule
\multicolumn{5}{@{}l}{\emph{Base episodes, two runs disagree ($n$)}} \\
Blind model, run twice & \multicolumn{2}{c}{$26.2$ (168)} & \multicolumn{2}{c}{--} \\
Sighted model, run twice & \multicolumn{2}{c}{$28.6$ (168)} & \multicolumn{2}{c}{--} \\
Sighted versus blind & \multicolumn{2}{c}{$30.4$ (168)} & \multicolumn{2}{c}{--} \\
\bottomrule
\end{tabular}

\end{table}

\section{Preregistered predictions}
\label{sec:supp-prereg}
The predictions below were frozen, with their decision rules, before any of the corresponding evaluations was scored; the frozen documents behind them and their hashes are part of the release.
Every prediction keeps the code of its frozen document, so that it can be found there; the main paper describes them in words.
The first document's predictions per perturbation family are coded P- followed by the family (BG background, N sensor noise, AD added objects, MV moved objects, RI robot initialization; MAP the pattern across families).
The other prefixes name their topic: G geometric augmentation, F feature invariance, C continuation to 100k updates, K checkpoints, A encoder--head hybrids, S added seeds, X the \cten model, B capacity in ACT and DP (suffix -ACT or -DP), P pretraining, FL flow matching, XL the 19.5M and 43.8M models, NV, BL, BX and DL the blind floors (one prefix per document), H half-strength augmentation, DM the displacement of moved objects, LT longer training of ACT and DP, and GN group normalization in ACT.
Across these documents, \NprAllTotal predictions were registered for the three policy families (the five for SmolVLA are in \cref{sec:supp-vla}): \NprAllSupported are supported, \NprAllRefuted refuted and \NprAllInconclusive inconclusive, and \NprAllNotRun (P-RI1, P-RI2) were not evaluated.
Of the \NprTotal registered for the extended panel, the geometric arms and the features, \NprSupported are supported, \NprRefuted refuted and \NprInconclusive inconclusive; of the nine registered for the hybrids, the added seeds and \cten, three are supported, one refuted and five inconclusive; of the \NexpPrTotal registered for the new families, the pretrained encoders, the blind floors and the half-strength arm, \NexpPrSupported are supported, \NexpPrRefuted refuted and \NexpPrInconclusive inconclusive; and the three registered for object displacement are supported.
Five more concern longer training and checkpoints in MINERVA (C1--C3, K1--K2; four supported, one inconclusive; \cref{tab:supp-prereg}); the five registered for ACT and DP after 100k updates (LT1--LT5; \cref{sec:supp-longtrain}) are supported, and so are the four registered for ACT with group normalization (GN1--GN4; \cref{sec:supp-actnorm}).
A sign prediction is supported when both seeds have the predicted sign and at least one interval excludes zero, and refuted when both seeds have the opposite sign and at least one interval excludes zero.
A null prediction ($|\Delta|\le5$) is supported when both point estimates lie within $\pm5$ and refuted when both exceed it in the same direction with at least one interval excluding zero.
Threshold, level and ratio predictions follow the rules in the frozen document; every other outcome is inconclusive.
A conjunction is refuted when any part is refuted and supported when every part is.
As registered, the extended-panel predictions are judged on seeds 1000 and 2000; seeds 3000 to 5000 (unaugmented and photometric arms) are reported in the main paper but do not enter these verdicts.
A second document, frozen before the corresponding models were trained, registered predictions for the hybrids (A1--A3), for seeds 4000 and 5000 (S1--S4) and for \cten (X1, X2).
The hybrid predictions are judged on seeds 1000--3000, so that a sign prediction requires all three seeds.
S1, S2 and X1 are sign predictions on the two new seeds or the two \cten seeds; S3 and S4 are judged on a $t$ interval over the five seed estimates, supported when it excludes zero in the predicted direction and refuted when it excludes zero in the other; X2 is a level prediction for each unaugmented \cten model.
\Cref{tab:supp-prereg} lists every prediction with its verdict and the values behind it, computed from the per-episode outcomes.

Two predictions needed an interpretation that the frozen text does not fix.
We fixed both after some extended-panel results were visible and before computing the two verdicts.
For P-MAP3, the ``main effect of capacity'' is the unaugmented \chalf$\to$\cfive change, as in the capacity columns of \cref{fig:supp-exchange} and in the registered items P-BG4, P-AD1 and P-MV3; averaging over augmentation arms would fold the capacity$\times$photometric interaction into the main effect, and under that reading lighting ranks second and the prediction fails as well.
For F2, the photometric half (``does not raise the index'') is an upper bound at zero; the default refutation margin of 5 points is defined for success rates and does not apply to the dimensionless index, so this half is refuted only when both seeds are positive and one paired interval excludes zero, and supported when both point estimates are at most zero.

\begin{table*}[t]
  \caption{\textbf{Preregistered predictions and verdicts.}
  Values are paired changes in percentage points, seed 1000 then seed 2000 (4000 then 5000 for S1 and S2), unless stated otherwise; invariance indices (F1, F2) are dimensionless.
  K1 and K2 use seed 2000 only.
  P-RI1 and P-RI2 were not evaluated (see \cref{sec:supp-robot-init}).}
  \label{tab:supp-prereg}
  \centering
  \scriptsize
  \setlength{\tabcolsep}{3pt}
\begin{tabular}{@{}lp{0.43\textwidth}lp{0.36\textwidth}@{}}
\toprule
ID & Prediction & Verdict & Values (per seed; $^{*}$: interval excludes zero) \\
\midrule
\multicolumn{4}{@{}l}{\emph{Extended panel (20k models)}} \\
P-BG1 & Background success is at most 20\% for every model. & refuted & 11 of 30 models above 20\%, up to 45.2\% \\
P-BG2 & At \cone and \cfive, the photometric gain on background is at most a third of its gain on lighting (seed means; refuted above one half). & refuted & 0.54 at \cone, 0.58 at \cfive \\
P-BG3 & Geometric augmentation leaves background success unchanged at \cone ($|\Delta|\le5$). & inconclusive & $-3.0$, $-6.0^{*}$ \\
P-BG4 & Capacity alone does not buy background robustness: unaugmented \chalf$\to$\cfive, $|\Delta|\le5$. & inconclusive & $+2.4$, $+7.7^{*}$ \\
P-N1 & Photometric augmentation raises sensor-noise success at every capacity ($\Delta>0$). & inconclusive & \chalf: $+3.0$, $+4.5$; \cone: $+15.0^{*}$, $+13.0^{*}$; \cfive: $+5.5$, $-5.5$ \\
P-N2 & Geometric augmentation leaves sensor-noise success unchanged at \cone ($|\Delta|\le5$). & refuted & $+8.5^{*}$, $+18.5^{*}$ \\
P-N3 & The photometric noise gain is larger at \cfive than at \chalf (interaction $>0$). & inconclusive & $+2.5$, $-10.0^{*}$ \\
P-AD1 & Capacity raises added-object success: unaugmented \cone$\to$\cfive, $\Delta\ge+10$. & inconclusive & $+5.5$, $+5.0$ \\
P-AD2 & Neither augmentation changes added-object success at \cone ($|\Delta|\le5$). & refuted & photo.\ $+7.0$, $-1.5$; geo.\ $+11.0^{*}$, $+10.5^{*}$ \\
P-MV1 & Geometric augmentation does not raise moved-object success at \cone ($\Delta\le+2$; refuted if both seeds reach $+5$ and one interval excludes zero). & inconclusive & $+0.5$, $+4.0$ \\
P-MV2 & Photometric augmentation leaves moved-object success unchanged at \cone ($|\Delta|\le5$). & inconclusive & $0.0$, $+6.0$ \\
P-MV3 & Capacity raises moved-object success: unaugmented \chalf$\to$\cfive, $\Delta>0$. & supported & $+12.0^{*}$, $+21.0^{*}$ \\
P-MAP1 & Photometric gains rank lighting $>$ sensor noise $>$ background and are near zero on both layout families. & refuted & \chalf: light 15.2, noise 3.8, backgr.\ 12.2; \cone: light 30.7, noise 14.0, backgr.\ 16.7; \cfive: light 41.7, noise 0.0, backgr.\ 24.1 \\
P-MAP2 & Among the seven families, geometric augmentation helps only the camera viewpoint. & refuted & positive on sensor noise, added objects \\
P-MAP3 & The main effect of capacity (unaugmented \chalf$\to$\cfive) is largest on added objects and camera viewpoint, smallest on lighting and background. & refuted & camera 18.75, moved 16.50, added 16.25, noise 13.00, light 7.74, backgr. 5.06 \\
\addlinespace[2pt]
\multicolumn{4}{@{}l}{\emph{Geometric augmentation across capacities}} \\
G1 & The geometric viewpoint gain is larger at \cfive than at \chalf (interaction $>0$). & inconclusive & $-5.4$, $+15.5^{*}$ \\
G2 & With both augmentations, \cfive reaches at least 50\% lighting success and does not fall below the unaugmented \cfive model on viewpoint (point estimates, both seeds). & refuted & light 66.7\%, viewpoint $+4.2$; light 57.7\%, viewpoint $-4.8$ \\
G3 & Geometric augmentation leaves lighting unchanged at \chalf and \cfive ($|\Delta|\le5$). & supported & \chalf: $-4.8^{*}$, $-1.8$; \cfive: $+4.2$, $-1.2$ \\
\addlinespace[2pt]
\multicolumn{4}{@{}l}{\emph{Feature invariance (no training)}} \\
F1 & Under photometric augmentation the lighting invariance index rises with capacity (seed means); without augmentation its range is at most a third of the augmented \chalf$\to$\cfive difference. & refuted & photo.\ -0.076/-0.057/-0.108; none range 0.136 \\
F2 & At \cone, geometric augmentation raises the viewpoint invariance index and photometric augmentation does not. & inconclusive & geo.\ +0.009, +0.019; photo.\ $-$0.021$^{*}$, +0.036$^{*}$ \\
F3 & Across models, the lighting invariance index correlates with lighting success (Spearman $\rho>0.5$). & supported & $\rho=0.76$ over 30 models \\
\addlinespace[2pt]
\bottomrule
\end{tabular}

\end{table*}

\begin{table*}[t]
  \ContinuedFloat
  \caption{\textbf{Preregistered predictions and verdicts (continued).}
  Training-length, checkpoint, seed, capacity and robot-initialization predictions;
  notation and decision rules are as in the preceding part of this table.}
  \centering
  \scriptsize
  \setlength{\tabcolsep}{3pt}
\begin{tabular}{@{}lp{0.43\textwidth}lp{0.36\textwidth}@{}}
\toprule
ID & Prediction & Verdict & Values (per seed; $^{*}$: interval excludes zero) \\
\midrule
\multicolumn{4}{@{}l}{\emph{Full-length training (100k updates)}} \\
C1 & The lighting interaction \chalf$\to$\cfive stays positive with intervals excluding zero in both seeds and at least half its 20k value. & supported & $+38.7^{*}$, $+33.3^{*}$ \\
C2 & Unaugmented lighting success stays below 20\% at every capacity. & supported & 3.6--10.1\% \\
C3 & The photometric viewpoint cost at \cone stays negative in both seeds. & supported & $-13.1^{*}$, $-3.0$ \\
\addlinespace[2pt]
\multicolumn{4}{@{}l}{\emph{Checkpoint sensitivity (17.5k \vs 20k, seed 2000)}} \\
K1 & On viewpoint, adjacent checkpoints differ by at least half the mean seed-to-seed difference. & inconclusive & mean $|\Delta|$ 2.1, threshold 2.9 (one seed) \\
K2 & On lighting, the photometric gain changes by less than a quarter of itself. & supported & $+2.4$, $+2.4$ (one seed) \\
\addlinespace[2pt]
\multicolumn{4}{@{}l}{\emph{Seeds four and five, and an \cten configuration (registered before training; five-seed values are means with seed-level $t$ intervals)}} \\
S1 & The lighting interaction \chalf$\to$\cfive is positive in seeds 4000 and 5000. & supported & $+28.6^{*}$, $+42.3^{*}$; five seeds $+28.7$ $[16.8,40.6]$ \\
S2 & The background interaction \chalf$\to$\cfive is positive in seeds 4000 and 5000. & inconclusive & $+11.3^{*}$, $-1.8$; five seeds $+11.4$ $[-1.4,24.3]$ \\
S3 & Over five seeds, the lighting interaction \chalf$\to$\cone is positive (seed-level $t$ interval). & inconclusive & five seeds $+9.5$ $[-4.5,23.5]$ \\
S4 & Over five seeds, photometric augmentation lowers viewpoint success at \cone (seed-level $t$ interval). & inconclusive & five seeds $-5.4$ $[-14.3,3.6]$ \\
X1 & The lighting interaction \cfive$\to$\cten is positive (seeds 1000, 2000). & inconclusive & $+7.7$, $+4.8$ \\
X2 & Both unaugmented \cten models stay below 20\% lighting success. & supported & 11.9\%, 8.3\% \\
\addlinespace[2pt]
\multicolumn{4}{@{}l}{\emph{Encoder and head capacity (registered before training; seeds 1000--3000)}} \\
A1 & Head capacity raises the photometric lighting gain: $\Delta_H=g(\text{small encoder, large head})-g(\chalf)>0$. & inconclusive & $+28.0^{*}$, $-0.6$, $+2.4$ \\
A2 & Encoder capacity alone contributes less: $\Delta_E=g(\text{large encoder, small head})-g(\chalf)\le\Delta_H/2$ (seed means; refuted if $\Delta_E\ge\Delta_H$). & refuted & means $\Delta_E=18.1$, $\Delta_H=9.9$; $\Delta_E$: $+24.4^{*}$, $+13.1^{*}$, $+16.7^{*}$ \\
A3 & On background textures, head capacity raises the photometric gain ($\Delta_H>0$). & supported & $+4.2$, $+12.5^{*}$, $+16.7^{*}$ \\
\addlinespace[2pt]
\multicolumn{4}{@{}l}{\emph{Robot initialization with the native pose applied explicitly (if run)}} \\
P-RI1 & Every model loses at least 10 points relative to its own base-scene success. & not run &  \\
P-RI2 & Neither augmentation changes robot-initialization success at \cone ($|\Delta|\le5$). & not run &  \\
\bottomrule
\end{tabular}

\end{table*}

\noindent\textbf{Further predictions.}
Four further documents were frozen before the corresponding models were trained: predictions for ACT, DP, the pretrained encoders, the flow objective and the larger MINERVA models (B1--B4, P1--P2, FL1--FL2, XL1--XL2), for the blind floors and the half-strength photometric arm (NV1--NV5, H1--H3), for the \cone blind policy and the blind floor on the extended panel (BL1--BL4, BX1--BX3), and for the blind floor of DP's large U-Net (DL1--DL6).
They use the sign rule above on seeds 1000 and 2000; level predictions (B3, FL2, XL2, NV1) are refuted as soon as one scored model fails them and supported when all pass; predictions over several cells or encoders (NV2, BL1, BL2, BX1--BX3, P1, P2) are supported when every cell is, refuted when any is, and inconclusive otherwise; B2 compares the seed means of the encoder and head interactions; BL4 is judged on the summed base-scene successes of the two \cone blind seeds; DL1 is a null prediction with a margin of 10 points.
\Cref{tab:supp-prereg-expansion} lists them with their verdicts.
Beyond \cfive the MINERVA multiplier does not grow consistently: from \cfive to 43.8M the capacity$\times$photometric lighting interaction is \NXLoneA~[\NXLoneALo, \NXLoneAHi] and \NXLoneB~[\NXLoneBLo, \NXLoneBHi] (XL1 inconclusive).
As registered, B1 is judged on seeds 1000 and 2000 only; seed 3000, trained for the smallest and the largest ACT and DP configurations, is reported apart (\cref{tab:supp-scale}): the interaction is \NBoneActC~[\NBoneActCLo, \NBoneActCHi] in ACT, the second of three seeds with an interval below zero, and \NBoneDpC~[\NBoneDpCLo, \NBoneDpCHi] in DP.

\noindent\textbf{Object displacement.}
A further document registered DM1--DM3 after the moved-object outcomes were known but before any displacement was computed: across the 100 moved-object variants, the success of the 14 blind models (DM1) and the share of their failures that the 22 pairs of unaugmented sighted models and floors recover (DM2) fall with the largest planar displacement of an object named in the task's goal, and recovery also falls with that displacement divided by the largest distance of the object from its mean position over the task's 50 initial states (DM3).
Displacements were extracted for all 100 variants by loading each saved state without simulating.
Rank correlations with stratified variant-bootstrap intervals are \NdmRhoOne [\NdmLoOne, \NdmHiOne], \NdmRhoTwo [\NdmLoTwo, \NdmHiTwo] and \NdmRhoThree [\NdmLoThree, \NdmHiThree]: all three are supported.
Per family, the recovery coefficient is \NdmFamMinerva (MINERVA), \NdmFamAct (ACT) and \NdmFamDp (DP).
Within base tasks (not registered), ranking displacement and outcome among the variants of each of the \NdmWithinBlindTasks tasks with two or more moved-object variants (of \NdmTasks), the coefficient is \NdmWithinBlind~[\NdmWithinBlindLo, \NdmWithinBlindHi] for blind success and \NdmWithinRec~[\NdmWithinRecLo, \NdmWithinRecHi] for recovery, with intervals that resample tasks within suites: the same sign as across tasks and both intervals below zero, though weaker.

\begin{table*}[t]
  \caption{\textbf{Further preregistered predictions and their verdicts}, judged on training seeds 1000 and 2000 with the paired variant bootstrap of the main paper.
  Large and small refer to the encoder$\times$head cells of ACT and DP; ``cells'' summarizes predictions over several configurations by the range of their per-seed estimates.}
  \label{tab:supp-prereg-expansion}
  \centering
  \scriptsize
  \setlength{\tabcolsep}{3pt}
\begin{tabular}{@{}lp{0.47\textwidth}lp{0.30\textwidth}@{}}
\toprule
ID & Prediction & Verdict & Values (seed 1000 / 2000; $^{*}$: interval excludes 0) \\
\midrule
B1-ACT & Capacity multiplies the photometric lighting gain (large vs.\ small encoder and head) (ACT) & refuted & $-4.8$ / $-32.1^{*}$ \\
B2-ACT & The encoder matters at least as much as the head ($\Delta_E \geq \Delta_H$, $\Delta_E > 0$) (ACT) & supported & $\Delta_E$ $+6.5$ / $+1.8$; $\Delta_H$ $-13.7^{*}$ / $-27.4^{*}$ \\
B3-ACT & Unaugmented lighting success below 20\% in all eight models (ACT) & refuted & 11.3--44.6\% (8/8 scored) \\
B4-ACT & Photometric augmentation also buys background robustness (large cell) (ACT) & supported & $+30.4^{*}$ / $+25.0^{*}$ \\
P1-ACT & Pretraining raises unaugmented lighting success (ACT) & supported & 2 cells, $+37.5$ to $+64.9$ (4/4 excl.\ 0) \\
P2-ACT & Pretraining and photometric augmentation partly substitute (ACT) & supported & 2 cells, $-50.0$ to $-29.8$ (4/4 excl.\ 0) \\
B1-DP & Capacity multiplies the photometric lighting gain (large vs.\ small encoder and head) (DP) & inconclusive & $+10.7$ / $-0.6$ \\
B2-DP & The encoder matters at least as much as the head ($\Delta_E \geq \Delta_H$, $\Delta_E > 0$) (DP) & inconclusive & $\Delta_E$ $+4.2$ / $+7.7$; $\Delta_H$ $+13.1^{*}$ / $+3.0$ \\
B3-DP & Unaugmented lighting success below 20\% in all eight models (DP) & refuted & 8.9--25.0\% (8/8 scored) \\
B4-DP & Photometric augmentation also buys background robustness (large cell) (DP) & supported & $+10.7^{*}$ / $+13.1^{*}$ \\
P1-DP & Pretraining raises unaugmented lighting success (DP) & supported & 2 cells, $+28.0$ to $+42.3$ (4/4 excl.\ 0) \\
P2-DP & Pretraining and photometric augmentation partly substitute (DP) & supported & 2 cells, $-19.0$ to $-7.1$ (2/4 excl.\ 0) \\
FL1 & Multiplier from 0.54M to 4.89M under a flow objective & supported & $+35.1^{*}$ / $+18.5^{*}$ \\
FL2 & Unaugmented flow models below 20\% lighting success & supported & 3.0--6.5\% (4/4 scored) \\
XL1 & Multiplier continues from 4.89M to 43.8M & inconclusive & $-1.8$ / $+13.7^{*}$ \\
XL2 & Unaugmented 19.5M and 43.8M models below 20\% lighting success & refuted & 12.5--32.7\% (4/4 scored) \\
NV1 & Blind floors at least 20\% on base scenes & supported & 32.1--82.1\% (10/10 scored) \\
NV2 & Unaugmented sighted policies below their floor under lighting (four cells) & supported & 4 cells, $-64.9$ to $-7.7$ (7/8 excl.\ 0) \\
NV3a & Unaugmented 0.54M below its floor under viewpoint changes & supported & $-49.4^{*}$ / $-39.3^{*}$ \\
NV3b & Unaugmented 4.89M above its floor under viewpoint changes & refuted & $-45.8^{*}$ / $-35.7^{*}$ \\
NV4 & Unaugmented ACT R18$\,\cdot\,$512 above its floor under lighting & refuted & $-41.1^{*}$ / $-28.0^{*}$ \\
NV5 & Photometric 0.54M above its floor under lighting & refuted & $-42.3^{*}$ / $-43.5^{*}$ \\
H1 & Multiplier at half photometric strength & supported & $+27.4^{*}$ / $+29.8^{*}$ \\
H2 & Full strength beats half strength at 0.54M (lighting) & inconclusive & $-6.0^{*}$ / $+14.3^{*}$ \\
H3 & Full strength beats half strength at 4.89M (lighting) & inconclusive & $0.0$ / $+4.2$ \\
BL1 & All four 0.99M arms below the floor under lighting & supported & 4 cells, $-59.5$ to $-22.6$ (8/8 excl.\ 0) \\
BL2 & All four 0.99M arms below the floor under viewpoint changes & supported & 4 cells, $-50.6$ to $-24.4$ (8/8 excl.\ 0) \\
BL3 & Unaugmented 0.99M above its floor on base scenes & supported & $+23.8^{*}$ / $+23.2^{*}$ \\
BL4 & The 0.99M floor lies between the 0.54M and 4.89M floors (base scenes) & refuted & 213 of 336 \\
BX1 & Unaugmented below the floor under background changes (five cells) & supported & 5 cells, $-75.6$ to $-23.8$ (10/10 excl.\ 0) \\
BX2 & Unaugmented below the floor under sensor noise (five cells) & refuted & 5 cells, $-23.0$ to $+11.5$ (8/10 excl.\ 0) \\
BX3 & Unaugmented above the floor under moved objects (five cells) & supported & 5 cells, $+10.0$ to $+23.0$ (9/10 excl.\ 0) \\
DL1 & The large-U-Net floor is within 10 points of the small-U-Net floor on base scenes & supported & $0.0$ / $+0.6$ \\
DL2 & Unaugmented scratch large-U-Net DP below its floor under lighting (two cells) & supported & 2 cells, $-27.4$ to $-10.7$ (4/4 excl.\ 0) \\
DL3 & Unaugmented pretrained DP above its floor under lighting (two cells) & supported & 2 cells, $+8.9$ to $+29.8$ (3/4 excl.\ 0) \\
DL4 & Unaugmented pretrained DP above its floor under viewpoint changes (two cells) & supported & 2 cells, $+10.7$ to $+20.2$ (4/4 excl.\ 0) \\
DL5 & Unaugmented scratch large-U-Net DP below its floor under viewpoint changes (two cells) & supported & 2 cells, $-20.8$ to $-2.4$ (3/4 excl.\ 0) \\
DL6 & Unaugmented scratch large-U-Net DP above its floor under moved objects (two cells) & supported & 2 cells, $+6.5$ to $+22.5$ (2/4 excl.\ 0) \\
\bottomrule
\end{tabular}

\end{table*}

\begin{table*}[t]
  \caption{\textbf{Success rates (\%) of every 20k-update model of the MINERVA factorial}, per training seed; 168 episodes per family, except 200 for sensor noise and added and moved objects.}
  \label{tab:supp-rates}
  \centering
  \footnotesize
  \setlength{\tabcolsep}{4pt}
\begin{tabular}{@{}llrrrrrrrr@{}}
\toprule
Params & Aug. & Seed & Base & Light & Camera & Backgr. & Noise & Added & Moved \\
\midrule
0.54M & none & 1000 & 79.2 & 8.9 & 14.3 & 4.8 & 59.5 & 53.5 & 46.0 \\
0.54M & none & 2000 & 78.6 & 5.4 & 23.2 & 3.6 & 48.5 & 52.5 & 33.0 \\
0.54M & none & 3000 & 78.6 & 3.6 & 22.6 & 7.1 & 46.0 & 62.0 & 43.0 \\
0.54M & none & 4000 & 76.8 & 6.0 & 19.6 & 8.9 & 47.0 & 54.5 & 39.5 \\
0.54M & none & 5000 & 78.0 & 1.2 & 16.7 & 3.6 & 52.5 & 55.0 & 33.0 \\
\addlinespace[1pt]
0.54M & photometric & 1000 & 81.0 & 21.4 & 10.1 & 17.3 & 62.5 & 48.0 & 41.5 \\
0.54M & photometric & 2000 & 68.5 & 23.2 & 14.9 & 15.5 & 53.0 & 47.0 & 35.5 \\
0.54M & photometric & 3000 & 69.0 & 29.2 & 11.3 & 14.3 & 43.5 & 52.5 & 45.5 \\
0.54M & photometric & 4000 & 79.8 & 34.5 & 16.1 & 20.2 & 55.0 & 38.0 & 29.5 \\
0.54M & photometric & 5000 & 74.4 & 16.1 & 17.9 & 25.6 & 60.0 & 44.5 & 34.5 \\
\addlinespace[1pt]
0.54M & geometric & 1000 & 85.7 & 4.2 & 28.6 & 3.6 & 66.0 & 66.5 & 50.5 \\
0.54M & geometric & 2000 & 70.2 & 3.6 & 17.9 & 1.8 & 45.0 & 56.5 & 34.5 \\
\addlinespace[1pt]
0.54M & photo.\,+\,geo. & 1000 & 71.4 & 33.3 & 29.8 & 25.6 & 53.0 & 60.0 & 34.5 \\
0.54M & photo.\,+\,geo. & 2000 & 76.8 & 29.2 & 13.1 & 14.9 & 66.5 & 58.0 & 40.0 \\
\addlinespace[1pt]
0.99M & none & 1000 & 88.1 & 2.4 & 32.7 & 4.8 & 57.0 & 66.5 & 50.0 \\
0.99M & none & 2000 & 85.7 & 7.7 & 28.6 & 13.1 & 48.5 & 61.5 & 43.5 \\
0.99M & none & 3000 & 84.5 & 3.0 & 22.6 & 3.6 & 64.0 & 68.0 & 53.5 \\
0.99M & none & 4000 & 86.9 & 4.8 & 21.4 & 6.5 & 64.0 & 69.5 & 46.0 \\
0.99M & none & 5000 & 84.5 & 7.7 & 24.4 & 4.2 & 51.5 & 66.0 & 47.5 \\
\addlinespace[1pt]
0.99M & photometric & 1000 & 87.5 & 32.7 & 16.1 & 22.0 & 72.0 & 73.5 & 50.0 \\
0.99M & photometric & 2000 & 78.6 & 38.7 & 26.8 & 29.2 & 61.5 & 60.0 & 49.5 \\
0.99M & photometric & 3000 & 86.3 & 25.0 & 14.3 & 21.4 & 69.5 & 58.0 & 40.0 \\
0.99M & photometric & 4000 & 83.9 & 32.1 & 22.0 & 20.2 & 71.5 & 66.5 & 38.5 \\
0.99M & photometric & 5000 & 76.2 & 44.0 & 23.8 & 28.6 & 52.5 & 59.0 & 41.0 \\
\addlinespace[1pt]
0.99M & geometric & 1000 & 91.7 & 3.6 & 42.3 & 1.8 & 65.5 & 77.5 & 50.5 \\
0.99M & geometric & 2000 & 88.7 & 9.5 & 32.7 & 7.1 & 67.0 & 72.0 & 47.5 \\
\addlinespace[1pt]
0.99M & photo.\,+\,geo. & 1000 & 86.3 & 38.1 & 31.0 & 22.0 & 70.0 & 74.0 & 55.5 \\
0.99M & photo.\,+\,geo. & 2000 & 80.4 & 32.1 & 35.1 & 22.6 & 69.5 & 67.0 & 45.5 \\
\addlinespace[1pt]
4.89M & none & 1000 & 88.7 & 14.9 & 34.5 & 7.1 & 60.5 & 72.0 & 58.0 \\
4.89M & none & 2000 & 91.7 & 14.9 & 40.5 & 11.3 & 73.5 & 66.5 & 54.0 \\
4.89M & none & 3000 & 91.7 & 11.3 & 36.9 & 8.9 & 58.5 & 78.5 & 55.0 \\
4.89M & none & 4000 & 89.3 & 4.2 & 27.4 & 11.3 & 53.5 & 74.0 & 50.5 \\
4.89M & none & 5000 & 92.3 & 8.3 & 31.5 & 13.1 & 57.0 & 79.0 & 56.0 \\
\addlinespace[1pt]
4.89M & photometric & 1000 & 87.5 & 60.7 & 28.0 & 38.7 & 66.0 & 80.5 & 56.0 \\
4.89M & photometric & 2000 & 86.9 & 52.4 & 31.0 & 28.0 & 68.0 & 74.0 & 51.0 \\
4.89M & photometric & 3000 & 95.8 & 56.5 & 34.5 & 39.9 & 72.0 & 79.5 & 48.0 \\
4.89M & photometric & 4000 & 93.5 & 61.3 & 19.6 & 33.9 & 72.5 & 75.5 & 53.5 \\
4.89M & photometric & 5000 & 97.0 & 65.5 & 33.9 & 33.3 & 72.0 & 72.5 & 57.5 \\
\addlinespace[1pt]
4.89M & geometric & 1000 & 88.1 & 19.0 & 43.5 & 13.1 & 58.0 & 77.0 & 59.5 \\
4.89M & geometric & 2000 & 95.2 & 13.7 & 50.6 & 11.9 & 69.0 & 74.5 & 56.0 \\
\addlinespace[1pt]
4.89M & photo.\,+\,geo. & 1000 & 90.5 & 66.7 & 38.7 & 45.2 & 75.5 & 72.0 & 53.5 \\
4.89M & photo.\,+\,geo. & 2000 & 90.5 & 57.7 & 35.7 & 38.1 & 68.0 & 79.5 & 53.5 \\
\addlinespace[1pt]
11.0M & none & 1000 & 87.5 & 11.9 & 43.5 & 14.3 & 73.5 & 81.0 & 59.5 \\
11.0M & none & 2000 & 96.4 & 8.3 & 39.3 & 10.7 & 70.0 & 82.5 & 59.0 \\
\addlinespace[1pt]
11.0M & photometric & 1000 & 83.3 & 65.5 & 33.9 & 41.7 & 67.0 & 70.5 & 60.5 \\
11.0M & photometric & 2000 & 85.7 & 50.6 & 35.7 & 36.9 & 68.0 & 74.0 & 50.0 \\
\bottomrule
\end{tabular}

\end{table*}

\begin{table*}[t]
  \caption{\textbf{Success rates (\%) of every ACT model}, per training seed; 168 episodes per family, except 200 for sensor noise and added and moved objects.}
  \label{tab:supp-rates-act}
  \centering
  \scriptsize
  \setlength{\tabcolsep}{4pt}
  \begin{tabular}{@{}llrrrrrrrr@{}}
\toprule
Configuration & Aug. & Seed & Base & Light & Camera & Backgr. & Noise & Added & Moved \\
\midrule
\multicolumn{10}{@{}l}{\textit{Trained from scratch}} \\
R18\,$\cdot$\,128 & none & 1000 & 89.9 & 17.9 & 56.0 & 21.4 & 63.5 & 81.0 & 56.0 \\
 &  & 2000 & 84.5 & 11.3 & 48.2 & 17.3 & 64.5 & 68.0 & 55.5 \\
 &  & 3000 & 93.5 & 17.3 & 54.8 & 21.4 & 63.0 & 74.0 & 59.5 \\
 & photo. & 1000 & 93.5 & 73.8 & 63.1 & 59.5 & 81.5 & 82.5 & 53.5 \\
 &  & 2000 & 89.3 & 76.8 & 47.0 & 38.7 & 81.5 & 63.0 & 36.0 \\
 &  & 3000 & 87.5 & 82.1 & 54.2 & 58.9 & 75.0 & 75.0 & 49.0 \\
R50\,$\cdot$\,128 & none & 1000 & 94.0 & 16.1 & 35.7 & 12.5 & 51.5 & 54.5 & 57.0 \\
 &  & 2000 & 88.1 & 17.9 & 44.0 & 14.9 & 50.5 & 69.5 & 56.5 \\
 & photo. & 1000 & 84.5 & 78.6 & 35.1 & 62.5 & 76.5 & 71.5 & 50.5 \\
 &  & 2000 & 85.7 & 85.1 & 57.1 & 69.0 & 75.5 & 71.5 & 36.5 \\
R18\,$\cdot$\,512 & none & 1000 & 83.9 & 37.5 & 60.7 & 36.3 & 77.5 & 85.5 & 52.0 \\
 &  & 2000 & 84.5 & 44.6 & 68.5 & 44.6 & 74.5 & 86.5 & 53.0 \\
 & photo. & 1000 & 85.7 & 79.8 & 76.8 & 75.6 & 85.0 & 88.0 & 48.5 \\
 &  & 2000 & 79.2 & 82.7 & 77.4 & 71.4 & 81.5 & 75.5 & 38.5 \\
R50\,$\cdot$\,512 & none & 1000 & 86.3 & 27.4 & 53.0 & 31.5 & 65.0 & 81.5 & 58.0 \\
 &  & 2000 & 81.5 & 31.0 & 50.6 & 36.9 & 63.5 & 75.5 & 44.5 \\
 &  & 3000 & 81.5 & 36.9 & 60.7 & 31.5 & 65.5 & 77.5 & 53.5 \\
 & photo. & 1000 & 80.4 & 78.6 & 59.5 & 61.9 & 79.5 & 88.0 & 44.5 \\
 &  & 2000 & 75.0 & 64.3 & 55.4 & 61.9 & 71.5 & 73.0 & 36.0 \\
 &  & 3000 & 91.7 & 85.7 & 54.2 & 67.3 & 85.5 & 85.5 & 51.5 \\
\midrule
\multicolumn{10}{@{}l}{\textit{ImageNet-pretrained encoder}} \\
R18\,$\cdot$\,512 & none & 1000 & 93.5 & 83.9 & 72.0 & 59.5 & 72.5 & 84.0 & 62.5 \\
 &  & 2000 & 94.6 & 82.1 & 68.5 & 54.2 & 72.0 & 80.0 & 56.5 \\
 & photo. & 1000 & 92.3 & 87.5 & 67.9 & 76.8 & 75.5 & 81.5 & 64.0 \\
 &  & 2000 & 92.3 & 89.9 & 63.7 & 76.2 & 80.5 & 81.5 & 59.5 \\
R50\,$\cdot$\,512 & none & 1000 & 91.1 & 92.3 & 72.0 & 73.8 & 80.0 & 85.5 & 62.0 \\
 &  & 2000 & 91.1 & 88.7 & 76.2 & 78.6 & 67.5 & 87.0 & 63.0 \\
 & photo. & 1000 & 92.3 & 93.5 & 74.4 & 80.4 & 81.0 & 87.0 & 61.5 \\
 &  & 2000 & 90.5 & 92.3 & 66.7 & 86.3 & 77.5 & 85.5 & 59.0 \\
\midrule
\multicolumn{10}{@{}l}{\textit{Blind (images zeroed)}} \\
R18\,$\cdot$\,128 & blind & 1000 & 72.0 & 66.7 & 69.0 & 64.9 & 75.0 & 77.0 & 39.0 \\
 &  & 2000 & 70.8 & 76.2 & 72.6 & 66.7 & 75.0 & 78.0 & 34.0 \\
R18\,$\cdot$\,512 & blind & 1000 & 75.0 & 78.6 & 78.6 & 73.8 & 71.0 & 75.5 & 36.5 \\
 &  & 2000 & 79.2 & 72.6 & 75.6 & 67.3 & 78.0 & 80.5 & 37.5 \\
\bottomrule
\end{tabular}

\end{table*}

\begin{table*}[t]
  \caption{\textbf{Success rates (\%) of every DP model}, per training seed; 168 episodes per family, except 200 for sensor noise and added and moved objects.}
  \label{tab:supp-rates-dp}
  \centering
  \scriptsize
  \setlength{\tabcolsep}{4pt}
  \begin{tabular}{@{}llrrrrrrrr@{}}
\toprule
Configuration & Aug. & Seed & Base & Light & Camera & Backgr. & Noise & Added & Moved \\
\midrule
\multicolumn{10}{@{}l}{\textit{Trained from scratch}} \\
R18\,$\cdot$\,S & none & 1000 & 66.1 & 25.0 & 20.8 & 16.1 & 48.5 & 55.5 & 37.0 \\
 &  & 2000 & 59.5 & 14.3 & 19.6 & 11.3 & 46.5 & 48.5 & 34.0 \\
 &  & 3000 & 44.0 & 13.1 & 15.5 & 16.7 & 35.0 & 38.0 & 24.5 \\
 & photo. & 1000 & 57.1 & 42.9 & 28.6 & 33.3 & 51.0 & 57.5 & 33.0 \\
 &  & 2000 & 53.6 & 35.1 & 16.7 & 26.8 & 45.5 & 43.0 & 24.5 \\
 &  & 3000 & 41.7 & 39.3 & 15.5 & 29.8 & 42.5 & 39.0 & 20.0 \\
R50\,$\cdot$\,S & none & 1000 & 50.6 & 22.0 & 26.2 & 23.8 & 42.5 & 54.0 & 27.0 \\
 &  & 2000 & 55.4 & 13.7 & 17.9 & 19.6 & 41.5 & 49.0 & 32.0 \\
 & photo. & 1000 & 45.8 & 44.0 & 26.8 & 32.1 & 37.5 & 50.0 & 27.0 \\
 &  & 2000 & 56.5 & 42.3 & 23.8 & 38.1 & 47.5 & 53.0 & 25.0 \\
R18\,$\cdot$\,L & none & 1000 & 47.6 & 8.9 & 14.3 & 12.5 & 33.0 & 45.0 & 31.0 \\
 &  & 2000 & 62.5 & 14.3 & 22.6 & 15.5 & 47.0 & 55.5 & 36.0 \\
 & photo. & 1000 & 45.8 & 39.9 & 25.6 & 25.0 & 38.5 & 48.5 & 31.5 \\
 &  & 2000 & 53.6 & 38.1 & 25.0 & 25.0 & 52.0 & 59.0 & 29.0 \\
R50\,$\cdot$\,L & none & 1000 & 53.6 & 17.3 & 32.7 & 15.5 & 38.5 & 48.5 & 32.5 \\
 &  & 2000 & 51.8 & 13.7 & 20.2 & 19.0 & 38.0 & 52.0 & 22.5 \\
 &  & 3000 & 51.2 & 16.7 & 22.6 & 17.3 & 35.5 & 44.0 & 27.5 \\
 & photo. & 1000 & 46.4 & 45.8 & 17.9 & 26.2 & 37.5 & 47.5 & 22.5 \\
 &  & 2000 & 53.6 & 33.9 & 22.6 & 32.1 & 50.0 & 52.0 & 24.5 \\
 &  & 3000 & 53.0 & 47.6 & 24.4 & 33.3 & 39.5 & 44.5 & 25.0 \\
\midrule
\multicolumn{10}{@{}l}{\textit{ImageNet-pretrained encoder}} \\
R18\,$\cdot$\,L & none & 1000 & 77.4 & 51.2 & 45.8 & 20.8 & 55.5 & 69.0 & 46.5 \\
 &  & 2000 & 70.8 & 48.2 & 46.4 & 27.4 & 63.5 & 71.5 & 48.5 \\
 & photo. & 1000 & 80.4 & 63.1 & 54.2 & 42.9 & 68.0 & 66.0 & 45.0 \\
 &  & 2000 & 78.6 & 60.1 & 51.8 & 47.0 & 74.5 & 69.0 & 52.0 \\
R50\,$\cdot$\,L & none & 1000 & 70.2 & 45.2 & 55.4 & 22.0 & 65.5 & 67.5 & 44.5 \\
 &  & 2000 & 78.6 & 54.8 & 54.2 & 25.6 & 70.5 & 71.0 & 55.0 \\
 & photo. & 1000 & 80.4 & 66.7 & 54.2 & 50.0 & 62.5 & 78.0 & 54.0 \\
 &  & 2000 & 70.8 & 56.0 & 41.7 & 42.3 & 62.0 & 68.0 & 48.0 \\
\midrule
\multicolumn{10}{@{}l}{\textit{Blind (images zeroed)}} \\
R18\,$\cdot$\,S & blind & 1000 & 42.3 & 32.7 & 32.7 & 41.1 & 42.0 & 44.0 & 15.5 \\
 &  & 2000 & 32.1 & 29.2 & 31.0 & 35.1 & 35.0 & 30.5 & 15.0 \\
R18\,$\cdot$\,L & blind & 1000 & 42.3 & 36.3 & 35.1 & 44.6 & 38.0 & 48.0 & 24.5 \\
 &  & 2000 & 32.7 & 25.0 & 35.7 & 32.1 & 35.5 & 31.5 & 13.5 \\
\bottomrule
\end{tabular}

\end{table*}

\begin{table*}[t]
  \caption{\textbf{Success rates (\%) of the further MINERVA models}, per training seed; 168 episodes per family, except 200 for sensor noise and added and moved objects.
  photo.\,$\frac{1}{2}$: photometric ranges halved; E05H5 and E5H05: the \chalf encoder with the \cfive head and the reverse.}
  \label{tab:supp-rates-more}
  \centering
  \scriptsize
  \setlength{\tabcolsep}{4pt}
  \begin{tabular}{@{}llrrrrrrrr@{}}
\toprule
Configuration & Aug. & Seed & Base & Light & Camera & Backgr. & Noise & Added & Moved \\
\midrule
\multicolumn{10}{@{}l}{\textit{Blind (images zeroed)}} \\
0.54M & blind & 1000 & 66.7 & 63.7 & 63.7 & 67.9 & 73.0 & 67.0 & 29.0 \\
 &  & 2000 & 64.9 & 66.7 & 62.5 & 62.5 & 63.0 & 64.0 & 23.0 \\
0.99M & blind & 1000 & 64.3 & 60.7 & 66.7 & 69.6 & 71.0 & 75.0 & 27.0 \\
 &  & 2000 & 62.5 & 67.3 & 66.7 & 64.9 & 64.5 & 74.5 & 26.0 \\
4.89M & blind & 1000 & 82.1 & 76.2 & 80.4 & 82.7 & 83.5 & 67.5 & 35.5 \\
 &  & 2000 & 73.8 & 76.2 & 76.2 & 70.8 & 69.5 & 80.5 & 34.5 \\
\midrule
\multicolumn{10}{@{}l}{\textit{Half-strength photometric}} \\
0.54M & photo.\,$\frac{1}{2}$ & 1000 & 75.0 & 27.4 & 11.3 & 8.9 & 66.0 & 54.5 & 43.0 \\
 &  & 2000 & 76.8 & 8.9 & 14.9 & 3.6 & 64.5 & 58.0 & 36.5 \\
4.89M & photo.\,$\frac{1}{2}$ & 1000 & 93.5 & 60.7 & 31.5 & 20.8 & 73.0 & 71.0 & 53.5 \\
 &  & 2000 & 86.3 & 48.2 & 30.4 & 23.8 & 63.0 & 74.0 & 54.5 \\
\midrule
\multicolumn{10}{@{}l}{\textit{Flow-matching objective}} \\
0.54M & none & 1000 & 67.9 & 4.8 & 10.1 & 3.6 & 47.5 & 49.5 & 37.0 \\
 &  & 2000 & 45.8 & 3.0 & 6.0 & 0.0 & 36.5 & 38.5 & 26.0 \\
 & photo. & 1000 & 57.1 & 8.9 & 13.7 & 7.1 & 43.5 & 29.5 & 28.5 \\
 &  & 2000 & 62.5 & 17.3 & 9.5 & 6.0 & 53.0 & 33.5 & 31.5 \\
4.89M & none & 1000 & 89.3 & 5.4 & 32.1 & 4.8 & 69.5 & 63.5 & 58.5 \\
 &  & 2000 & 81.0 & 6.5 & 28.6 & 8.3 & 58.5 & 63.5 & 50.5 \\
 & photo. & 1000 & 86.9 & 44.6 & 33.3 & 27.4 & 75.5 & 73.0 & 52.5 \\
 &  & 2000 & 79.2 & 39.3 & 28.0 & 23.8 & 56.0 & 70.0 & 44.0 \\
\midrule
\multicolumn{10}{@{}l}{\textit{Wider models}} \\
19.5M & none & 1000 & 95.8 & 32.7 & 43.5 & 23.8 & 74.0 & 86.0 & 57.5 \\
 &  & 2000 & 82.7 & 12.5 & 36.9 & 23.2 & 60.5 & 76.5 & 56.5 \\
 & photo. & 1000 & 88.7 & 73.8 & 41.7 & 48.2 & 74.5 & 81.5 & 57.5 \\
 &  & 2000 & 88.7 & 57.7 & 38.7 & 41.1 & 72.5 & 77.0 & 56.0 \\
43.8M & none & 1000 & 98.2 & 23.8 & 46.4 & 26.2 & 72.0 & 82.5 & 59.0 \\
 &  & 2000 & 94.0 & 13.1 & 41.7 & 15.5 & 60.5 & 86.0 & 53.5 \\
 & photo. & 1000 & 96.4 & 67.9 & 53.0 & 43.5 & 82.0 & 85.5 & 60.5 \\
 &  & 2000 & 95.8 & 64.3 & 53.6 & 49.4 & 76.0 & 84.5 & 61.5 \\
\midrule
\multicolumn{10}{@{}l}{\textit{Encoder--head hybrids}} \\
E05H5 (3.10M) & none & 1000 & 81.5 & 11.9 & 29.8 & 16.1 & 53.0 & 61.0 & 49.5 \\
 &  & 2000 & 85.1 & 24.4 & 37.5 & 21.4 & 56.0 & 73.0 & 50.0 \\
 &  & 3000 & 83.3 & 12.5 & 32.7 & 14.9 & 61.5 & 76.0 & 47.5 \\
 & photo. & 1000 & 83.9 & 52.4 & 33.9 & 32.7 & 69.0 & 73.5 & 45.5 \\
 &  & 2000 & 78.6 & 41.7 & 39.3 & 45.8 & 53.0 & 62.0 & 35.0 \\
 &  & 3000 & 93.5 & 40.5 & 43.5 & 38.7 & 74.0 & 81.0 & 42.0 \\
E5H05 (2.30M) & none & 1000 & 86.3 & 6.0 & 19.0 & 1.8 & 61.0 & 75.5 & 59.5 \\
 &  & 2000 & 86.3 & 4.8 & 16.7 & 2.4 & 68.0 & 75.5 & 54.5 \\
 &  & 3000 & 91.7 & 5.4 & 35.1 & 3.6 & 57.5 & 72.0 & 54.5 \\
 & photo. & 1000 & 83.3 & 42.9 & 10.7 & 23.8 & 56.5 & 64.5 & 50.0 \\
 &  & 2000 & 85.1 & 35.7 & 17.9 & 17.3 & 60.0 & 65.0 & 45.5 \\
 &  & 3000 & 91.1 & 47.6 & 20.8 & 23.8 & 69.0 & 69.5 & 52.0 \\
\bottomrule
\end{tabular}

\end{table*}

\section{Per-seed success rates}
\label{sec:supp-rates}
\Cref{tab:supp-rates,tab:supp-rates-act,tab:supp-rates-dp,tab:supp-rates-more} give per-seed rates of the 20k MINERVA factorial (\cref{tab:supp-main}), ACT, DP and the further MINERVA models.

\end{document}